\pdfoutput=1
\documentclass[11pt]{article}

\usepackage[utf8]{inputenc}
\usepackage[T1]{fontenc}
\usepackage[margin=1in]{geometry}
\usepackage{microtype}
\usepackage{amsmath,amssymb,mathtools}
\usepackage{booktabs,tabularx,multirow,makecell}
\usepackage{graphicx}
\usepackage{xcolor}
\usepackage{enumitem}
\usepackage{float}
\usepackage{placeins}
\usepackage{caption,subcaption}
\usepackage[numbers,sort&compress]{natbib}
\usepackage{xurl}
\usepackage{hyperref}
\usepackage[nameinlink,capitalise,noabbrev]{cleveref}

\definecolor{NMIBlue}{HTML}{1B5E7A}
\definecolor{NMIGreen}{HTML}{236B56}
\definecolor{NMIGray}{HTML}{52606D}
\definecolor{NMILight}{HTML}{F6F8FA}
\definecolor{GainGreen}{HTML}{137333}
\newcommand{\best}[1]{\textbf{#1}}
\newcommand{\second}[1]{#1}
\newcommand{\bestbox}[1]{\textbf{#1}}
\newcommand{\secondbox}[1]{#1}
\newcommand{\gain}[1]{\textcolor{GainGreen}{\textbf{#1}}}
\colorlet{Blue}{NMIBlue}
\colorlet{Green}{NMIGreen}
\colorlet{Gray}{NMIGray}

\hypersetup{
  colorlinks=true,
  linkcolor=NMIBlue,
  citecolor=NMIGreen,
  urlcolor=NMIBlue,
  pdftitle={Additive write-time verification corrects early-committed visual errors},
  pdfauthor={Chenxi He, Pietro Lio}
}

\newcolumntype{Y}{>{\raggedright\arraybackslash}X}
\newcolumntype{C}{>{\centering\arraybackslash}X}

\setlist[itemize]{leftmargin=1.4em,itemsep=2pt,topsep=3pt}
\setlist[enumerate]{leftmargin=1.5em,itemsep=2pt,topsep=3pt}

\begin{document}
\raggedbottom

\title{\textbf{Additive write-time verification corrects early-committed visual errors}}
\author{%
  \textbf{Chenxi He}\quad and\quad \textbf{Pietro Li\`{o}}\\[4pt]
  University of Cambridge\\[2pt]
  \texttt{ch2067@cam.ac.uk}, \texttt{pl219@cam.ac.uk}%
}
\date{}

\maketitle

\begin{abstract}
After a multimodal decoder commits to a wrong token, subsequent clauses and dialogue turns assume this error as an unquestioned premise even while the original input stays visible. Post-hoc editing is unable to fix such corrupted dependencies. In this work, we demonstrate the effect of commitment timing on error cascades and propose write-time state verification for discrete diffusion, block-diffusion and autoregressive models. Different from editing finalized text, we convert the current decoding state (diffusion canvas or causal text key-value cache) into a verifiable interface. When verifiable claims emerge, external evidence is combined additively with the generator's commit-step prior to update only the local state before dependent spans stabilize, without retraining or recomputing the video cache. We apply our method to visual reporting, multi-turn dialogue, text reasoning and streaming video tasks and show the ability to interrupt error cascades and increase downstream accuracy by up to 52 percentage points for both vision-language and video-language systems.
\end{abstract}

\section{Introduction}\label{sec:intro}

\begin{figure*}[t]
\centering
\includegraphics[width=\textwidth]{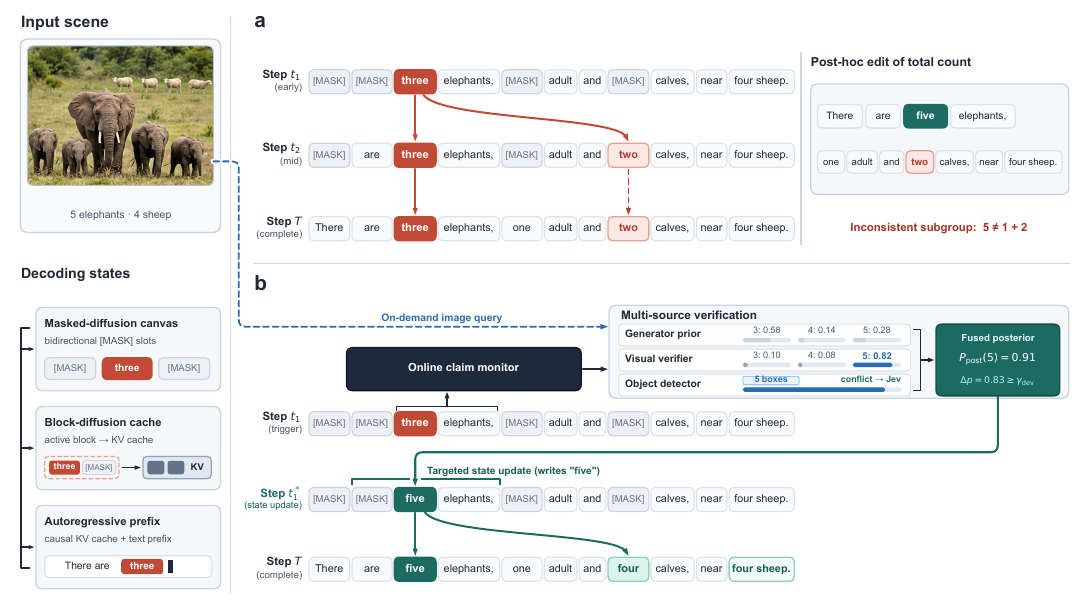}
\caption{\textbf{Write-time verification updates active decoding states before dependent text is generated.} \textbf{a}, An early incorrect claim conditions subsequent predictions. In a schematic scene of five elephants (one adult and four calves; real-photograph case on COCO 529549 in Supplementary Fig.~S1e) close to four sheep, the model first writes ``three'' elephants (red). The latter phrase ``two calves'' (coral) is consistent with the incorrect total ($1 + 2 = 3$), but the correct phrase ``one adult'' is neutral. After generation, changing ``three'' to ``five'' is inconsistent with subgroup arithmetic ($5 \neq 1 + 2$). \textbf{b}, Closed-loop write-time state verification of diffusion canvases, block caches and autoregressive prefixes. In Tier 1, an always-on text monitor (Jev) highlights verifiable claims as word boundaries are added to partial outputs. These claims are then scored by Tier 2 candidates, combining the generator’s commit-step prior $p_{\mathrm{gen}}$, visual verification (Gemini Decision) and object detection (Grounding DINO) using reliability weights. Jev makes a final decision if there is a conflict of visual signals (schematic example shown with $P_{\mathrm{post}}(5) = 0.91$). If the posterior margin is greater than $\gamma_{\mathrm{dev}}$, a local update writes ``five'' into the active state. Then, the continuation writes ``one adult and four calves'' ($1 + 4 = 5$) while leaving ``four sheep'' unchanged.}
\label{fig:concept}
\end{figure*}

Provided with a picture of five elephants, a vision-language model (VLM) can say ``three elephants \dots\ one adult and two younger'' (\cref{fig:concept}, Supplementary Fig.~S1e; \citep{coco2014}). After generation completion, changing ``three'' to ``five'' leads to an arithmetic contradiction in subgroup counts ($5 \neq 1 + 2$). If we update the active decoding state while writing ``three'', then the next part will be ``five elephants \dots\ one adult and four younger''. Similar lock-in happens for object hallucination, spatial relation and streaming video. For example, given a picture of a doorless turf-roof house, hallucinating ``a single door'' makes the decoder generate ``also framed in red, serves as the entrance''. Using write-time remasking allows the model to read the image again and correct it to the real ``small, triangular window'' on the gable roof (\cref{fig:longform_cases}a; spatial-interaction repair in \cref{fig:longform_cases}d and surgical-instrument rollback in \cref{fig:longform_cases}g). Since the committed tokens condition the next prediction \citep{zhang2024snowball}, the first mistake will affect the next clause or next turn of dialogue even if the input image is still visible. This applies to discrete diffusion models which reveal tokens on a sequence canvas \citep{ho2020ddpm,austin2021d3pm,lou2024sedd,mdlm2024,llada2025,lavida2025,lladav2025,dreamvl2025,dimple2025}, to semi-autoregressive block-diffusion decoders \citep{arriola2025bd3lm,diffusionvl2025} and to causal autoregressive models with a key-value (KV) cache \citep{li2023blip2,liu2023llava,bai2025qwen25vl,qwen3vl2025,internvl35_2025}.

Early-commitment lock-in is recurrent when future predictions rely on past outputs. We observe it in long-form scene reporting, multi-turn visual dialogue, multi-hop retrieval, logical deduction, constrained instruction following and real-time video analysis. Here, a single early perceptual mistake is taken as an unchallenged assumption which taints subsequent arithmetic, next answers and downstream action predictions. Increasing model size from 7B--8B to 32B does not mitigate this persistence once a wrong token enters the active decoding state. Breaking the cascade during write time prior to stabilizing dependent tokens can remediate the error at its origin. Lightweight external checks can serve as active state protectors without retraining base weights. They enhance reliability for interactive assistants and latency-critical video systems.

Prior work either revises completed text \citep{yin2023woodpecker,zhou2024lure,dhuliawala2024cove} or modifies the internal decoding with confidence schedules and remasking \citep{gu2018nat,ghazvininejad2019maskpredict,chang2022maskgit,wang2025remdm}. Other work has explored sampled continuations \citep{gal2016dropout,lakshminarayanan2017ensembles,wang2023selfconsistency,kadavath2022know,kuhn2023semantic,farquhar2024semantic}, logit contrasts \citep{leng2024vcd,chuang2024dola}, focal image crops \citep{chen2024halc,suo2025octopus}, and beam-search rollback \citep{huang2024opera} on grounding and process-supervision benchmarks \citep{rohrbach2018chair,pope2023,wang2023amber,guan2024hallusionbench,sun2024llavarlhf,zheng2023judging,lightman2024letsverify,snell2025scaling,zheng2024processbench,wang2025visualprocessbench}. However, internal confidence does not distinguish accurate claims from stabilized errors, and post-hoc edits only occur after downstream text has conditioned on the error. Thus, we verify checkable claims during decoding and update the active state prior to stabilization of dependent tokens.

Here we build \emph{write-time state verification} for visual grounding and structured generation (\cref{fig:concept}). In decoding time, a text-only monitor (Jev \citep{typesafe2026jev}) monitors the newly bounded words and identifies the checkable claims. External verifiers (Gemini Decision \citep{google2026geminidecision} and Grounding DINO \citep{liu2024groundingdino}) evaluate possible values and combine them additively into the calibrated log-odds of the generator's commit-step prior \citep{dawid1979maximum}. Disputes are arbitrated by Jev. Approved overrides directly write the token ID or mask to the active diffusion canvas, block cache or autoregressive KV prefix without retraining weights or delaying first-token output. Open-weight counterparts without commercial APIs also perform well. Combining the generator prior only with open-weight detectors (Grounding DINO and OWLv2 \citep{minderer2023owlv2}) or small open-weight probes (Qwen2.5-VL-3B-Instruct) improves all the 7B--8B generators ($0.728\text{--}0.910$ on descriptions; $0.635\text{--}0.776$ across all six dialogue backbones). We analyze several ablation studies which suggest four main design choices. Firstly, keeping the generator prior $p_{\mathrm{gen}}$ enables the more powerful 32B model to self-constrain edit counts ($7.1$-fold fewer interventions). Secondly, updating only the targeted claim preserves other correct information in the scene (zero collateral errors compared to six errors under global suppression). Thirdly, local screening before invoking visual tools reduces verifier tokens by $6.2$- to $7.3$-fold. Finally, verifying one sharp center frame for each 4\,s video window with text-only KV rollback avoids full video re-prefill. We also investigate probability calibration \citep{brier1950verification,guo2017calibration} and selective risk \citep{geifman2017selective}.

In controlled interventions, early wrong commitments harm semantically coupled predictions for both visual and text tasks, but leave a control field nearly constant ($-0.003$ and $-0.001$). In four-turn visual dialogues, $95.9\%$ to $100.0\%$ of initial count errors are still present in the final turn for 7B--32B models \citep{vqav22017}. With matched verification decisions, updating the active state is better than post-hoc text editing for descriptions, multi-turn dialogues \citep{das2017visdial}, nine visual question-answering suites \citep{pope2023,mme2023,wang2023amber,paiss2023countbench,beyer2024paligemma,acharya2019tallyqa,vsr2023,hudson2019gqa,masry2025chartqapro,lu2024mathvista} and text benchmarks that cover instruction constraints \citep{zhou2023ifeval} and logical deduction and multi-hop retrieval \citep{tafjord2021proofwriter,trivedi2022musique}. For nine 7B--32B vision-language models, write-time verification increases the mean count scores by up to $20.7$ percentage points. This allows 7B--8B generators to achieve parity or outperform larger, unchecked backbones with modular additive evidence, and intervention rates decrease automatically with generator accuracy.

The same idea of causal state update applies broadly to video-language models, where early perceptual commitments condition downstream reasoning across temporal streams. To stress-test our approach under visually complex, fine-grained and latency-sensitive video conditions, we evaluate it on real surgical video streams spanning ophthalmic cataract surgery and robotic nephrectomy. On held-out surgical video clips, we retain the encoded video KV cache while rolling back only the generated text suffix at write time. On Qwen2.5-VL-7B, this improves downstream accuracy by $18.0$ percentage points (from $76.0\%$ to $94.0\%$, nine rescued and zero damaged) with $1.7\%$ decoding latency overhead. Our method generalizes to other video models, including a surgery-specialized model (SurgVidLM \citep{surgvidlm2025}, $+26.0$ pp) and Qwen3-VL-8B ($+52.0$ pp), as well as to surgical phase and clinical reasoning ($+30.0$ pp). However, post-hoc text editing does not change downstream accuracy.

\section{Results}\label{sec:results}

\subsection{Commitment timing and downstream error cascades}\label{sec:dynamics}

\begin{figure*}[t]
\centering
\includegraphics[width=\textwidth]{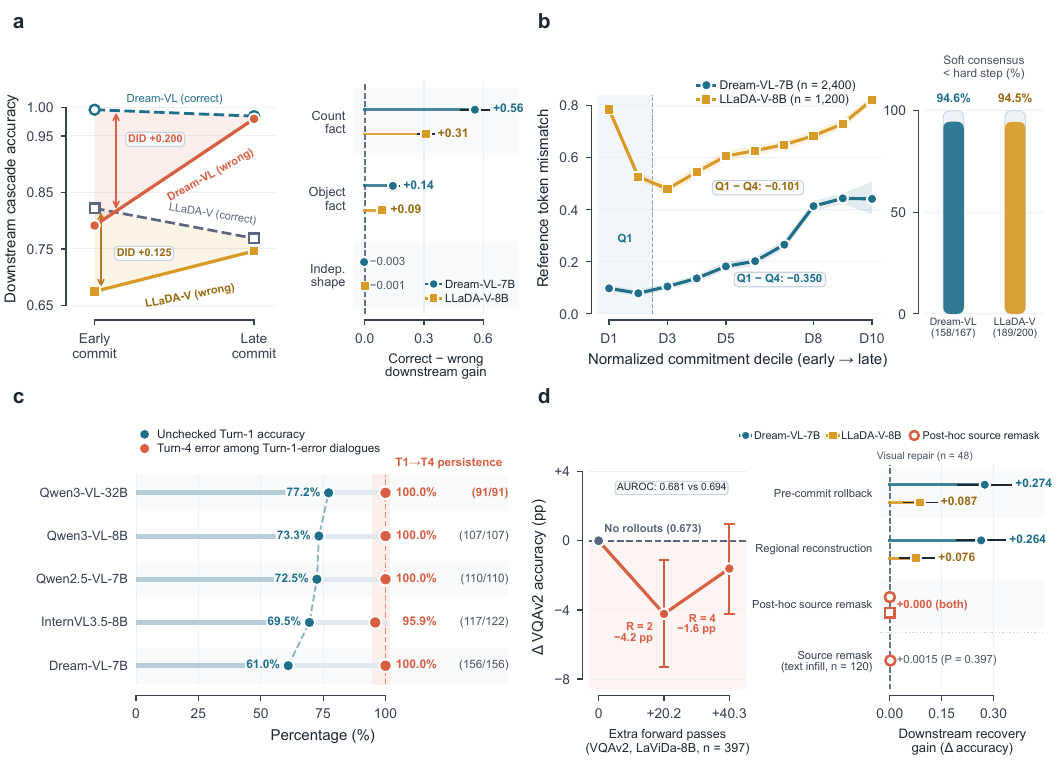}
\caption{\textbf{Early incorrect commitments propagate to related predictions and persist after source-only repair.} \textbf{a}, Correct and incorrect answers were imposed early or late in a matched $2 \times 2$ experiment for $106$ visual clusters ($\Delta_{\mathrm{DID}} = +0.2003$ and $+0.1248$, left). Right plot shows the difference in downstream accuracy for correct and incorrect source answers for the count, object and independent right-margin shape fields (95\% CIs). \textbf{b}, Reference-token mismatch as a function of within-image commitment decile on Dream-VL-7B ($n = 2{,}400$) and LLaDA-V-8B ($n = 1{,}200$; ribbon plots show 95\% bootstrap CIs). Right bars show eligible VSR items with stable sampled preferences prior to unmasking ($158/167$ and $189/200$; Supplementary Section S1). \textbf{c}, Unchecked Turn 1 accuracy and Turn 1-to-Turn 4 error persistence on six 7B--32B VLMs ($n = 400$ dialogues; $n = 160$ on LLaDA-V-8B). \textbf{d}, Held-out VQAv2 accuracy on pre-commit four-candidate rollouts for LaViDa-LLaDA-8B ($n = 397$, left) and repair comparisons on $48$ visual clusters with known source errors and $120$ text-infilling prompts for Dream-VL-7B and LLaDA-V-8B (right). In panel b, $u^*$ is the normalized soft decision time. NS indicates comparisons with 95\% confidence intervals containing zero. In panel d, $K$ is the number of candidates, $R$ is the number of continuations per candidate, $L$ is the canvas length and $S$ is the number of denoising steps. Whiskers show paired 95\% CIs.}
\label{fig:dynamics}
\end{figure*}

To test the hypothesis that the timing of commitment affects error propagation, we clamped either correct or incorrect source answers early or late in a matched $2 \times 2$ design across $106$ visual clusters (\cref{fig:dynamics}a, Supplementary Table S1). Early wrong commitments caused larger downstream errors than late ones. We then calculated difference-in-differences estimates ($\Delta_{\mathrm{DID}}$) of $+0.2003$ on Dream-VL-7B \citep{dreamvl2025} and $+0.1248$ on LLaDA-V-8B \citep{lladav2025} by subtracting respective ground-truth timing shifts. If we immediately branched continuations prior to commitment, the wrong source tokens decreased the accuracy of downstream count tokens by up to $0.558$. On the other hand, a shape field in the right margin barely moved ($-0.003$ and $-0.001$; \cref{fig:dynamics}a). We also found the same timing effect for controlled text tasks without images ($\Delta_{\mathrm{DID}} = +0.171\text{--}0.295$; \cref{fig:ed_text_grounding}a, Supplementary Table S1).

We found that answer preferences in masked diffusion stabilized well before the corresponding tokens were unmasked (\cref{fig:dynamics}b, Supplementary Table S1). This was also the case for sampled continuations in $94.6\%$ of eligible Dream-VL-7B items and $94.5\%$ of LLaDA-V-8B items. We also noticed that the early distributions changed and the final accuracy decreased on VSR and MME \citep{mme2023} (\cref{fig:ed_text_grounding}b) items when the original image was replaced with a donor image. Similarly, in standard Microsoft COCO generation \citep{coco2014}, within-image regressions linked later token commitment to more reference-word mismatch after controlling for position and confidence (Supplementary Section S1).

Initial count errors persisted from Turn 1 to Turn 4 in $95.9\%$ to $100.0\%$ of dialogues for six 7B--32B diffusion and autoregressive models \citep{internvl35_2025}. They persisted even when the model was prompted to re-check the photograph in Turn 4. Increasing the size of Qwen3-VL \citep{qwen3vl2025} from 8B to 32B improved the initial Turn 1 accuracy from $0.733$ to $0.772$. However, the remaining mistakes in Turn 1 still persisted into Turn 4 (\cref{fig:dynamics}c, Supplementary Table S1).

To reverse the committed cascade, we need to update dependent positions (\cref{fig:dynamics}d, \cref{fig:ed_text_grounding}c,d, Supplementary Table S1). Regional reconstruction and pre-commitment rollback recovered the downstream accuracy for visual cascades ($+0.264\text{--}0.274$ on Dream-VL-7B; $+0.076\text{--}0.087$ on LLaDA-V-8B). However, remasking the source slot after generation corrected the local token without impacting the downstream error. We also tried branching four candidates prior to commitment. This did not lead to improvements in the modal accuracy or error ranking compared to the single pass margin on held-out VQAv2 \citep{vqav22017} using LaViDa-LLaDA-8B \citep{lavida2025} (\cref{fig:dynamics}d, Supplementary Table S1).

\subsection{Online claim monitoring and evidence arbitration}\label{sec:architecture}

To avoid querying visual tools for each word, we use the text-only Jev monitor \citep{typesafe2026jev} to screen newly bounded words in partial outputs (\cref{fig:mechanics}a). If numeral unmasking happens before the head noun in a diffusion canvas, the monitor will revisit the phrase after the head noun appears. With fixed Dream-VL-7B traces, $78.2\%$ of generated words were not visually queried. For four closed-loop generators, the monitor found $100\%$ of wrong count claims ($424/424$) and $86.5\%$ to $100.0\%$ of wrong object claims. For Qwen3-VL, all triggers fired prior to any downstream token generation (Supplementary Section S2). This selective gating led to a $6.2$- to $7.3$-fold reduction in the number of tokens provided to the visual-verifier compared to probing at the word-level (\cref{tab:ed_latency}a).

We score a bounded set of candidate values (\cref{fig:mechanics}b,c) for each flagged claim. Gemini Decision \citep{google2026geminidecision} provides visual candidate probabilities and Grounding DINO \citep{liu2024groundingdino} outputs box counts. If the two visual sources agree, we combine their distributions in closed form. If they disagree, we use Jev to arbitrate over the set of candidates. This consensus check reduced long-form arbiter calls by $7\%$ to $30\%$ for 7B--8B models (\cref{tab:ed_latency}a). The external distribution is then combined with the generator's commit-step distribution $p_{\mathrm{gen}}$ via log-odds reliability weights fit on the development set \citep{dawid1979maximum} (\cref{eq:prior_fusion}, Supplementary Table S3), so stronger generators get a higher prior weight. Across the nine models, write-time verification rescued $208$ wrong count claims and caused $17$ damaged plans (eight rescued and two damaged on Qwen3-VL-32B; \cref{tab:longform}a).

We quantified the level of calibration of the unscaled candidate probabilities to the empirical accuracy (\cref{fig:mechanics}b,c, \cref{fig:ed_calibration}). The ten-bin expected calibration error \citep{guo2017calibration} ranged from $0.034$ to $0.141$ for all $17$ verification modules (Supplementary Table S2). The multi-source arbitration decreased the selective error for open-pool count dialogue from $0.228$ to $0.181$ ($-20.5\%$) at $80\%$ coverage. It also decreased the multiclass Brier score from $0.430$ to $0.409$ \citep{brier1950verification} and the area under the risk-coverage curve from $0.146$ to $0.131$ \citep{geifman2017selective}. Increasing the override threshold improved the precision of edits for long-form claims (Supplementary Section S6).

If an override is accepted, we update the active token span or prefix prior to resuming decoding (\cref{fig:mechanics}d, \cref{tab:ed_latency}). The base generator generates all the rest of the prose. The first token latency is unchanged as monitoring starts after the first word boundary. For KV-cached decoders \citep{dimple2025,diffusionvl2025}, we did not need any rollback in $85.5\%$ to $94.5\%$ of descriptions. Interventions added $+0.20$ to $+0.68\text{ s}$ of amortized generator decoding per description (\cref{tab:ed_latency}a). We also polled Dream-VL-7B every four or eight diffusion steps, which lowered monitor calls from $42.0$ to $16.7$ and $8.6$ per description and kept $100\%$ wrong count and object recall (Supplementary Section S2).

\subsection{Count verification and localized state updates}\label{sec:longform}

\begin{figure*}[t]
\centering
\includegraphics[width=\textwidth]{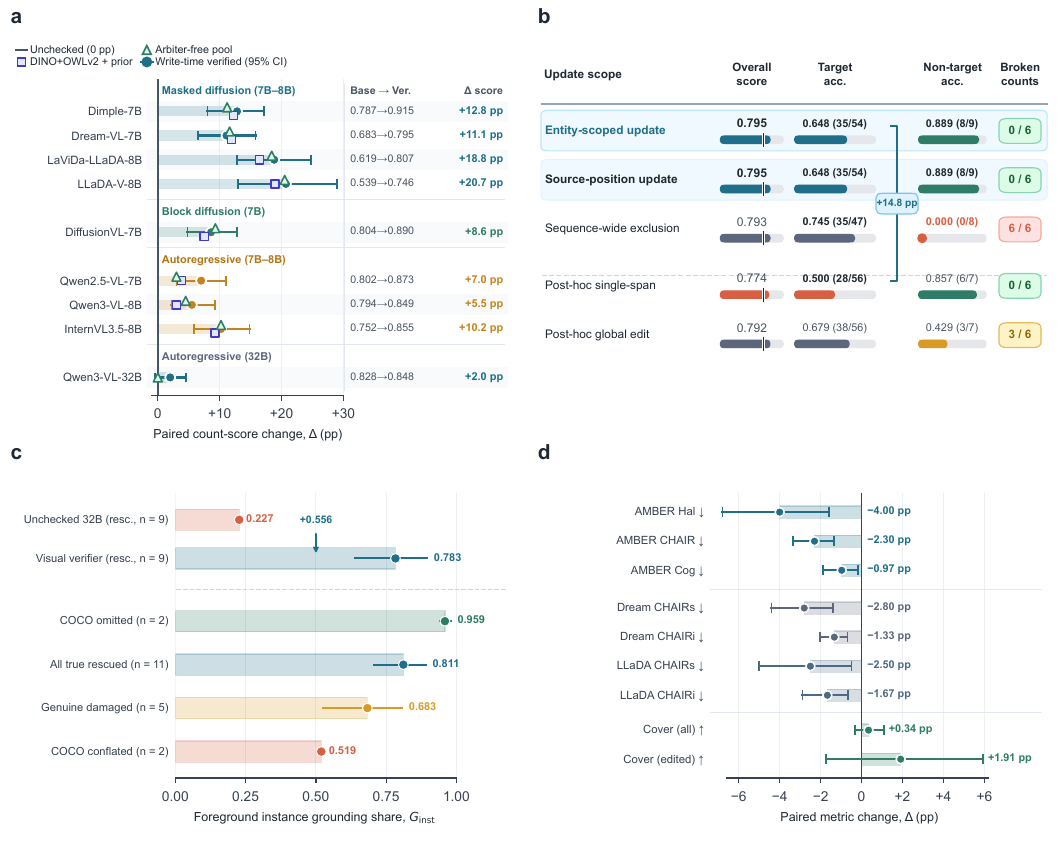}
\caption{\textbf{Count-score gains, state-update scopes, spatial grounding and hallucination suppression.} \textbf{a} Paired changes in mean per-description count score for nine generators ($n = 200$ COCO images per model; $n = 100$ for LLaDA-V-8B). Points correspond to the verification conditions as indicated in the legend. Bars represent paired 95\% bootstrap confidence intervals (\cref{tab:longform}a). \textbf{b}, Overall count scores, target-claim accuracy, co-occurring non-target count accuracy and broken non-target counts for five update scopes on Dream-VL-7B with identical verification decisions ($38/200$ edited descriptions; unchecked baselines: $0.683$ overall shown as vertical ticks, $0.054$ [$3/56$] on target claims and $0.857$ [$6/7$] on co-occurring counts). \textbf{c}, Spatial foreground instance grounding share ($G_{\mathrm{inst}}$; $1{,}848$ coalitions) between the visual verifier and Qwen3-VL-32B logits on rescued 32B descriptions ($\Delta = +0.556$ [$+0.420, +0.690$]) and all $22$ analysed photographs by outcome class. \textbf{d}, Paired percentage point changes ($\Delta$ pp; 95\% bootstrap CIs) after write-time object-span remasking of AMBER-gen ($n = 250$ overall; $n = 44$ edited) and COCO CHAIR ($n = 500$ Dream-VL-7B; $n = 200$ LLaDA-V-8B). Hal is the hallucination rate at the level of descriptions, Cog is the hallucination rate at the level of cognition, and Cover is the object coverage; $\mathrm{CHAIR}_{\mathrm{s}}$ and $\mathrm{CHAIR}_{\mathrm{i}}$ are hallucination rates at the level of sentences and instances (\cref{tab:hallucination_nlp}a).}
\label{fig:longform}
\end{figure*}

We tested write-time state verification on multi-sentence COCO descriptions with nine diffusion and autoregressive generators (\cref{tab:longform}a, \cref{fig:longform}a, Supplementary Section S2) \citep{dreamvl2025,lladav2025,lavida2025,dimple2025,diffusionvl2025,bai2025qwen25vl,internvl35_2025,qwen3vl2025}. We see increased mean count scores for all nine models. The largest improvements were $+0.207$ on LLaDA-V-8B ($0.539$ to $0.746$) and $+0.188$ on LaViDa-LLaDA-8B ($0.619$ to $0.807$). Five of the verified 7B--8B models ($0.849\text{--}0.915$) were better than the unchecked Qwen3-VL-32B ($0.828$). On Qwen3-VL-32B itself, write-time verification brought the score to $0.848$ (or $0.830$ without $p_{\mathrm{gen}}$). The matched DiffusionVL-7B (block diffusion) and Qwen2.5-VL-7B (autoregressive) decoders with the Qwen2.5-VL visual encoder achieved $+0.086$ and $+0.070$ (\cref{tab:longform}a; \citep{diffusionvl2025,arriola2025bd3lm,bai2025qwen25vl}).

\begin{figure*}[!p]
\centering
\includegraphics[width=\textwidth]{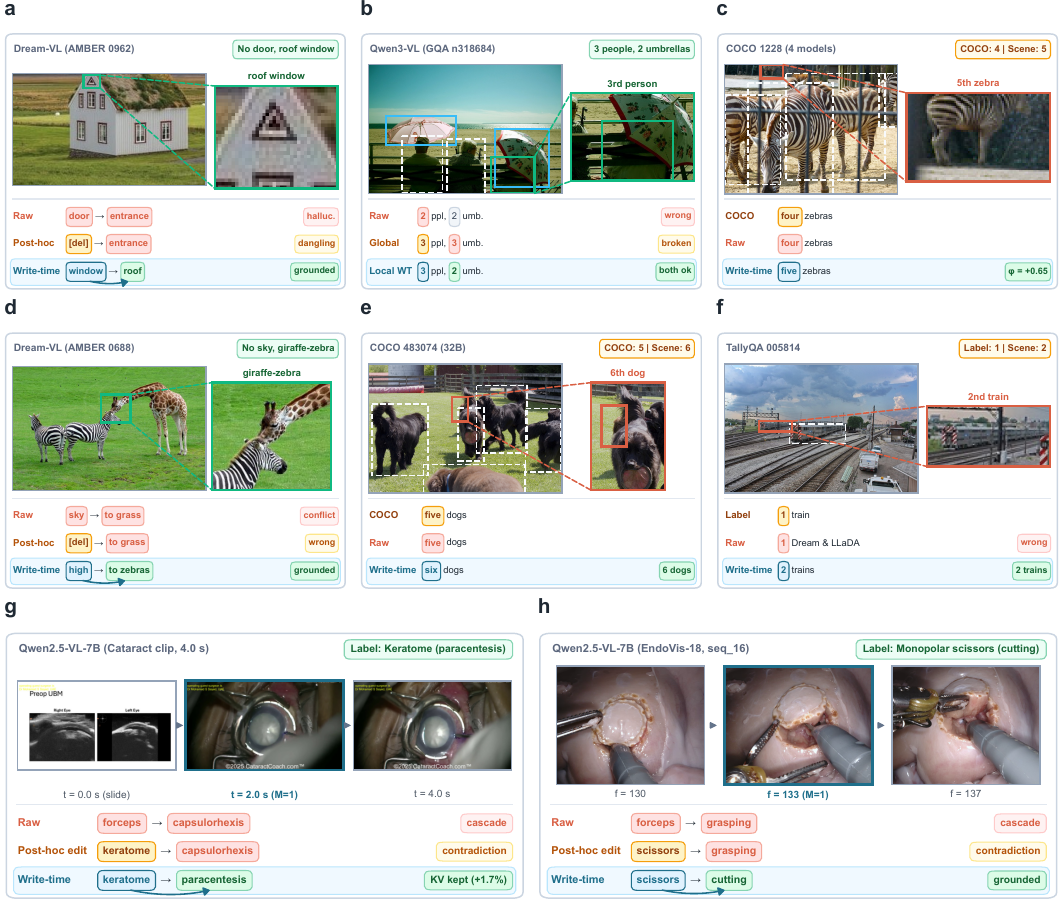}
\caption{\textbf{Write-time state updates across visual hallucination, spatial interaction, multi-entity counting, label errors and surgical video.} \textbf{a}, Object-hallucination repair on Dream-VL-7B (AMBER-gen 0962, step 75, $P(\text{absent}) = 0.84$): write-time remasking of a hallucinated ``door'' recovers the real gable ``triangular window'' (green zoom). \textbf{b}, Multi-entity preservation on Qwen3-VL-8B (GQA n318684): localized write-time updates fix ``three'' people (green) while preserving ``two umbrellas'' (cyan), unlike global suppression or post-hoc editing. \textbf{c}, Unannotated fifth background zebra in COCO 1228 (coral, $\phi = +0.65$, $G_{\mathrm{inst}} = 0.979$). \textbf{d}, Spatial-interaction repair on Dream-VL-7B (AMBER-gen 0688, step 56, $P(\text{absent}) = 0.87$): remasking a hallucinated ``sky'' resolves a posture contradiction into ``reaching out to the zebras'' (green box). \textbf{e}, Occluded sixth dog in COCO 483074 (Qwen3-VL-32B, coral). \textbf{f}, Unannotated second commuter train in TallyQA 005814 (coral zoom; COCO 529549 elephant subgroup adaptation and COCO 356586 donut-versus-\emph{concha} grouping appear in Supplementary Fig.~S1e,f). \textbf{g}, Real-time surgical video instrument-to-action verification on Qwen2.5-VL-7B (4.0\,s clip \texttt{0xUbMicNy-w\_clip\_01}, $M = 1$ at $t = 2.0$\,s): text-only KV-cache rollback rewrites ``forceps'' to ``keratome'' without recomputing video KV states ($+1.7\%$ latency), rescuing the downstream paracentesis action. \textbf{h}, Cross-specialty robotic nephrectomy verification on EndoVis-18 (Qwen2.5-VL-7B, held-out \texttt{seq\_16}, center frame $f = 133$, $M = 1$): write-time correction of a foreground distractor (``ProGrasp forceps'') to the active ``Monopolar curved scissors'' rescues the downstream ``cutting tissue'' action, whereas post-hoc editing leaves ``grasping tissue'' corrupted.}
\label{fig:longform_cases}
\end{figure*}

With increasing accuracy of the generator with scale, the reliability-weighted posterior intervened less often. When scaling Qwen3-VL from 8B to 32B, the initial prevalence of wrong counts decreased from $53.8\%$ to $38.6\%$ and the continuation rate decreased from $11.5\%$ to $5.5\%$. On Qwen3-VL-32B, verification rescued eight count claims against two damaged plans (\cref{tab:longform}a). For all $1{,}700$ descriptions, $208$ plans were rescued versus $17$ damaged against COCO annotations, with zero damaged plans when visual sources agreed. Visual inspection revealed that seven of the $17$ damaged cases were due to omitted or occluded instances or grouped categories in COCO (\cref{fig:longform_cases}c,e, Supplementary Fig.~S1f, Supplementary Section S2). Spatial Shapley attribution \citep{lundberg2017unified,lundberg2020local} identified the support for count in the disputed objects (\cref{fig:longform_cases}c, \cref{fig:longform}c, Supplementary Fig.~S1f). $+0.65$ expected zebras were assigned to the unboxed fifth zebra in COCO 1228 ($G_{\mathrm{inst}} = 0.979$). The two chocolate ring donuts ($+0.36$ and $+0.17$) were separated from the \emph{concha} ($-0.01$) in COCO 356586 (Supplementary Fig.~S1, Supplementary Table S5).

We tested ablations where we removed the text arbiter (\cref{eq:prior_fusion}, \cref{fig:longform}a, Supplementary Table S3). Combining $p_{\mathrm{gen}}$ with open-weight detectors only (Grounding DINO and OWLv2 \citep{minderer2023owlv2}) led to improved mean count scores for all eight 7B--8B models ($0.728\text{--}0.910$). When Gemini Decision probabilities were added in closed form without Jev, the scores were $0.800$ on Dream-VL-7B, $0.744$ on LLaDA-V-8B, $0.897$ on DiffusionVL-7B, and $0.855$ on InternVL3.5-8B (\cref{tab:ed_scope}b, Supplementary Table S3).

To isolate the effect of update scope, we held verification decisions fixed on Dream-VL-7B (\cref{tab:longform}b, \cref{fig:longform_cases}b, \cref{fig:longform}b). Entity-scoped and source-position updates both got $0.795$ overall and left all six accurate non-target counts and all $18$ non-target object categories intact. In contrast, sequence-wide numeral exclusion broke all six non-target counts. Post-hoc global editing broke three. Source-position updates also preserved all accurate non-target counts on both Qwen3-VL scales (\cref{tab:ed_scope}a). Compared to post-hoc single-span editing ($0.500$), write-time entity-scoped updates increased the accuracy of the target entity count by $14.8$ percentage points (pp) to $0.648$. Downstream subgroup clauses were updated to reflect the new total and resulted in coherent $1 + 4 = 5$ elephant and $3 + 2 = 5$ human splits (\cref{fig:concept}, \cref{fig:ed_text_grounding}c,d, Supplementary Fig.~S1b,e).

We also performed write-time remasking for unsupported object nouns in the open-domain descriptions (\cref{tab:hallucination_nlp}a, \cref{fig:longform_cases}a,d, \cref{fig:longform}d, \cref{fig:ed_hallucination}). On AMBER generative descriptions \citep{wang2023amber}, $94.1\%$ ($48/51$) of Dream-VL-7B remaskings targeted true hallucinations. Mean per-description CHAIR dropped from $18.94\%$ to $16.64\%$, with a decrease in hallucination incidence and cognitive hallucination at the same length and object coverage. On COCO CHAIR \citep{rohrbach2018chair}, sentence-level hallucinations also decreased for Dream-VL-7B and LLaDA-V-8B without loss of recall (Supplementary Section S2).

\subsection{Closed-loop state updates in compositional dialogue}\label{sec:multiturn}

\begin{figure*}[t]
\centering
\includegraphics[width=\textwidth]{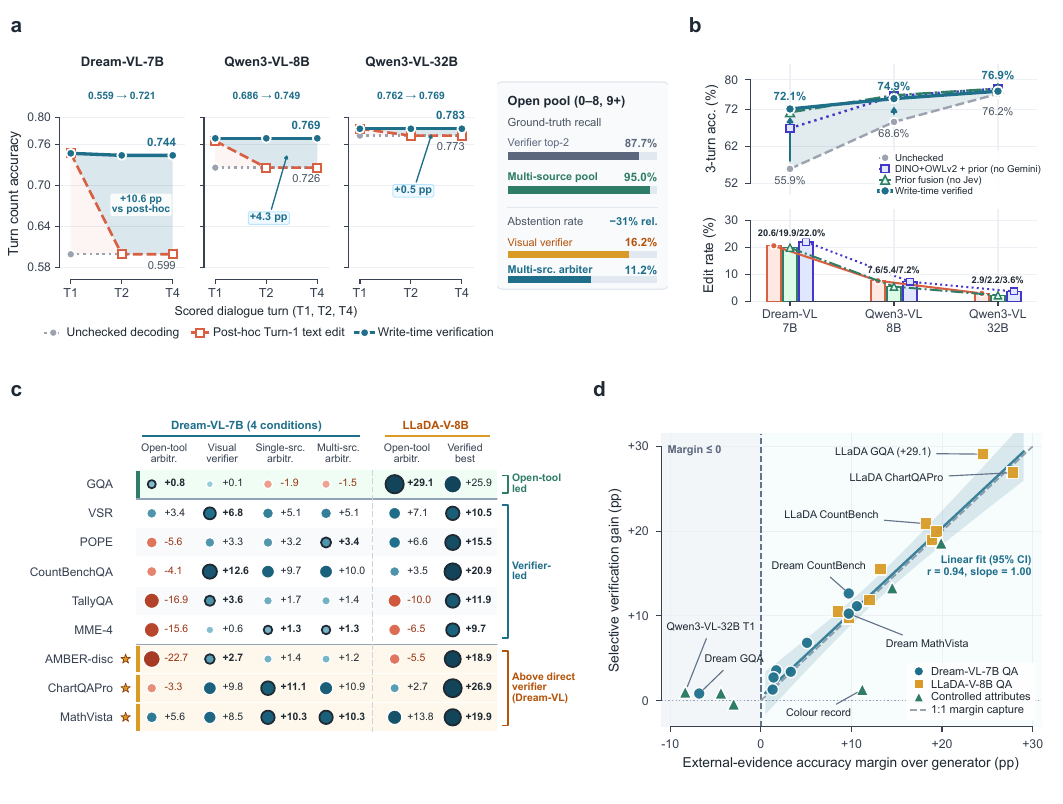}
\caption{\textbf{Correction timing and evidence-source comparisons in visual question answering.} \textbf{a}, Unweighted accuracy for Turns 1, 2 and 4 of $277$ held-out dialogues. Annotations correspond to the accuracy of the dialogues where each category-count cluster is weighted equally. Grey circles represent unchecked decoding. Orange squares represent post-hoc editing of Turn 1. Teal circles represent write-time verification using $4.00$ generator decodes per dialogue, compared to $4.09\text{--}4.62$ post-hoc regeneration for the three backbones. \textbf{b}, Cluster-weighted dialogue accuracy (top) and edit rate (bottom) on $277$ held-out dialogues were used to compare the performance of full write-time verification to the arbiter-free and open-weight detector variants. Weights and margins were tuned on the development set (Supplementary Table S3). \textbf{c}, Held-out accuracy change compared to unchecked decoding for the shown verification conditions. Ring: highest point estimate for each model and benchmark. Stars: Dream-VL-7B point estimates that are higher than the direct Gemini Decision on AMBER-disc, ChartQAPro and MathVista. \textbf{d}, Verification gain compared to the difference in accuracy between external evidence and the unchecked generator. QA gains are the maxima over four verification conditions. Controlled-attribute points are plotted with their specified interventions. Dream-VL-7B QA, LLaDA-V-8B QA, and controlled attributes are represented by circles, squares, and triangles. The fitted line and 95\% confidence band are based on positive margin points. The same unchecked generator score is subtracted from both axes.}
\label{fig:multiturn_qa}
\end{figure*}

For open-pool four-turn dialogues ($n = 277$ held-out scenes), the joint use of Gemini Decision count probabilities and open-vocabulary detectors improved the coverage of true-count candidates given only visual tool outputs from $87.7\%$ to $95.0\%$ (\cref{tab:multiturn_qa}a, \cref{fig:multiturn_qa}a, \cref{fig:ed_calibration}, Supplementary Section S3). In addition, the application of multi-source pooling with Grounding DINO and OWLv2 led to a reduction in the arbiter abstention from $16.2\%$ to $11.2\%$. It also increased the accuracy of non-abstained scenes from $0.750$ to $0.801$.

We tested intervention timing at a fixed budget of $4.00$ generator decodes per dialogue. We applied the exact same Turn 1 decisions either to the active state before Turn 2 or to the finished Turn 1 text (\cref{tab:multiturn_qa}a, \cref{fig:multiturn_qa}a). On held-out dialogues, write-time state updates did better than post-hoc Turn 1 editing on all five 7B--8B models. The gains were $17.8$ pp on LLaDA-V-8B ($0.706$ versus $0.528$), $10.6$ pp on Dream-VL-7B ($0.721$ versus $0.615$), $4.7$ pp on InternVL3.5-8B ($0.719$ versus $0.672$), $4.3$ pp on Qwen3-VL-8B ($0.749$ versus $0.706$) and $3.7$ pp on Qwen2.5-VL-7B ($0.764$ versus $0.726$, above unchecked Qwen3-VL-32B at $0.762$). To get the same downstream gain after generation, Turns 2--4 had to be regenerated at $4.09$ to $5.09$ decodes per dialogue (Supplementary Table S6a). Write-time verification also helped stochastic sampling on Dream-VL-7B ($T = 1.0$) and six-turn VisDial v1.0 dialogues \citep{das2017visdial} (Supplementary Table S6b, Supplementary Section S3).

The unified posterior led to an increase in accuracy and an automatic decrease in the number of interventions on stronger generators (\cref{fig:multiturn_qa}b, Supplementary Table S6a) without the need for per-scale threshold tuning for all six dialogue models. We observe a $7.1$-fold reduction in the held-out trigger rates from Dream-VL-7B ($20.6\%$; $36.2\%$ on LLaDA-V-8B) through InternVL3.5-8B ($13.0\%$), Qwen2.5-VL-7B ($12.3\%$) and Qwen3-VL-8B ($7.6\%$) to Qwen3-VL-32B ($2.9\%$). On that model, accuracy reached $0.769$ held-out and $0.794$ versus $0.768$ unchecked across all $400$ dialogues (paired $\Delta = +0.026$ [$+0.003, +0.050$]). On the other hand, removing $p_{\mathrm{gen}}$ ($w_{\mathrm{gen}} = 0$) led to a four-fold increase in held-out triggers for Qwen3-VL-32B ($11.6\%$, $15$ rescued versus $15$ damaged) and a decrease in accuracy to $0.750$. Open-weight detector fusion ($0.635\text{--}0.776$) and arbiter-free sensory pooling ($0.691\text{--}0.776$) also improved the held-out accuracy of all models (Supplementary Table S3).

\subsection{Evidence complementarity across visual reasoning tasks}\label{sec:qa}

Across nine single-turn visual reasoning benchmarks, the best external evidence source depended on the task (\cref{tab:multiturn_qa}b, \cref{fig:multiturn_qa}c, Supplementary Table S7). On compositional queries in GQA \citep{hudson2019gqa} and AMBER attribute subsets \citep{wang2023amber}, open-tool arbitration without Gemini Decision (Qwen2.5-VL-3B-Instruct plus Grounding DINO base) scored highest. On counting and perception benchmarks, confidence-gated visual verification scored highest on CountBenchQA \citep{paiss2023countbench,beyer2024paligemma}, TallyQA \citep{acharya2019tallyqa} (\cref{fig:longform_cases}f), POPE \citep{pope2023}, VSR \citep{vsr2023} and full AMBER-disc. Visual and multi-source Jev arbitration scored highest on MME-4 \citep{mme2023}, ChartQAPro \citep{masry2025chartqapro} and MathVista \citep{lu2024mathvista} (\cref{tab:multiturn_qa}b). When we chose thresholds on the other eight benchmarks for leave-one-benchmark-out transfer, Dream-VL-7B reached $0.782$ compared to $0.786$ pooled in-domain (Supplementary Section S6).

In both these nine QA suites and controlled attribute probes, we found that the verification gains were correlated with the accuracy margin of the external evidence over the generator on the contested items (\cref{fig:multiturn_qa}c,d). The multi-source verification also improved the accuracy of five-field COCO evaluation entries for Dream-VL-7B ($0.556$ to $0.742$) and LLaDA-V-8B ($0.502$ to $0.685$, and $0.737$ with prompt evidence; Supplementary Table S8, Supplementary Section S4).

\subsection{Prefix verification in text generation and surgical video}\label{sec:nlp}

\begin{figure*}[!p]
\centering
\includegraphics[width=\textwidth,height=0.41\textheight,keepaspectratio]{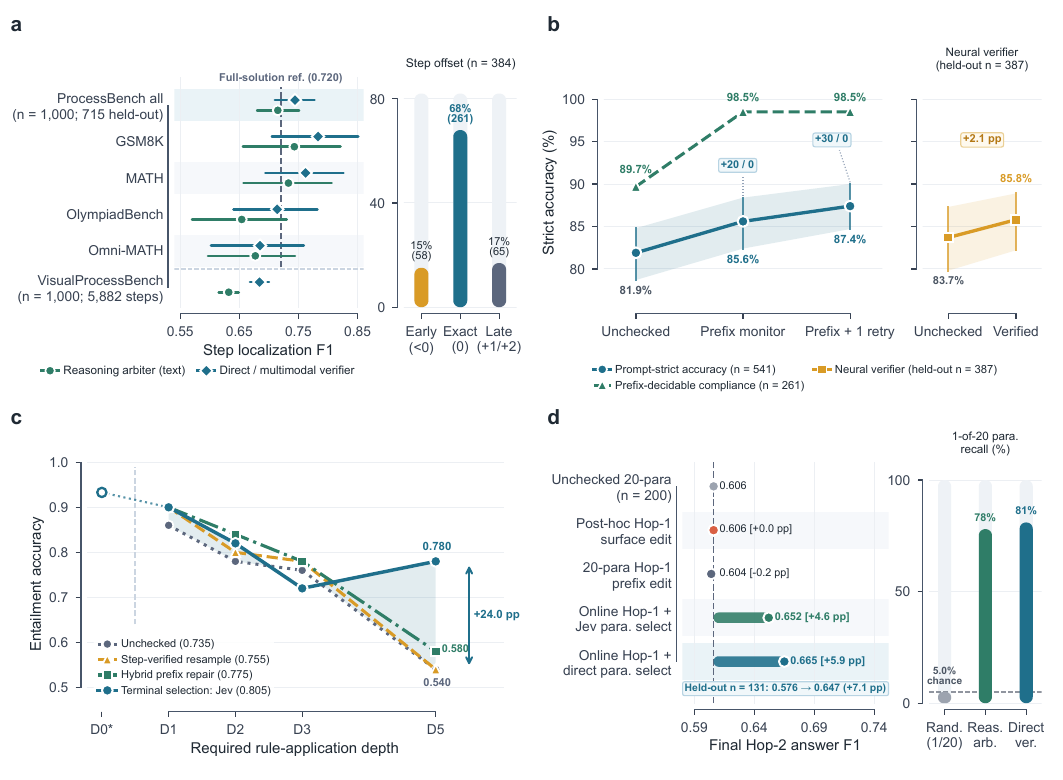}\\[2pt]
\includegraphics[width=\textwidth,height=0.18\textheight,keepaspectratio]{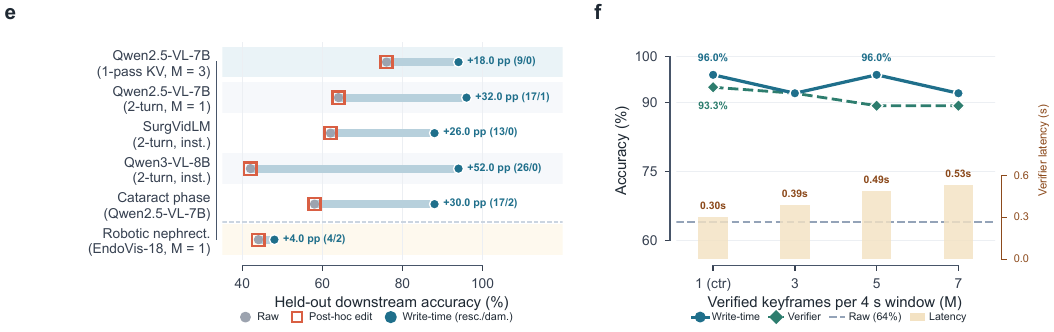}
\caption{\textbf{Prefix error localization, text state control, and surgical video verification.} \textbf{a}, Prefix-only verification on ProcessBench ($n = 1{,}000$; $715$ held-out) and VisualProcessBench ($n = 1{,}000$; $5{,}882$ held-out steps). ProcessBench uses first-error localization F1. VisualProcessBench uses step-error macro-F1. Horizontal bars represent 95\% confidence intervals. The dashed $0.720$ line represents the full-solution Jev reference ($2{,}371$ held-out traces; \cref{tab:hallucination_nlp}b). \textbf{b}, Qwen3-VL-8B constraint control on IFEval. Teal circles represent strict prompt accuracy for $n = 541$ prompts. Green triangles represent compliance with $261$ prefix-decidable instructions. Prefix masking does not require additional generator forward passes. The retry condition allows at most one turn-end retry. Orange squares are the neural verification of Gemini Decision on $n = 387$ held-out prompts (bands and bars are 95\% CIs). \textbf{c}, ProofWriter accuracy as a function of rule depth ($n = 200$; $137$ held-out) with unchecked decoding, step-verified resampling, hybrid prefix repair, and separate terminal conclusion selection (D0* is the direct $n = 600$ evaluation; overall scores in \cref{tab:hallucination_nlp}b). \textbf{d}, MuSiQue answering over $20$ candidate paragraphs ($n = 200$; $131$ held-out) after only Hop-1 prefix repair or in combination with Hop-2 supporting-paragraph selection (\cref{tab:hallucination_nlp}b). \textbf{e}, Real surgical video write-time verification ($n = 50$ held-out clips, procedure-disjoint after $n = 25$ development calibration), comparing raw decoding, matched post-hoc editing, and write-time state updates across five cataract surgery settings (Qwen2.5-VL-7B single-pass KV rollback and two-turn consultation, SurgVidLM, Qwen3-VL-8B, and non-instrument phase/clinical reasoning) plus a second surgical specialty (EndoVis-18 Da Vinci robotic nephrectomy, $M = 1$; rescued/damaged counts in parentheses). \textbf{f}, Keyframe count sweep ($M \in \{1, 3, 5, 7\}$) over 4\,s surgical windows on Qwen2.5-VL-7B, plotting verifier accuracy, write-time downstream accuracy, unchecked/post-hoc baseline ($64.0\%$), and verifier latency.}
\label{fig:nlp}
\end{figure*}

We evaluated the ability of causal prefix verification to detect errors prior to final answers (\cref{tab:hallucination_nlp}b, \cref{fig:nlp}a, Supplementary Section S5). For held-out ProcessBench math solutions \citep{zheng2024processbench}, first-error localization F1 was $0.715$ for text-only Jev and $0.744$ for Gemini Decision (full-solution references in \cref{tab:hallucination_nlp}b). On VisualProcessBench \citep{wang2025visualprocessbench}, conditioning on the image increased step error macro-F1 to $0.684$, compared to $0.632$ for text-only prefix scoring.

For constrained generation on IFEval \citep{zhou2023ifeval} with Qwen3-VL-8B, online logit masks enforced locally decidable rules during decoding (\cref{tab:hallucination_nlp}b, \cref{fig:nlp}b). This resulted in an increase of strict prompt accuracy from $0.819$ to $0.856$ ($0.985$ compliance on targeted rules). Allowing a single turn-end retry reached $0.874$ with zero damaged prompts. For open-ended instructions without programmatic checkers, neural verification achieved $0.837$ overall ($0.858$ held-out). Jev was the leader in structural formatting, and Gemini Decision was the leader in character casing and length rules (\cref{fig:ed_nlp_breakdown}a).

On ProofWriter logical deduction \citep{tafjord2021proofwriter}, trajectories with a flagged prefix step were $3.4$ times as likely to end in a wrong conclusion (\cref{fig:ed_nlp_breakdown}b). Accuracy was increased from $0.735$ to $0.755$ by resampling flagged sentence steps, and hybrid prefix repair achieved $0.775$ (\cref{tab:hallucination_nlp}b, \cref{fig:nlp}c). The final selection of conclusions by Jev achieved $0.805$ overall and $0.780$ at Depth 5 (\cref{tab:ed_latency}c).

In two-hop MuSiQue question answering \citep{trivedi2022musique}, accurate Hop-1 bridge entities improved downstream retrieval and answer generation (\cref{tab:hallucination_nlp}b, \cref{fig:nlp}d). Unchecked Hop-2 exact match was $22.0$ pp higher if the Hop-1 entity was correct compared to incorrect. Combining Hop-1 prefix verification and $1$-of-$20$ Hop-2 paragraph selection helped focus generation on relevant context. This raised answer F1 from $0.606$ to $0.665$ using Gemini Decision ($0.647$ versus $0.576$ held-out; Supplementary Section S5).

The same pre-commit state-update loop applies directly to real surgical video streams (\cref{fig:longform_cases}g,h, \cref{fig:nlp}e,f; Supplementary Section S8, Supplementary Table S9). For held-out cataract surgery clips ($n = 50$, parent-video-disjoint after $n = 25$ development calibration), single-pass write-time rollback on Qwen2.5-VL-7B preserved the video KV cache and improved instrument accuracy from $66.0\%$ to $88.0\%$. Downstream answer accuracy rose from $76.0\%$ to $94.0\%$ ($+18.0$ pp; nine rescued, zero damaged; mean decode latency $2.190$\,s to $2.228$\,s, $+1.7\%$). Error persistence given an initial instrument error dropped from $85.7\%$ to $21.4\%$; however, matched post-hoc text edits stayed constant at $76.0\%$ ($+0.0$ pp). In two-turn clinical consultations on the same clips, write-time updates increased downstream accuracy from $64.0\%$ to $96.0\%$ ($+32.0$ pp) on Qwen2.5-VL-7B, from $62.0\%$ to $88.0\%$ ($+26.0$ pp; $13$ rescued, zero damaged) on the surgery-specialized SurgVidLM \citep{surgvidlm2025}, and from $42.0\%$ to $94.0\%$ ($+52.0$ pp; $26$ rescued, zero damaged) on Qwen3-VL-8B. Across these models, error persistence fell from $51.4\%$--$76.3\%$ to $3.0\%$--$14.3\%$. For held-out non-instrument surgical phase and clinical reasoning clips ($n = 50$), Qwen2.5-VL-7B improved from $58.0\%$ to $88.0\%$ ($+30.0$ pp; $17$ rescued, $2$ damaged; persistence $80.8\%$ to $15.4\%$). When sweeping verified keyframes over 4\,s surgical windows ($M \in \{1, 3, 5, 7\}$; \cref{fig:nlp}f), verifying a single center frame ($M = 1$) achieved the highest verifier accuracy ($93.3\%$ compared to $89.3\%$ at $M = 7$), shortest verifier latency ($0.30$\,s compared to $0.53$\,s), and highest downstream accuracy ($96.0\%$). Additional boundary frames introduced instrument-transition blur. To evaluate cross-specialty generalization outside of the ophthalmic surgery domain, we used the identical $M = 1$ center-frame protocol on held-out Da Vinci robotic nephrectomy clips from EndoVis-18 ($n = 50$ clips from nine held-out procedures after $n = 25$ procedure-disjoint calibration; \cref{fig:longform_cases}h, \cref{fig:nlp}e, Supplementary Table S9a). We observe that zero-shot general verifiers perform worse on fine-grained robotic instruments ($20\%\text{--}34\%$ accuracy compared to $93.3\%$ for cataract surgery). Therefore, we see that write-time updates led to a smaller but consistent improvement going from $44.0\%$ to $48.0\%$ ($+4.0$ pp; $4$ rescued, $2$ damaged; error persistence $75.0\%$ to $67.9\%$; post-hoc $44.0\%$). This demonstrates that the amount of downstream rescue scales with the reliability of the verifier across different surgical specialties.

\FloatBarrier

\section{Discussion}\label{sec:discussion}

We show that even compact 7B--8B generators see significant accuracy improvements at write time \citep{lightman2024letsverify,snell2025scaling}. For our experiments, external modules score a small set of candidates and write the accepted value back into the local state. The base generator still writes all of the prose without updating weights and without additional latency on the first token written (\cref{fig:longform_cases}a,b, \cref{fig:longform}b). Larger 32B backbones have more prior weight and thus can self-limit edits. We also see how correcting an initial claim prior to stabilizing dependencies allows the generator's own conditioning to propagate the correction \citep{zhang2024snowball,yin2023woodpecker,zhou2024lure,dhuliawala2024cove,leng2024vcd,wang2025remdm,wang2023selfconsistency,kuhn2023semantic}.

The same idea of verifying the state of the system at write time can be used for the three prevalent decoder designs for large language models: discrete diffusion \citep{llada2025,mdlm2024,lou2024sedd}, block diffusion \citep{arriola2025bd3lm,diffusionvl2025}, and causal autoregressive \citep{bai2025qwen25vl,qwen3vl2025,internvl35_2025}. In our benchmarks, development-calibrated log-odds fusion combines perceptual verification and the generator prior additively \citep{dawid1979maximum,guo2017calibration,geifman2017selective}.

This token-level interface allows us to map candidate probability distributions directly to token IDs or masks without external sentence-level rewriting. It can therefore ground a variety of tools, including multimodal verifiers, open-vocabulary detectors \citep{liu2024groundingdino,minderer2023owlv2}, compact VLM probes \citep{bai2025qwen25vl}, formal prefix rules, symbolic solvers, and passage rankers. For open-ended generation we would require learned preference or rubric scorers. While it is valuable to evaluate against commercial APIs (e.g., Jev and Gemini Decision, with cached distributions released for replay), there is added synchronous latency due to remote triggering and verification (\cref{tab:ed_latency}). Open-weight detector ablation studies suggest that it may be possible to distill small local monitors for parallel verification of local streaming generation.

We show improvements in various domains. We fix long-form counting errors, preserve subgroup arithmetic, remove object hallucinations, and reveal unannotated or conflated labels on COCO and TallyQA. Our results show that our framework can mitigate different types of visual grounding errors during inference. Improvement magnitude depends on the discrepancy between external tool and generator accuracies on disputed claims. Thus, high-resolution crops and instance segmentation might benefit large models in crowded scenes.

Active state updates are useful if early commitments impact later text. Similar results can be obtained for independent output fields or follow-up questions by doing post-hoc edits (Supplementary Table S8).

Our surgical video evaluations show the utility of write-time state verification beyond static photos into temporal and clinical workflows. Due to the short active observation window in clinical videos (usually 4\,s), verifying just one sharp center keyframe ($M = 1$, $0.30$\,s) and retaining the encoded video KV cache prevents the need for full video re-prefill. It also stops early instrument or phase mistakes from corrupting downstream clinical reasoning, even on domain-finetuned models like SurgVidLM \citep{surgvidlm2025}. In the future, this same pre-commit KV-cache verification idea can connect to streaming clinical assistants with local privacy-preserving specialist verifiers and to causal autoregressive video world models. In those models, verifying latent frame chunks before committing to the KV cache could help avoid long-horizon visual drift without retraining the base generator.

\section{Methods}\label{sec:methods}

\subsection{Models and decoding configurations}

We consider nine open-weight vision-language generators with three decoding schemes and 7B--32B parameters. Four of them are full-canvas discrete masked diffusion models \citep{austin2021d3pm,mdlm2024,chang2022maskgit}: Dream-VL-7B \citep{dreamvl2025}, LLaDA-V-8B \citep{llada2025,lladav2025}, LaViDa-LLaDA-8B \citep{lavida2025} and Dimple-7B \citep{dimple2025}. DiffusionVL-Qwen2.5VL-7B \citep{diffusionvl2025,arriola2025bd3lm} is a semi-autoregressive block-diffusion model initialized with Qwen2.5-VL-7B. It decodes $96$ tokens in eight-token blocks for eight bidirectional steps per block prior to committing hidden states to a persistent key-value (KV) cache. Four other unquantized bfloat16 causal autoregressive models are included in the suite: Qwen2.5-VL-7B \citep{bai2025qwen25vl}, InternVL3.5-8B \citep{internvl35_2025}, Qwen3-VL-8B and Qwen3-VL-32B \citep{qwen3vl2025}. We list the canvas lengths $L$, denoising budgets $S$, numerical precisions, and decoder schedules for each task in Supplementary Section S7 (Supplementary Table S4). Long-form evaluations were performed on a 96 GB NVIDIA RTX PRO 6000 GPU. Dialogue and visual QA benchmarks, and pure-text evaluations were performed on single NVIDIA A100 (40 GB) and H100 (80 GB) GPUs. Except when stochastic sampling is noted, unchecked decoding (deterministic generation without write-time intervention) used greedy decoding ($\text{temperature} = 0$, up to $128$ new tokens for autoregressive descriptions).

Decision modules scored bounded candidate sets without free-form text generation. We used Jev (model version jev-1.13.0, TypeSafe API) \citep{typesafe2026jev} for online claim monitoring, conflict arbitration, and deductive step scoring. It output normalized binary or categorical probabilities given text inputs. Gemini Decision (model version gemini-decision-1, Google Gemini Decisions API) \citep{google2026geminidecision} was used for visual claim verification and direct step scoring. It output probabilities of candidates for batched queries per image or prefix. Open-weight visual detectors include Grounding DINO (tiny and base models for different box thresholds $0.25\text{--}0.45$) \citep{liu2024groundingdino} and OWLv2 (ViT-B/16 for different thresholds $0.15\text{--}0.25$ and IoU $0.50$ non-maximum suppression) \citep{minderer2023owlv2}. Greedy short-answer probes for Qwen2.5-VL-3B-Instruct \citep{bai2025qwen25vl} were also included in structured five-field evaluation entries and single-turn visual QA benchmarks.

\subsection{Commitment timing and clamping interventions}

Take a masked-diffusion sequence of length $L$ over vocabulary $\mathcal{V} \cup \{\langle\mathrm{mask}\rangle\}$ whose canvas state after step $t \in \{0, \dots, S\}$ is $x^{(t)}$ with $x_i^{(0)} = \langle\mathrm{mask}\rangle$. We write the hard commitment step $T_i$ and normalized commitment time $\tau_i$ of position $i$ as
\begin{equation}
T_i = \min\bigl\{t \in \{1, \dots, S\} : x_i^{(t)} \neq \langle\mathrm{mask}\rangle\bigr\}, \qquad \tau_i = \frac{T_i}{S} \in (0, 1].
\label{eq:commit_time}
\end{equation}
We checked natural commitment order on Microsoft COCO validation photographs \citep{coco2014} at $L = S = 64$ ($n = 2{,}400$ images and $21{,}509$ non-special alphanumeric tokens on Dream-VL-7B; $n = 1{,}200$ images and $38{,}418$ tokens on LLaDA-V-8B). We measured token exact lexical match to the five human reference captions for each image and divided tokens within each image into ten commitment deciles and earliest (Q1) versus latest (Q4) quartiles. We used ordinary least squares linear-probability regressions with variables demeaned inside each image to see how token mismatch changes with $\tau_i$. We included cubic polynomials of normalized token position and first-commit confidence as controls, both with and without the top-two probability margin.

We checked soft-decision persistence on Visual Spatial Reasoning (VSR) \citep{vsr2023} at $L = S = 32$ with $199$ Dream-VL-7B items and $200$ LLaDA-V-8B items. At each normalized denoising fraction $u \in \{0, 0.2, 0.4, 0.6, 0.8\}$ and at the exact pre-commit state, we sampled $K = 8$ continuations at temperature $1.0$. $u_{\mathrm{soft}}$ was the first sampling point at which the modal label was supported by at least seven continuations and retained at least $7/8$ support for that label in all subsequent sampling points. We compared values of $u_{\mathrm{soft}}$ to $\tau_{\mathrm{ans}}$ for items where both were observed. We checked early visual grounding by swapping matched images for donor images, integrated over $u \le 0.5$ across denoising fractions $\{0, 0.25, 0.5, 0.75\}$ and the pre-commit state ($R = 4$ continuations at temperature $1.0$; $n = 240$ Dream-VL-7B and $n = 234$ LLaDA-V-8B VSR items). We also checked final accuracy changes on natural VSR ($n = 600$) and MME perception ($110$ image clusters, $220$ paired questions) \citep{mme2023} (\cref{fig:ed_text_grounding}b).

To study the causal effect of commitment timing, we performed a matched $2 \times 2$ clamping intervention on $C = 106$ semantic visual clusters ($320$ scene variants; $5{,}120$ trajectories per model across four seeds at temperature $1.0$; scene geometry in Supplementary Section S7). Each of the variants represents one entry in a five-field sparse-infill evaluation with four repeated target-answer slots and an independent right-margin shape slot across $64$ updates indexed $0 \dots 63$. The first target-answer slot was clamped to either the ground-truth $v_{\mathrm{true}}$ or a plausible foil $v_{\mathrm{foil}}$ at $t_{\mathrm{early}} = 0$ or $t_{\mathrm{late}} = 40$ while keeping the images and prompts constant for the matched random seeds. Scoring downstream accuracy $Y$ ($0 \le Y \le 1$) across subsequent target-answer slots within cluster $c$, we estimated timing amplification as
\begin{equation}
\Delta_{\mathrm{DID}} = \frac{1}{C} \sum_{c=1}^{C} \Bigl[\bigl(\bar{Y}_{c}(v_{\mathrm{foil}}, t_{\mathrm{late}}) - \bar{Y}_{c}(v_{\mathrm{foil}}, t_{\mathrm{early}})\bigr) - \bigl(\bar{Y}_{c}(v_{\mathrm{true}}, t_{\mathrm{late}}) - \bar{Y}_{c}(v_{\mathrm{true}}, t_{\mathrm{early}})\bigr)\Bigr].
\label{eq:did}
\end{equation}
For non-visual timing tests, we used three sets of $120$ prompts with a baseline accuracy above $0.80$. These included Dream-VL-7B long text infilling and Dream-VL-7B patterned sequence copying, in addition to LLaDA-V-8B controlled text infilling (LLaDA-V-8B patterned copying had a baseline accuracy of $0.245$ and was excluded (\cref{fig:ed_text_grounding}a)). We used candidate-conditioned branching to sample $R = 8$ continuations at temperature $1.0$ ($5{,}120$ branches per model constraining downstream answer fields to prompt-legal tokens). We then computed downstream accuracy differences $\Delta_{\mathrm{acc}} = \bar{Y}(v_{\mathrm{true}}) - \bar{Y}(v_{\mathrm{foil}})$ for the target count, object and right-margin shape fields. We also computed normalized pairwise token Hamming diversity (Supplementary Section S1).

For held-out VQAv2 \citep{vqav22017} ($n = 397$, LaViDa-LLaDA-8B at $L = 16, S = 8$ with logit-normal shift $3.0$), pre-commit internal rollout baselines branched top-$K = 4$ legal candidates with $R \in \{2, 4\}$ continuations. These rollouts evaluated modal VQA accuracy and major-error ($\text{score} < 0.6$) AUROC compared to $R = 0$ and step-$1$ probability margin. We also compared state-repair with $120$ text-infilling prompts and $48$ visual development clusters with known injected source errors at matched forward-pass budgets. We compare post-hoc source-token remasking with regional reconstruction that chooses downstream positions based on step-to-step token-proposal change, size-matched low-confidence regional remasking, random-region remasking, oracle error-region remasking, and pre-commitment rollback (restoring saved state $x^{(T_{\mathrm{source}} - 1)}$ with the verified source token clamped). We also include non-oracle source-consistency ($n = 132$) and blind post-decode remasking ($n = 40$ and $50$) controls (\cref{fig:ed_text_grounding}c,d, Supplementary Section S7).

\subsection{Online claim monitoring}

Here $w_m$ is the token span from $a_m$ through $b_m$ for the $m$-th content word on the canvas or prefix. In masked diffusion, $w_m$ is ready to check at the first step $t$ where both the span and its immediate neighbors are unmasked:
\begin{equation}
\mathrm{Ready}(w_m, t) = \mathbb{I}\!\left[\forall i \in [\max(1, a_m - 1), \min(L, b_m + 1)], \; x_i^{(t)} \neq \langle\mathrm{mask}\rangle\right],
\label{eq:word_ready}
\end{equation}
In causal autoregressive and block-diffusion decoding, this happens as soon as boundary token $b_m + 1$ is emitted. When $\mathrm{Ready}(w_m, t) = 1$, we pass the partial text to Jev with uncommitted diffusion slots shown as mask placeholders. Jev puts the span into one of six categories (count, object, attribute, relation, negation and non-visual), or into a transient pending state on partial canvases. If the head noun of the split numeral is still masked, we push the numeral to a watch queue. We then re-checked it up to three times in a $\pm 3$-token window to identify the corresponding noun and form an entity-value claim.

Monitoring recall and delay were measured on the closed-loop long-form trajectories ($200$ descriptions each for Dream-VL-7B and for both Qwen3-VL-8B and Qwen3-VL-32B, and $100$ for LLaDA-V-8B). We also checked a fixed Dream-VL-7B trace with $200$ descriptions ($11{,}203$ total words, with $2{,}439$ sent for visual checks). Here syntactic delay is $\delta = t_{\mathrm{flag}} - t_{\mathrm{complete}}$, and human-verifiable lag is $\ell = \max(0, t_{\mathrm{flag}} - t_{\mathrm{verifiable}})$.

\subsection{Evidence arbitration and probability calibration}

Each flagged claim is associated with a bounded candidate set $\mathcal{C}$ of size $K = |\mathcal{C}|$ (discrete counts, binary presence, or task options for visual claims; $\{\text{valid}, \text{invalid}\}$ for intermediate reasoning steps; $\{\text{true}, \text{false}, \text{unknown}\}$ for ProofWriter conclusions). By the commit step $t^*$, the active generator has already computed logits over the candidate token forms for $v \in \mathcal{C}$. It provides an internal commit-step distribution $p_{\mathrm{gen}}(v \mid I, s_{t^*})$ in the same forward pass. Write-time verification is done by combining the internal prior of the active generator with external evidence $p_{\mathrm{ext}}(v \mid E)$ via reliability-weighted log-opinion pooling \citep{dawid1979maximum}:
\begin{equation}
p_{\mathrm{post}}(v \mid I, s_{t^*}, E) \propto \tilde{p}_{\mathrm{gen}}(v \mid I, s_{t^*})^{w_{\mathrm{gen}}} \cdot \tilde{p}_{\mathrm{ext}}(v \mid E)^{w_{\mathrm{ext}}}, \qquad w_s = \max\!\left(0,\; \log\frac{(K - 1)\hat{a}_s}{1 - \hat{a}_s}\right),
\label{eq:prior_fusion}
\end{equation}
where $\tilde{p}_s(v) = (1 - \varepsilon_s)p_s(v) + \varepsilon_s / K$ uses Laplace smoothing and $\hat{a}_s$ is the empirical accuracy of each source computed on the $30\%$ development split (details of smoothing and detector score grids in Supplementary Section S6).

External visual evidence $\tilde{p}_{\mathrm{ext}}(v \mid E)$ pairs Gemini Decision ($p_{\mathrm{vis}}$) with Grounding DINO ($d$) under a single consensus-versus-conflict rule. If both visual sources agree, no Tier 2 text arbitration is invoked: if they match $v_{\mathrm{written}}$, decoding proceeds unchanged. If they agree on an alternative $v \neq v_{\mathrm{written}}$, $\tilde{p}_{\mathrm{ext}}$ directly combines their smoothed distributions in closed form. On the other hand, when the visual sources are in conflict, the text-only Jev arbiter (jev-1.13.0) scores $\mathcal{C}$ from $p_{\mathrm{vis}}$ and $d$. It outputs either categorical probabilities $p_{\mathrm{arb}}$ (weighted by non-abstention mass $1 - p_{\mathrm{abstain}}$ if there is an abstain option) or a binary contradiction probability $p_{\mathrm{wrong}}$:
\begin{equation}
v_{\mathrm{arb}} = \arg\max_{v \in \mathcal{C}} p_{\mathrm{arb}}(v \mid q, p_{\mathrm{vis}}, d), \qquad p_{\mathrm{wrong}} = P_{\mathrm{arb}}\!\left(\text{wrong} \;\middle|\; v_{\mathrm{written}}, p_{\mathrm{vis}}, d\right).
\label{eq:arbiter}
\end{equation}
An override $v^* = \arg\max_{v \in \mathcal{C}} p_{\mathrm{post}}(v) \neq v_{\mathrm{written}}$ is accepted if $p_{\mathrm{post}}(v^*) - p_{\mathrm{post}}(v_{\mathrm{written}}) \ge \gamma_{\mathrm{dev}}$, where the margin threshold is set on the $30\%$ development split.

Long-form count verification (\cref{tab:longform}a, \cref{fig:longform}a) verifies claims over $\mathcal{C} = \{1, \dots, 6\}$ and excludes the surface word ``one'' ($v_{\mathrm{written}} = 1$) to preserve pronominal uses. Open-pool four-turn dialogues (\cref{tab:multiturn_qa}a, \cref{fig:multiturn_qa}a,b) evaluate all six 7B--32B generators over $\mathcal{C} = \{1, \dots, 8\}$ from external visual distributions. Closed three-candidate controls are shown in Supplementary Table S6. We conduct nested ablations of \cref{eq:prior_fusion} while keeping the same Tier 1 claim monitoring and Turn 1 prompts. These either remove the generator prior in the external-only arbitration ($w_{\mathrm{gen}} = 0$) or remove Jev in the arbiter-free sensory pooling ($\tilde{p}_{\mathrm{gen}}$ fused with Gemini Decision and Grounding DINO). We also explore the complementary open-weight detector fusion of $\tilde{p}_{\mathrm{gen}}$ and Grounding DINO and OWLv2 without Gemini Decision or Jev.

In open-domain object hallucination control (\cref{tab:hallucination_nlp}a, \cref{fig:longform}d), single-source Gemini Decision binary presence checks trigger object-span remasking at a fixed threshold of $P(\text{absent}) \ge 0.80$. On the nine single-turn visual QA benchmarks (\cref{tab:multiturn_qa}b, Supplementary Table S7), calibrated visual verification replaces an answer when $p_{\mathrm{vis}}(v_{\mathrm{written}} \mid I, q) < \tau_{\mathrm{dev}}$, where $\tau_{\mathrm{dev}}$ is chosen per benchmark on its $30\%$ development split. We also tested open-tool arbitration (Qwen2.5-VL-3B-Instruct plus Grounding DINO base at $0.35$, without Gemini Decision), single-source Jev arbitration over Qwen2.5-VL-3B-Instruct and Gemini Decision, and multi-source arbitration adding Grounding DINO. In all three arbitration modes, the Jev argmax candidate is taken when at least one external source disagrees with $v_{\mathrm{written}}$ ($43\%$ of pooled items).

We evaluated calibration on unscaled candidate probabilities, and used the development splits to pick intervention thresholds and reliability weights. The $N$ evaluated claims were split into $M = 10$ equal-width bins $B_b$ satisfying $(b - 1)/M \le p < b/M$ (putting probability $1$ in $B_{10}$, with empty bins contributing zero). Within bin $B_b$, the mean predicted probability is $\mathrm{conf}(B_b)$ and the empirical event frequency is $\mathrm{acc}(B_b)$. Ten-bin expected calibration error (ECE) \citep{guo2017calibration} and Brier score (BS) \citep{brier1950verification} are
\begin{equation}
\mathrm{ECE} = \sum_{b=1}^{M} \frac{|B_b|}{N} \bigl|\mathrm{acc}(B_b) - \mathrm{conf}(B_b)\bigr|, \qquad \mathrm{BS} = \frac{1}{N} \sum_{i=1}^{N} (p_i - y_i)^2.
\label{eq:ece_brier}
\end{equation}
Categorical count evaluations were performed using the multiclass Brier score on the set of candidate indicator vectors. If predictions are sorted in decreasing confidence $c_{(1)} \ge \dots \ge c_{(N)}$ and selective risk $\hat{r}(k/N)$ is the empirical error rate of the top $k$ selected items \citep{geifman2017selective}, then the area under the risk-coverage curve is:
\begin{equation}
\mathrm{AURC} = \frac{1}{N} \sum_{k=1}^{N} \hat{r}\!\left(\frac{k}{N}\right).
\label{eq:aurc}
\end{equation}
The spatial and source-coalition Shapley decompositions \citep{shapley1953value,lundberg2017unified,lundberg2020local} for our case studies are presented in Supplementary Section S6 and Supplementary Table S5.

\subsection{State updates and continuation}

Once an override $v^* \neq v_{\mathrm{written}}$ is accepted at step $t^*$, we update the live generative state before the model keeps decoding. For Dream-VL-7B, the entity-scoped update will overwrite the target numeral span $S_{\mathrm{claim}}$ and any committed count mentions of the same category. Next, we remask all unverified non-anchor tokens from $a_{\mathrm{claim}} - 3$ to $b_{\mathrm{claim}} + 3$ for confidence-ordered denoising, and we put negative-infinity logits on rejected numeral tokens only at slots that modify the target entity. The sequence-wide exclusion suppresses rejected numeral token IDs across all remaining canvas positions. We tried this scope on Dream-VL-7B, and we used it in the main runs on LLaDA-V-8B, LaViDa-LLaDA-8B and Dimple-7B. On Dream-VL-7B, we also compared these write-time scopes to source-position updates (replacing $S_{\mathrm{claim}}$ alone) and to post-hoc single-span or global edits using the exact same arbitration decisions (\cref{tab:longform}b).

For block-diffusion DiffusionVL-Qwen2.5VL-7B, $v^*$ is clamped in the active eight-token block and the unverified block tokens are re-denoised for eight steps before entering the KV cache. On causal autoregressive decoders, we use a logit processor to swap the numeral at $t^*$ and refresh the prefix KV cache if local inflection changes, and then we keep decoding greedily with either sequence-wide numeral suppression or source-position replacement alone. For object hallucination ($P(\text{absent}) \ge 0.80$), we remask the flagged noun phrase in a $\pm 1$-token window and block rejected noun token IDs on Dream-VL-7B. LLaDA-V-8B takes the highest-logit allowed token. For batch runs, we replayed each triggered trajectory deterministically from $t^*$ from cached decisions. We logged API P50/P95/P99 latencies, verifier tokens, trigger rates, and generator continuation latency separately (Supplementary Section S7).

\subsection{Evaluation protocols}

Long-form description benchmarks included $n = 200$ multi-instance COCO validation photographs \citep{coco2014} per generator ($n = 100$ on LLaDA-V-8B) where the prompt was to generate two-to-three sentence descriptions of the main visible object counts. Non-crowd count claims were eligible if they included written numerals of at least two and gold COCO counts between one and six. To get the primary per-description count score, we averaged claim accuracy in each description and gave $1.0$ when no eligible claim appeared (companion $1\text{--}6$ scores also included written ``one''). We measured initial wrong-count prevalence across initial flagged count claims over $\{1, \dots, 6\}$. \cref{tab:longform}a and \cref{tab:ed_scope}b rescued and damaged counts are accepted replacement plans (wrong-to-right or right-to-wrong against COCO annotations; a stricter variant also required Grounding DINO tiny at $0.35$ to match $v^*$).

We re-scored each description from scratch after continuation. Explicit claim denominators could thus change if continuations dropped numerals ($56$ target claims on Dream-VL-7B before editing versus $54$ after entity-scoped updates and $47$ after sequence-wide exclusion). We also ran collateral checks to separate damaged accurate non-target counts from total altered non-target counts, and to check non-target category retention and copula-numeral grammatical agreement. Object hallucination benchmarks include AMBER-gen ($n = 250$ overall and $n = 44$ edited \citep{wang2023amber}) for per-description CHAIR and Cog, as well as Cover and word count plus hallucination incidence for CHAIR greater than zero. We also ran COCO CHAIR evaluations \citep{rohrbach2018chair} ($n = 500$ on Dream-VL-7B and $n = 200$ on LLaDA-V-8B) to measure $\mathrm{CHAIR}_{\mathrm{s}}$, $\mathrm{CHAIR}_{\mathrm{i}}$, and object recall.

To test compositional multi-turn propagation, we divided $n = 400$ four-turn COCO dialogues into $123$ development and $277$ held-out dialogues ($160$ held-out of $167$ on LLaDA-V-8B). Here, $n = 300$ six-turn VisDial v1.0 conversations ($382$ COCO-verifiable turns: $338$ presence and $44$ count) were used on Dream-VL-7B \citep{das2017visdial}. For each four-turn dialogue, the initial object count was queried in Turn 1 and conditional $\pm 1/\pm 2$ arithmetic was queried in Turn 2. These were followed by an unscored Turn 3 distractor summary and a Turn 4 prompt to re-verify the exact count of the image. Primary dialogue accuracy weighted category-count clusters $(e, k_{\mathrm{gold}})$ equally in Turns 1 and 2 and in Turn 4, alongside unweighted accuracy per turn. Both write-time verification and post-hoc Turn 1 editing ran at $4.00$ generator decodes per dialogue, the same as unchecked decoding (one turn generated per decode; verifier request budgets are listed in \cref{tab:ed_latency}c). Post-hoc regeneration of Turns 2--4 required $4.09\text{--}5.47$ decodes for both deterministic and stochastic runs.

We tested the attribute and schema boundaries on five-field scene entries ($n = 400$ natural COCO with $277$ held-out). The programmatic suites include $n = 360$ count and $160$ spatial position, and also $160$ crop color and $270$ binary presence items (Supplementary Table S8). We also evaluated the single turn visual reasoning on $4{,}724$ Dream-VL-7B and $4{,}062$ LLaDA-V-8B held-out questions on $30\%/70\%$ image-disjoint splits (Supplementary Table S7 and Supplementary Section S7). Perception and counting suites consist of POPE \citep{pope2023}, MME-4 \citep{mme2023}, CountBenchQA \citep{paiss2023countbench,beyer2024paligemma} and TallyQA \citep{acharya2019tallyqa}, and VSR \citep{vsr2023} and AMBER discriminative \citep{wang2023amber}. For compositional and quantitative visual reasoning, we used GQA \citep{hudson2019gqa}, ChartQAPro \citep{masry2025chartqapro}, and MathVista testmini \citep{lu2024mathvista}.

Step localization evaluated causal prefixes $s_0, \dots, s_k$ (withholding $s_{>k}$) on ProcessBench ($n = 1{,}000$, $715$ held-out \citep{zheng2024processbench}; plus an $n = 3{,}400$/$2{,}371$ Jev full-solution reference) with first-error harmonic F1. VisualProcessBench ($n = 1{,}000$ \citep{wang2025visualprocessbench}) used step-error macro-F1. Pure text control was done with Qwen3-VL-8B on $30\%/70\%$ development and held-out splits (Supplementary Section S7). On IFEval ($n = 541$, $387$ held-out \citep{zhou2023ifeval}), online logit masks enforced $261$ prefix-decidable instructions by masking tokens during decoding and allowing one turn-end retry for sequence-final constraints. Neural verification was used for $524$ non-language prompts ($803$ constraints). ProofWriter evaluations covered $n = 200$ items across depths $1, 2, 3, 5$ ($137$ held-out), plus an $n = 600$ depth $0\text{--}5$ direct evaluation with $n = 562$ complete probability vectors \citep{tafjord2021proofwriter}. At sentence boundaries, we evaluated the greedy step and two $T = 0.7$ continuations for step resampling and hybrid conclusion fallback, and terminal three-way selection. For MuSiQue ($n = 200$, $131$ held-out \citep{trivedi2022musique}), Hop-1 checks verified the bridge entity against the cited paragraph ($1$-of-$20$ selection if the citation check failed). Verified prefixes were then matched to $1$-of-$20$ Hop-2 supporting-paragraph selections to only condition on the $1\text{--}2$ selected paragraphs for Hop-2 generation.

The surgical video verification used actual cataract surgery video clips from the public \texttt{cataract\_\-surgery\_\-vlm\_\-eval} benchmark split strictly by \texttt{parent\_\-video\_\-id}. We had $n = 25$ development clips for calibrating source weights $w_s$ and decision margin $\gamma_{\mathrm{dev}}$, and $n = 50$ held-out test clips for instrument identification and non-instrument surgical phase and clinical reasoning tracks. Eight equally spaced frames ($336 \times 336$) were encoded once per clip by Qwen2.5-VL-7B-Instruct, SurgVidLM (stage-2 checkpoint \citep{surgvidlm2025}), or Qwen3-VL-8B-Instruct in \texttt{bfloat16}. To support single-pass online rollback on Qwen2.5-VL-7B, we maintained the full video prompt KV cache via an M-RoPE-safe text-only KV-cache operator and restored 3D \texttt{rope\_\-deltas} with specified \texttt{cache\_\-position} and 3D \texttt{position\_\-ids} upon cropping only the generated text suffix and replaying context-encoded replacement tokens. This matched full re-prefill Top-3 logits in \texttt{bfloat16} without recomputing video KV states. External evidence combined local SigLIP (\texttt{siglip-so400m-patch14-384} \citep{zhai2023siglip}) and Gemini Decision over $M \in \{1, 3, 5, 7\}$ sampled keyframes per 4\,s clip. Two-turn consultations consisted of Turn 1 committing the instrument or clinical observation and Turn 2 conditioning on the raw, post-hoc edited, or write-time updated Turn-1 state. To assess cross-specialty generalization beyond cataract surgery, we applied the identical $M = 1$ center-frame verification protocol on Qwen2.5-VL-7B to real Da Vinci robotic nephrectomy clips from EndoVis-18-VQA (eight-frame windows centered on annotated active-instrument frames, split strictly by surgical sequence into $n = 25$ development clips from four procedures and $n = 50$ held-out test clips from nine disjoint procedures).

\subsection{Statistical analysis}

Bootstrap resampling respected semantic clusters for counterfactual experiments ($C = 106$ or $48$), category-count clusters for compositional dialogue, and images or prompts for item-level endpoints ($N = 100$ to $2{,}400$), after averaging repeated continuations ($R$) within each unit beforehand. We computed two-sided 95\% confidence intervals using non-parametric paired bootstrap with shared index draws across paired arms: $10{,}000$ resamples for commitment dynamics and counterfactual tests, and $2{,}000$ resamples for descriptions, AMBER-gen, dialogue clusters, visual QA, and closed-loop text tasks. We conducted exact two-sided McNemar tests for paired binary discordances. We conducted two-sided Monte Carlo sign-flip permutation tests ($10^5$ draws) for continuous contrasts. We also computed the maximum calibration error ($\mathrm{MCE} = \max_b |\mathrm{acc}(B_b) - \mathrm{conf}(B_b)|$), the selective risk at $80\%$ coverage in addition to the ten-bin ECE and Brier score and AURC for all the $17$ verification modules. All the development-calibrated parameters ($\tau_{\mathrm{dev}}$ and $w_s$) were estimated using the $30\%$ development splits before the held-out evaluation (Supplementary Section S7).

\subsection*{Data availability}

All the benchmark datasets used in this work are public and available from their original sources. The visual description and dialogue suite is composed of Microsoft COCO 2014 validation images and annotations (\url{https://cocodataset.org}), AMBER (\url{https://github.com/junyangwang0410/AMBER}), and VisDial v1.0 (\url{https://visualdialog.org}). Single-turn visual QA and perception suites comprise Visual Spatial Reasoning (\url{https://github.com/cambridgeltl/visual-spatial-reasoning}), VQAv2 (\url{https://visualqa.org}), MME (\url{https://github.com/BradyFU/Awesome-Multimodal-Large-Language-Models}), POPE (\url{https://github.com/AoiDragon/POPE}), CountBenchQA and PaliGemma (\url{https://huggingface.co/datasets/vikhyatk/CountBenchQA}), TallyQA (\url{https://github.com/manoja328/tallyqa}), GQA (\url{https://cs.stanford.edu/people/dorarad/gqa}), ChartQAPro (\url{https://huggingface.co/datasets/ahmed-masry/ChartQAPro}), and MathVista (\url{https://mathvista.github.io}). Process supervision and text suites consist of ProcessBench (\url{https://huggingface.co/datasets/Qwen/ProcessBench}), VisualProcessBench (\url{https://huggingface.co/datasets/Weiyun1025/VisualProcessBench}), IFEval (\url{https://huggingface.co/datasets/google/IFEval}), ProofWriter (\url{https://allenai.org/data/proofwriter}), and MuSiQue (\url{https://github.com/stonybrooknlp/musique}). Surgical video evaluations used real cataract surgery clips from \texttt{cataract\_\-surgery\_\-vlm\_\-eval} (\url{https://huggingface.co/datasets/shahedm2001/cataract_surgery_vlm_eval}) and Da Vinci robotic nephrectomy clips from EndoVis-18-VQA (\url{https://huggingface.co/datasets/daijing1023/Endovis18-VQA}; frames from \url{https://huggingface.co/datasets/BeileiCui/EndoVis18}). Evaluation splits, cached candidate probability distributions of the processed evaluations, and replay trajectories of our study are archived for peer review and will be uploaded into a persistent public repository (Zenodo) after publication.

\subsection*{Code availability}

Write-time state verification software, decoder adapters for diffusion and autoregressive models, reliability-weighted fusion scripts and statistical analysis code are archived for peer review and will be made available in a persistent public repository under an open-source license after publication.

\subsection*{Use of large language models}

Large language model tooling (OpenAI Codex / GPT-6.1 and Google Gemini via the Antigravity CLI) was employed for coding/debugging help, formatting, and assisting with writing organization and language polish while preparing this manuscript. No experimental data, numerical results, or scientific figure generation or modification was performed using these tools. Code, analyses, citations, and text have been cross-verified by the authors, who are fully responsible for the contents of this manuscript.



\clearpage

\phantomsection
\addcontentsline{toc}{section}{Extended Data}
\section*{Extended Data}\label{sec:extended_data}

\makeatletter
\newcommand{\RegisterDynamicCrefType}[3]{%
  \expandafter\gdef\csname cref@#1@name\endcsname{#2}%
  \expandafter\gdef\csname cref@#1@name@plural\endcsname{#3}%
  \expandafter\gdef\csname Cref@#1@name\endcsname{#2}%
  \expandafter\gdef\csname Cref@#1@name@plural\endcsname{#3}%
  \@crefdefineformat{#1}%
  \@crefrangedefineformat{#1}%
  \@crefdefinemultiformat{#1}%
  \@crefrangedefinemultiformat{#1}%
}
\RegisterDynamicCrefType{edfigure}{Extended Data Fig.}{Extended Data Figs.}
\RegisterDynamicCrefType{edtable}{Extended Data Table}{Extended Data Tables}
\immediate\write\@auxout{%
  \string\@ifundefined{cref@edfigure@format}{%
    \string\gdef\string\cref@edfigure@name{Extended Data Fig.}%
    \string\gdef\string\cref@edfigure@name@plural{Extended Data Figs.}%
    \string\gdef\string\Cref@edfigure@name{Extended Data Fig.}%
    \string\gdef\string\Cref@edfigure@name@plural{Extended Data Figs.}%
    \string\@crefdefineformat{edfigure}%
    \string\@crefrangedefineformat{edfigure}%
    \string\@crefdefinemultiformat{edfigure}%
    \string\@crefrangedefinemultiformat{edfigure}%
    \string\gdef\string\cref@edtable@name{Extended Data Table}%
    \string\gdef\string\cref@edtable@name@plural{Extended Data Tables}%
    \string\gdef\string\Cref@edtable@name{Extended Data Table}%
    \string\gdef\string\Cref@edtable@name@plural{Extended Data Tables}%
    \string\@crefdefineformat{edtable}%
    \string\@crefrangedefineformat{edtable}%
    \string\@crefdefinemultiformat{edtable}%
    \string\@crefrangedefinemultiformat{edtable}%
  }{}%
}
\makeatother

\setcounter{figure}{0}
\setcounter{table}{0}
\renewcommand{\thefigure}{\arabic{figure}}
\renewcommand{\thetable}{\arabic{table}}
\renewcommand{\theHfigure}{ED\arabic{figure}}
\renewcommand{\theHtable}{ED\arabic{table}}
\crefalias{figure}{edfigure}
\crefalias{table}{edtable}
\captionsetup[figure]{name={Extended Data Fig.}}
\captionsetup[table]{name={Extended Data Table}}

\begin{figure*}[!p]
\centering
\includegraphics[width=0.92\textwidth,height=0.60\textheight,keepaspectratio]{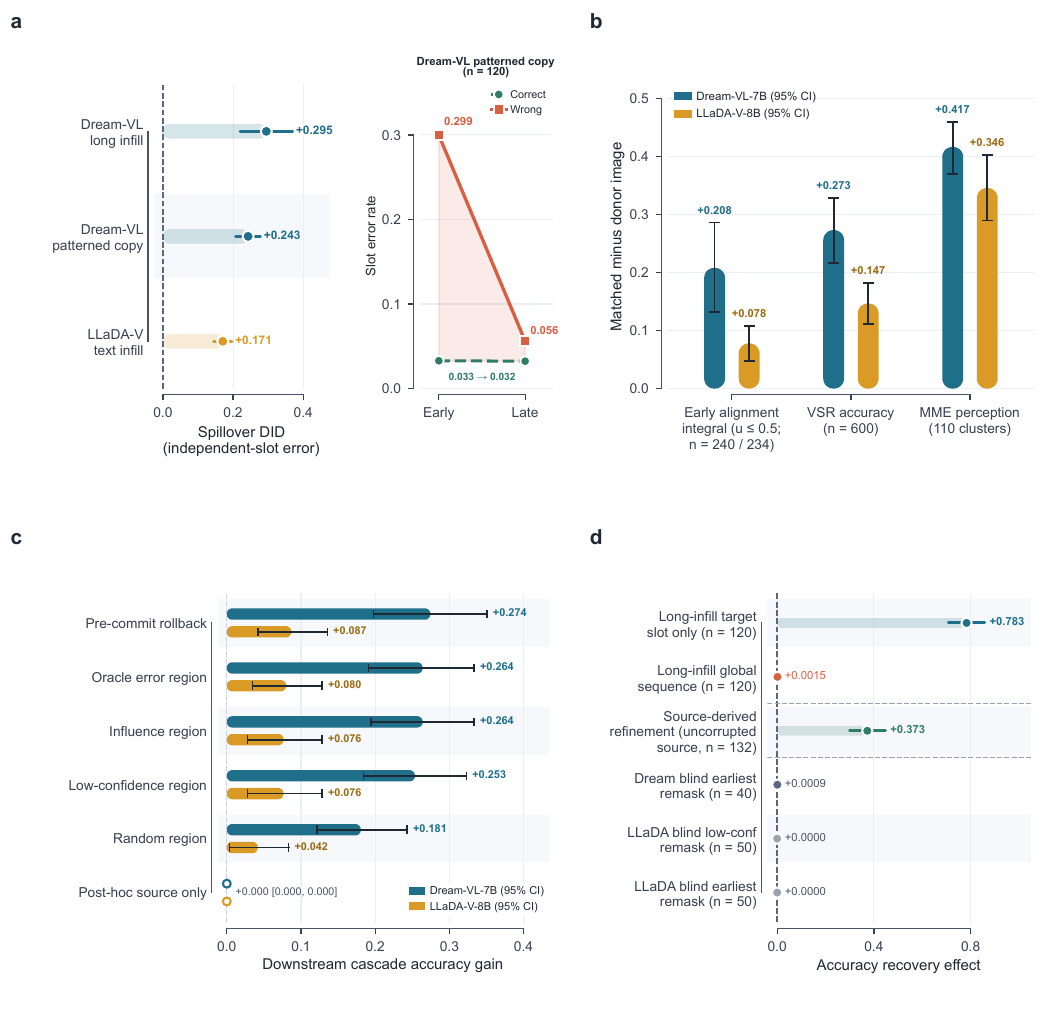}
\caption{\textbf{Controlled text error cascades, donor-image visual grounding diagnostics and known-error state-repair scopes.} \textbf{a}, Difference-in-differences ($\Delta_{\mathrm{DID}}$) spillover estimates on controlled non-visual sequence generation ($n = 120$ prompts per condition, $P = 2 \times 10^{-5}$) for LLaDA-V-8B controlled text infilling ($+0.171$ [$+0.145, +0.196$]), Dream-VL-7B patterned sequence copying ($+0.243$ [$+0.207, +0.278$]) and Dream-VL-7B long text infilling ($+0.295$ [$+0.220, +0.370$]), alongside the four-condition slot-error breakdown for Dream-VL-7B patterned copying ($0.033$/$0.032$ early/late valid; $0.299$ early wrong; $0.056$ late wrong). \textbf{b}, Active visual-evidence entry tested by swapping matched photographs for donor photographs while holding partial text fixed: early alignment integral ($u \le 0.5$) of $+0.208$ [$+0.132, +0.287$] on Dream-VL-7B ($n = 240$) and $+0.078$ [$+0.048, +0.108$] on LLaDA-V-8B ($n = 234$), with final accuracy drops on VSR ($+0.273$ and $+0.147$, $n = 600$) and MME perception ($+0.417$ and $+0.346$, $110$ clusters). \textbf{c}, Downstream cascade accuracy gain across six state-repair scopes over $n = 48$ development clusters with known injected source errors at equal forward-pass budgets ($+66$ on Dream-VL-7B; $+6$ on LLaDA-V-8B): post-hoc source remasking ($+0.000$ both), random-region ($+0.181$/$+0.042$), low-confidence region ($+0.253$/$+0.076$), influence-region reconstruction ($+0.264$/$+0.076$), oracle region ($+0.264$/$+0.080$) and pre-commitment rollback ($+0.274$/$+0.087$). \textbf{d}, Post-hoc source-remasking local target-slot recovery ($+0.783$, $n = 120$) versus global sequence recovery ($+0.0015$, $n = 120$), source-derived refinement ($+0.373$, $n = 132$), and blind remasking controls without external verification ($+0.0009$ Dream-VL-7B, $n = 40$; $+0.0000$ LLaDA-V-8B, $n = 50$ each).}
\label{fig:ed_text_grounding}
\end{figure*}

\begin{figure*}[!htbp]
\centering
\includegraphics[width=\textwidth]{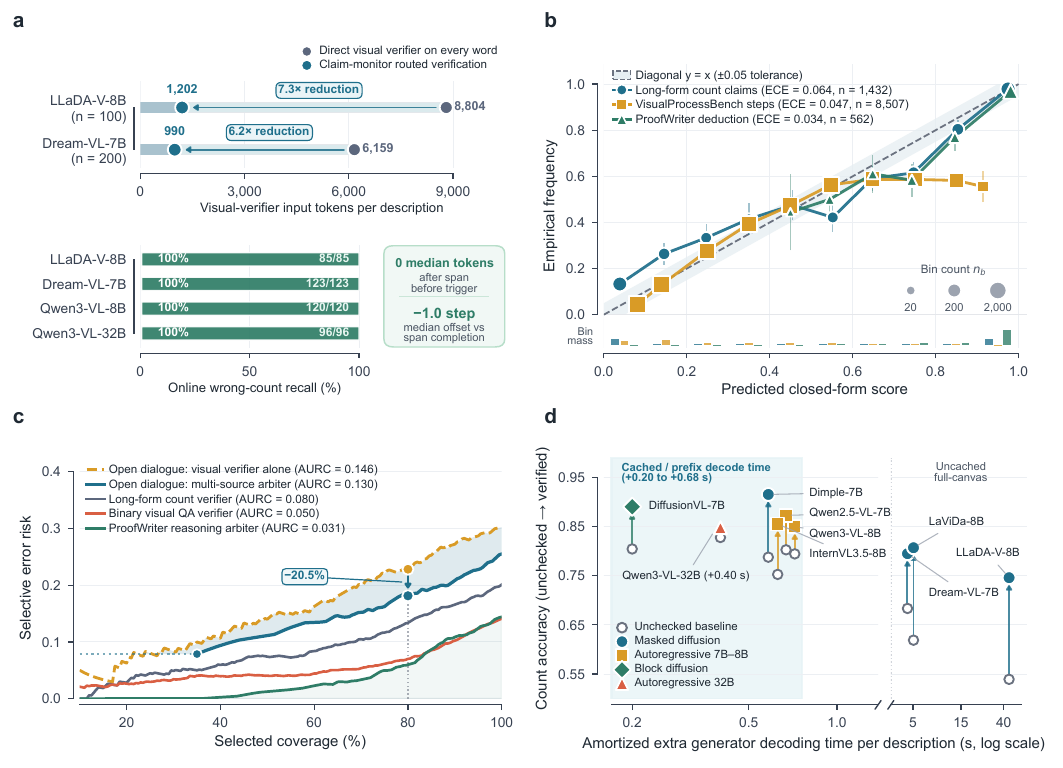}
\caption{\textbf{Claim detection reduces visual-verifier input, and candidate probabilities calibrate selective correction.} \textbf{a}, Visual-verifier input tokens per description under word-level probing versus Jev claim-monitor selection ($7.3$-fold and $6.2$-fold reductions on LLaDA-V-8B and Dream-VL-7B, top). Bottom bars are wrong-count recall ($100\%$ across LLaDA-V-8B, Dream-VL-7B, Qwen3-VL-8B and Qwen3-VL-32B) with zero emitted tokens of lag on autoregressive backbones. \textbf{b}, Ten-bin reliability diagrams of empirical accuracy versus predicted probability of count claims, VisualProcessBench steps, and ProofWriter deductions (full 17-module metrics in Supplementary Table S2). Bin size is proportional to bin count. Whiskers are one binomial standard error. Lower bars are bin mass. Bins with fewer than five items are omitted. The shaded diagonal is $\pm 0.05$. \textbf{c}, Selective risk-coverage curves of five representative visual and reasoning verifiers (Supplementary Table S2). Coverage is the fraction of claims retained for decision. Risk is the error rate of the retained claims. \textbf{d}, Mean per-description count score versus amortized extra generator decoding time for nine VLMs ($+0.20\text{ s}$ to $+0.68\text{ s}$ for KV-cached backbones; module latencies in \cref{tab:ed_latency}a).}
\label{fig:mechanics}
\end{figure*}

\begin{figure*}[!htbp]
\centering
\includegraphics[width=\textwidth]{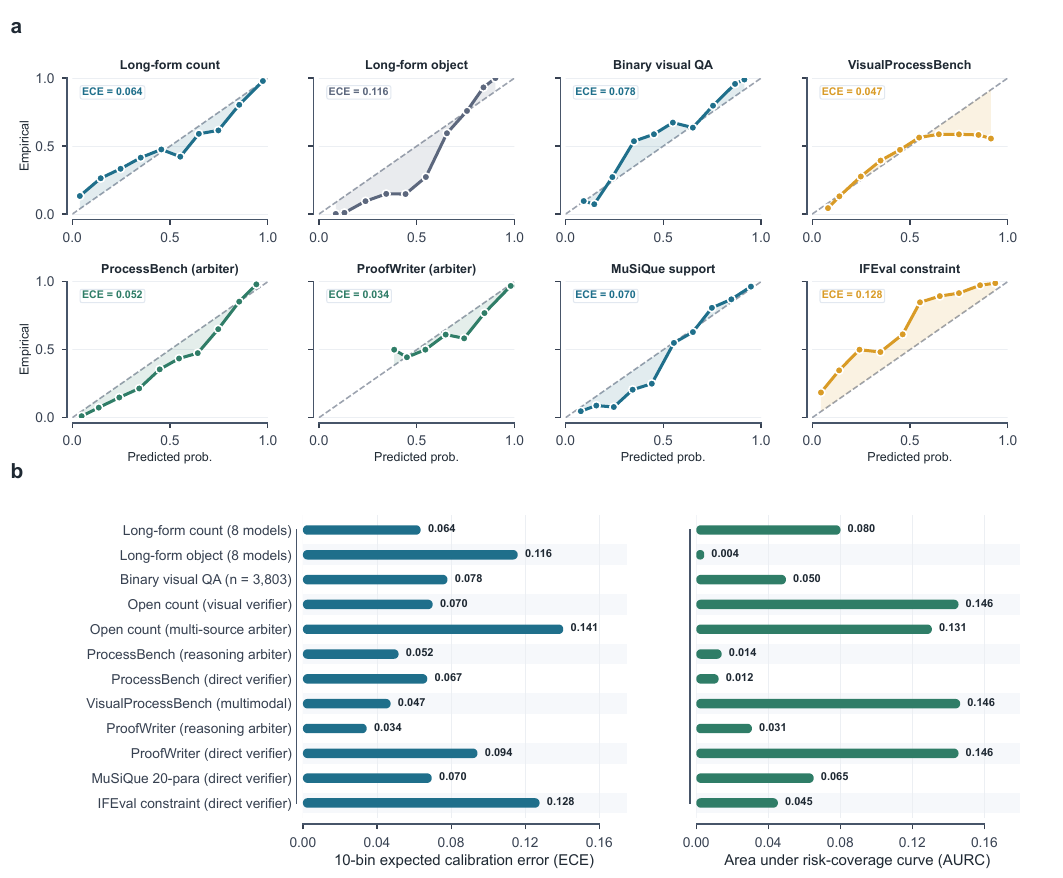}
\caption{\textbf{Empirical calibration and selective risk-coverage summary across visual and text verifiers.} \textbf{a}, Ten-bin reliability diagrams for unscaled candidate probabilities on eight representative verification tasks: long-form count error ($n = 1{,}432$, $\mathrm{ECE} = 0.064$, $\mathrm{Brier} = 0.138$), long-form object absence ($n = 5{,}174$, $\mathrm{ECE} = 0.116$, $\mathrm{Brier} = 0.036$), Binary visual QA ($n = 3{,}803$, $\mathrm{ECE} = 0.078$, $\mathrm{Brier} = 0.104$), VisualProcessBench step validity ($n = 8{,}507$, $\mathrm{ECE} = 0.047$, $\mathrm{Brier} = 0.180$), ProcessBench prefix reasoning arbiter ($n = 4{,}696$, $\mathrm{ECE} = 0.052$, $\mathrm{Brier} = 0.058$), ProofWriter three-way entailment reasoning arbiter ($n = 562$, $\mathrm{ECE} = 0.034$, $\mathrm{Brier} = 0.195$), MuSiQue 20-paragraph support ($n = 400$, $\mathrm{ECE} = 0.070$, $\mathrm{Brier} = 0.118$) and IFEval neural constraint verification ($n = 803$, $\mathrm{ECE} = 0.128$, $\mathrm{Brier} = 0.091$). \textbf{b}, Summary comparison of ten-bin expected calibration error (ECE) and area under the selective risk-coverage curve (AURC) for 12 visual and pure-text verification tasks (full 17-module metrics in Supplementary Table S2).}
\label{fig:ed_calibration}
\end{figure*}

\begin{figure*}[!htbp]
\centering
\includegraphics[width=\textwidth]{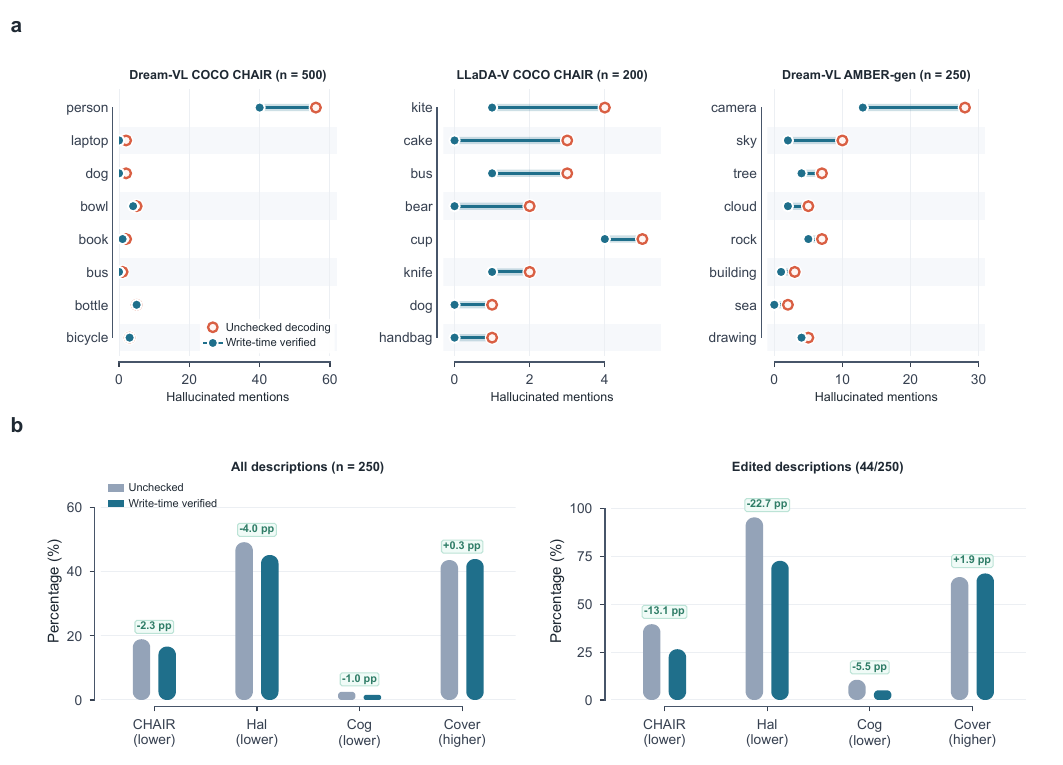}
\caption{\textbf{Category-level object suppression and generative hallucination reductions under write-time object-span remasking.} \textbf{a}, Counts of the top eight suppressed hallucinated object categories before and after write-time object-span remasking ($P(\text{absent}) \ge 0.80$) for Dream-VL-7B COCO CHAIR captions ($n = 500$, $28/28 = 100.0\%$ true-hallucination precision), LLaDA-V-8B COCO CHAIR captions ($n = 200$, $13/15 = 86.7\%$ precision) and Dream-VL-7B out-of-COCO AMBER generative descriptions ($n = 250$, $48/51 = 94.1\%$ precision across $44$ edited descriptions). \textbf{b}, Paired comparison of unchecked and write-time verified descriptions on AMBER generative evaluation for all $n = 250$ photographs (per-description means: CHAIR $18.94\% \to 16.64\%$, Hal $49.20\% \to 45.20\%$, human-annotated Cog $2.55\% \to 1.59\%$, Cover $43.62\% \to 43.96\%$) and on the $n = 44$ edited subset (per-description means: CHAIR $39.61\% \to 26.53\%$, Hal $95.45\% \to 72.73\%$, Cog $10.55\% \to 5.07\%$ and Cover $64.23\% \to 66.14\%$, as in \cref{tab:hallucination_nlp}a).}
\label{fig:ed_hallucination}
\end{figure*}

\begin{figure*}[!htbp]
\centering
\includegraphics[width=\textwidth]{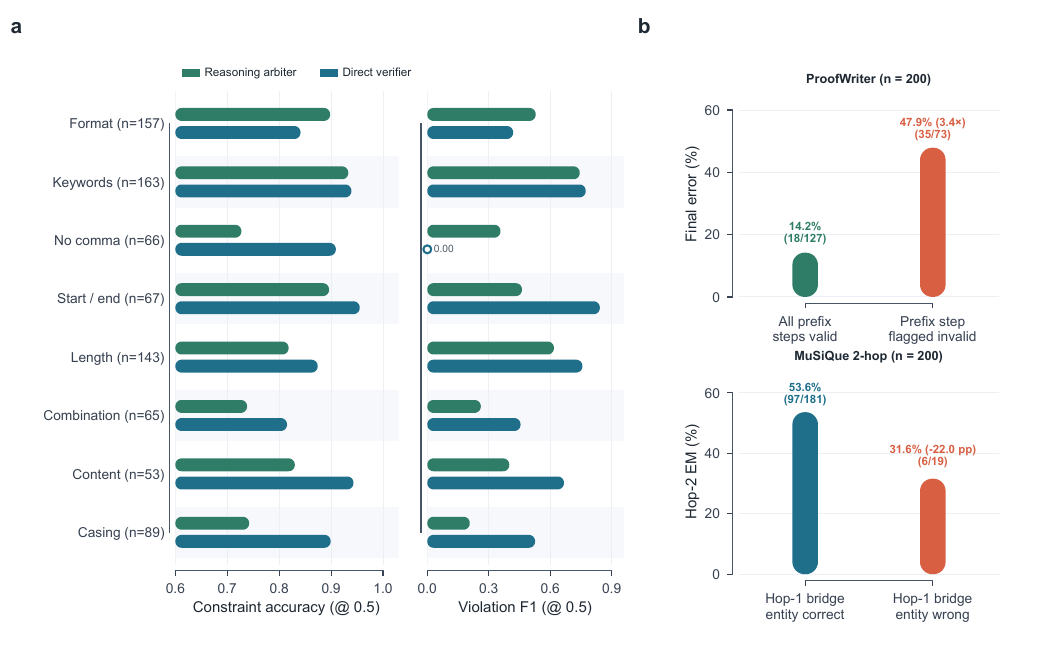}
\caption{\textbf{Instruction-family neural verification profile and prefix-stratified error rates in pure-text reasoning.} \textbf{a}, Verification accuracy and violation F1 at threshold $0.50$ for eight non-language IFEval constraint families ($n = 803$ constraints across $524$ prompts: formatting constraints $n = 157$, keywords $n = 163$, no-comma $n = 66$, start/end $n = 67$, length $n = 143$, combination $n = 65$, content $n = 53$ and character casing $n = 89$) for the Jev reasoning arbiter ($0.898$ versus $0.841$ for formatting constraints) and the direct verifier ($0.899$ versus $0.742$ for character casing; $0.874$ versus $0.818$ for length constraints). \textbf{b}, Downstream error rates stratified by prefix status in Qwen3-VL-8B pure-text generation: ProofWriter final entailment error rate in trajectories with a prefix step flagged by the reasoning arbiter ($47.9\%$, $35/73$) compared to trajectories without flagged steps ($14.2\%$, $18/127$; $3.4$-fold association, $n = 200$), and MuSiQue unchecked Hop-2 exact match when the Hop-1 bridge entity is correct ($53.6\%$) compared to when it is not ($31.6\%$; $-22.0$ pp difference, $n = 200$).}
\label{fig:ed_nlp_breakdown}
\end{figure*}

\FloatBarrier

\begin{table*}[!htbp]
\centering
\caption{\textbf{Count scores and collateral changes under write-time verification.} \textbf{a} Mean per-description count score of extracted claims with written numerals $\ge 2$ and gold counts $1\text{--}6$, assigning $1.0$ if there is no qualifying claim ($n = 200$ photographs per generator; $n = 100$ for LLaDA-V-8B). Columns compare the results of unchecked decoding versus unified write-time state verification, with paired bootstrap 95\% confidence intervals (CIs) on $\Delta$ rescued (wrong-to-right) and damaged (right-to-wrong) accepted replacement plans, and amortized extra generator decoding per description (monitor, verifier, arbiter and detector latencies in \cref{tab:ed_latency}). Entity-scoped updates are used for write-time verification on Dream-VL-7B, active-block updates for DiffusionVL-7B, and sequence-wide exclusion of numerals for the other backbones (\cref{tab:ed_scope}). \textbf{b} Five update and editing scopes for Dream-VL-7B with the same verification decisions ($38/200$ edited descriptions; overall score $0.683$, target-entity accuracy $0.054$). Target and co-occurrence accuracies are computed based on the explicit claims in the output, so the denominators can be different for different scopes. Parentheses after the damaged non-target counts show all the claims of altered non-target counts (alt.).}
\label{tab:longform}
\footnotesize
\setlength{\tabcolsep}{1.6pt}
\renewcommand{\arraystretch}{0.96}
\begin{tabular*}{\textwidth}{@{\extracolsep{\fill}}llccccc@{}}
\toprule
\multicolumn{7}{@{}p{\textwidth}@{}}{{\textbf{a\quad Cross-paradigm and cross-scale long-form generation (7B--32B)}}} \\
\midrule
Generator & Paradigm & Raw & \makecell{Write-time\\verified} & \makecell{Paired $\Delta$\\{[}95\% CI{]}} & \makecell{Rescued /\\damaged} & \makecell{Extra gen.\\decode (s)} \\
\midrule
Dream-VL-7B$^{\text{c}}$ & Masked diff. & 0.683 & \best{0.795} & \gain{${+}0.111$} [${+}0.065, {+}0.158$] & 27 / 2 & ${+}4.40$ \\
LLaDA-V-8B$^{\text{c}}$ & Masked diff. & 0.539 & \best{0.746} & \gain{${+}0.207$} [${+}0.130, {+}0.290$] & 21 / 0 & ${+}45.23$ \\
LaViDa-8B$^{\text{a,c}}$ & Masked diff. & 0.619 & \best{0.807} & \gain{${+}0.188$} [${+}0.128, {+}0.247$] & 46 / 5 & ${+}5.05$ \\
Dimple-7B$^{\text{c}}$ & Masked diff. & 0.787 & \best{0.915} & \gain{${+}0.128$} [${+}0.080, {+}0.172$] & 29 / 0 & ${+}0.63$ \\
DiffusionVL-7B$^{\text{a,c}}$ & Block diff. & 0.804 & \best{0.890} & \gain{${+}0.086$} [${+}0.048, {+}0.128$] & 22 / 2 & ${+}0.20$ \\
\midrule
Qwen2.5-VL-7B$^{\text{c}}$ & Autoreg. & 0.802 & \best{0.873} & \gain{${+}0.070$} [${+}0.030, {+}0.110$] & 16 / 2 & ${+}0.66$ \\
InternVL3.5-8B$^{\text{c}}$ & Autoreg. & 0.752 & \best{0.855} & \gain{${+}0.102$} [${+}0.058, {+}0.147$] & 21 / 2 & ${+}0.65$ \\
Qwen3-VL-8B$^{\text{b,c}}$ & Autoreg. & 0.794 & \best{0.849} & \gain{${+}0.055$} [${+}0.022, {+}0.092$] & 18 / 2 & ${+}0.68$ \\
Qwen3-VL-32B$^{\text{b,c}}$ & Autoreg. & 0.828 & \best{0.848} & \gain{${+}0.020$} [${-}0.005, {+}0.045$] & 8 / 2 & ${+}0.40$ \\
\bottomrule
\end{tabular*}

\vspace{3pt}

\begin{tabular*}{\textwidth}{@{\extracolsep{\fill}}llcccc@{}}
\toprule
\multicolumn{6}{@{}p{\textwidth}@{}}{{\textbf{b\quad Update-scope ablation on Dream-VL-7B ($38/200$ edited; $18/18$ non-target object categories kept)}}} \\
\midrule
Update scope & Timing & \makecell{Overall score ($\Delta$)\\{[}95\% CI{]}} & \makecell{Target count\\accuracy} & \makecell{Co-occurring\\count acc.} & \makecell{Non-target\\damaged (alt.)} \\
\midrule
Entity-scoped & Write time (entity) & \makecell{\textbf{0.795} (\gain{${+}0.111$})\\{[}${+}0.065, {+}0.158${]}} & 0.648 (35/54) & \best{0.889} (8/9) & \best{0} (0) \\
Source-position & Write time (token) & \makecell{\textbf{0.795} (\gain{${+}0.111$})\\{[}${+}0.065, {+}0.158${]}} & 0.648 (35/54) & \best{0.889} (8/9) & \best{0} (0) \\
Sequence-wide & Write time (canvas) & \makecell{0.793 (\gain{${+}0.110$})\\{[}${+}0.065, {+}0.155${]}} & \best{0.745} (35/47) & 0.000 (0/8) & 6 (7) \\
Post-hoc single & Post-hoc (one span) & \makecell{0.774 (\gain{${+}0.090$})\\{[}${+}0.052, {+}0.131${]}} & 0.500 (28/56) & \second{0.857} (6/7) & \best{0} (0) \\
Post-hoc global & Post-hoc (all matches) & \makecell{0.792 (\gain{${+}0.109$})\\{[}${+}0.061, {+}0.156${]}} & \second{0.679} (38/56) & 0.429 (3/7) & \second{3} (3) \\
\bottomrule
\end{tabular*}
\par\vspace{2pt}
\parbox{\textwidth}{\scriptsize $^{\text{a}}$Full checkpoint names: LaViDa-LLaDA-8B and DiffusionVL-Qwen2.5VL-7B.\quad $^{\text{b}}$Localized Dream-VL-7B updates damaged $0/6$ accurate non-target counts, Dimple-7B damaged $0/1$ and DiffusionVL-7B block updates damaged $0/3$ (no accurate non-target count appeared on edited Qwen2.5-VL-7B or InternVL3.5-8B captions). On Qwen3-VL-8B and Qwen3-VL-32B, source-position updates damaged $0/2$ and $0/2$ accurate non-target counts, retained $13/13$ and $11/11$ non-target object categories, and reached $0.839$ [${+}0.013, {+}0.080$] and $0.838$ [${-}0.003, {+}0.028$] (\cref{tab:ed_scope}a).\quad $^{\text{c}}$Open-weight detector fusion ($p_{\mathrm{gen}}$ paired with Grounding DINO and OWLv2, without Gemini Decision or Jev) improved all eight 7B--8B generators ($0.802$ on Dream-VL-7B, $0.728$ on LLaDA-V-8B, $0.782$ on LaViDa-8B, $0.910$ on Dimple-7B, $0.879$ on DiffusionVL-7B, $0.840$ on Qwen2.5-VL-7B, $0.845$ on InternVL3.5-8B and $0.824$ on Qwen3-VL-8B); arbiter-free sensory pooling adding Gemini Decision reached $0.800$ on Dream-VL-7B, $0.744$ on LLaDA-V-8B, $0.897$ on DiffusionVL-7B and $0.855$ on InternVL3.5-8B, while omitting $p_{\mathrm{gen}}$ ($w_{\mathrm{gen}} = 0$) lowered Qwen3-VL-32B to $0.830$ ($10/7$ R/D; \cref{tab:ed_scope}b and Supplementary Table S3).}
\end{table*}

\begin{table*}[!htbp]
\centering
\caption{\textbf{Multi-turn visual dialogue verification and nine-benchmark visual reasoning ablation.} \textbf{a}, Four-turn compositional dialogues evaluated with the unified open candidate pool ($0\text{--}8, 9+$) across all six 7B--32B generators on held-out dialogues ($n = 277$; $n = 160$ on LLaDA-V-8B). Accuracy averaged over Turns 1, 2 and 4 within category-count clusters for $4.00$ generator decodes per dialogue; all-dialogue ($n = 400$), closed-candidate and stochastic results in Supplementary Table S6. \textbf{b}, Held-out accuracy on nine external visual reasoning benchmarks for Dream-VL-7B / LLaDA-V-8B with unchecked decoding and four verification conditions, as well as a direct visual-verifier reference$^{\text{c}}$. Image-level splits with nominal 30\% development and 70\% test splits. Development data is split by selected thresholds for the calibrated-verifier condition. Boldface indicates the highest displayed point estimate of the generator-coupled condition in each row.}
\label{tab:multiturn_qa}
\footnotesize
\setlength{\tabcolsep}{1.1pt}
\renewcommand{\arraystretch}{0.95}
\begin{tabular*}{\textwidth}{@{\extracolsep{\fill}}llccccc@{}}
\toprule
\multicolumn{7}{@{}p{\textwidth}@{}}{{\textbf{a\quad Four-turn open-pool visual dialogues: Turn 1${\rightarrow}$4 error persistence and write-time control ($4.00$ decodes/dialogue)}}} \\
\midrule
Generator ($n_{\text{test}}$) & \makecell{Turn 1${\rightarrow}$4\\persistence$^{\text{a}}$} & Raw & \makecell{Post-hoc\\T1 edit} & \makecell{Write-time\\verified} & \makecell{Paired $\Delta$ vs\\unchecked [95\% CI]} & \makecell{Trigger rate\\(correct/trig.)} \\
\midrule
Dream-VL-7B (277)$^{\text{d}}$ & 100\% (111/111) & 0.559 & \second{0.615} & \best{0.721} & \gain{${+}0.162$} [${+}0.106, {+}0.222$] & 20.6\% (44/57) \\
LLaDA-V-8B (160)$^{\text{a,d}}$ & 100\% (84/84) & 0.439 & \second{0.528} & \best{0.706} & \gain{${+}0.267$} [${+}0.166, {+}0.371$] & 36.2\% (43/58) \\
Qwen2.5-VL-7B (277)$^{\text{a,d}}$ & 100\% (76/76) & 0.707 & \second{0.726} & \best{0.764} & \gain{${+}0.056$} [${+}0.015, {+}0.101$] & 12.3\% (24/34) \\
InternVL3.5-8B (277)$^{\text{a,d}}$ & 95.9\% (117/122) & 0.644 & \second{0.672} & \best{0.719} & \gain{${+}0.075$} [${+}0.029, {+}0.123$] & 13.0\% (26/36) \\
Qwen3-VL-8B (277)$^{\text{d}}$ & 100\% (76/76) & 0.686 & \second{0.706} & \best{0.749} & \gain{${+}0.063$} [${+}0.022, {+}0.109$] & 7.6\% (14/21) \\
Qwen3-VL-32B (277)$^{\text{d}}$ & 100\% (63/63) & 0.762 & \second{0.764} & \best{0.769} & \gain{${+}0.007$} [${-}0.008, {+}0.024$] & 2.9\% (5/8) \\
\bottomrule
\end{tabular*}

\vspace{3pt}

\begin{tabular*}{\textwidth}{@{\extracolsep{\fill}}lccccccl@{}}
\toprule
\multicolumn{8}{@{}p{\textwidth}@{}}{{\textbf{b\quad Verification ablation across nine visual reasoning benchmarks (Dream-VL-7B / LLaDA-V-8B)}}} \\
\midrule
\makecell[l]{Benchmark\\($n_{\text{test}}$)} & Raw & \makecell{Open-tool\\arb.} & \makecell{Calibrated\\verifier} & \makecell{Single-\\source} & \makecell{Multi-\\source} & \makecell{Direct\\verifier$^{\text{c}}$} & \makecell{Best\\source} \\
\midrule
POPE (1,087/425) & .833/.734 & .776/.800 & \secondbox{.866}/\bestbox{.889} & .865/\secondbox{.866} & \bestbox{.867}/.864 & 0.866 & Verifier \\
CountBench (340) & .756/.671 & .715/.706 & \bestbox{.882}/\bestbox{.879} & .853/.853 & \secondbox{.856}/\secondbox{.856} & 0.853 & Verifier \\
TallyQA (700) & .764/.661 & .596/.561 & \bestbox{.800}/\secondbox{.779} & \secondbox{.781}/.773 & .779/\bestbox{.780} & 0.781 & Verifier \\
MME-4 (154) & .935/.851 & .779/.786 & \secondbox{.942}/\secondbox{.909} & \bestbox{.948}/\bestbox{.948} & \bestbox{.948}/\bestbox{.948} & 0.948 & Verifier \\
VSR (352) & .761/.727 & .795/.798 & \bestbox{.830}/\bestbox{.832} & \secondbox{.812}/\secondbox{.812} & \secondbox{.812}/\secondbox{.812} & 0.812 & Tool+ver. \\
AMBER-disc (660) & .892/.717 & .665/.662$^{\text{b}}$ & \bestbox{.920}/\bestbox{.906} & \secondbox{.906}/\bestbox{.906} & .905/\bestbox{.906} & 0.906 & Verifier$^{\text{c}}$ \\
GQA (722) & .672/.359 & \bestbox{.680}/\bestbox{.650} & \secondbox{.673}/.604 & .652/.566 & .657/\secondbox{.618} & 0.604 & Open-tool \\
ChartQAPro (368) & .283/.111 & .250/.139 & .380/\secondbox{.378} & \bestbox{.394}/\secondbox{.378} & \secondbox{.391}/\bestbox{.380} & 0.389 & Arbitr.$^{\text{c}}$ \\
MathVista (341) & .619/.522 & .674/.660 & \secondbox{.704}/\bestbox{.721} & \bestbox{.721}/\secondbox{.713} & \bestbox{.721}/\secondbox{.713} & 0.716 & Arbitr.$^{\text{c}}$ \\
\bottomrule
\end{tabular*}
\par\vspace{2pt}
\parbox{\textwidth}{\scriptsize $^{\text{a}}$InternVL3.5-8B persistence is shown across all $122$ initial errors in $n = 400$ ($83/88 = 94.3\%$ exact-numeral persistence on held-out $n = 277$). Across all evaluated dialogues ($n = 400$; $n = 167$ on LLaDA-V-8B), unified open-pool accuracy rose from $0.582$ to $0.737$ on Dream-VL-7B, $0.448$ to $0.705$ on LLaDA-V-8B, $0.709$ to $0.758$ on Qwen2.5-VL-7B, $0.673$ to $0.734$ on InternVL3.5-8B, $0.700$ to $0.747$ on Qwen3-VL-8B and $0.768$ to $0.794$ [${+}0.003, {+}0.050$] on Qwen3-VL-32B, saving $0.09$--$1.09$ decodes/dialogue relative to post-hoc regeneration; closed three-candidate controls reached $0.728$, $0.684$, $0.729$ and $0.696$ on Dream-VL-7B, LLaDA-V-8B, Qwen2.5-VL-7B and InternVL3.5-8B (Supplementary Table S6).\quad $^{\text{b}}$On AMBER-disc attribute queries ($n = 213$), open-tool arbitration reached $0.892/0.887$ versus $0.869$ for the direct verifier (Supplementary Table S7).\quad $^{\text{c}}$Calibrated verifier overrides when visual-verifier confidence falls below $\tau_{\text{dev}}$; Single-source, Open-tool and Multi-source arbitration invoke Jev argmax on contested answers; the reference column queries Gemini Decision directly ($0.866$ on both $941/1{,}087$ and $368/425$ POPE test splits). Across all $n = 491$ CountBenchQA images, calibrated verification lifted Dream-VL-7B and LLaDA-V-8B from $0.764$ and $0.692$ to $0.886$ and $0.884$ (published full-benchmark figures are $0.936$ for Qwen2.5-VL-72B and $0.937$ for Qwen3-VL-235B-A22B-Thinking \citep{bai2025qwen25vl,qwen3vl2025}).\quad $^{\text{d}}$Held-out open-weight detector fusion ($p_{\mathrm{gen}}$ paired with Grounding DINO and OWLv2) improved all six generators ($0.669$, $0.635$, $0.742$, $0.714$, $0.756$ and $0.776$), and arbiter-free sensory pooling reached $0.712$, $0.698$, $0.747$, $0.691$, $0.758$ and $0.776$, whereas omitting $p_{\mathrm{gen}}$ ($w_{\mathrm{gen}} = 0$) lowered held-out Qwen3-VL-32B to $0.750$ (Supplementary Table S6a and Supplementary Table S3).}
\end{table*}

\begin{table*}[!htbp]
\centering
\caption{\textbf{Open-domain visual hallucination suppression and text-generation state control.} \textbf{a}, Object-span remasking at $P(\text{absent}) \ge 0.80$ on AMBER descriptions ($n = 250$; $44$ edited$^{\text{a}}$; per-description mean CHAIR, Cog and Cover, plus Hal incidence, with paired bootstrap 95\% CIs) and COCO CHAIR ($n = 500$ Dream-VL-7B; $200$ LLaDA-V-8B). \textbf{b}, ProcessBench prefix verification ($n = 1{,}000$; $715$ held-out) and Qwen3-VL-8B state control on IFEval ($n = 541$; $387$ held-out), ProofWriter ($n = 200$; $137$ held-out) and MuSiQue ($n = 200$; $131$ held-out).}
\label{tab:hallucination_nlp}
\footnotesize
\setlength{\tabcolsep}{1.1pt}
\renewcommand{\arraystretch}{0.98}
\begin{tabular*}{\textwidth}{@{\extracolsep{\fill}}lcccc@{}}
\toprule
\multicolumn{5}{@{}p{\textwidth}@{}}{{\textbf{a\quad Open-domain object and cognitive hallucination suppression via write-time object-span remasking}}} \\
\midrule
Benchmark and generator ($n$) & \makecell{AMBER: CHAIR\\COCO: $\text{CHAIR}_{\text{s}}$ ($\downarrow$)} & \makecell{AMBER: Hal\\COCO: $\text{CHAIR}_{\text{i}}$ ($\downarrow$)} & Cog ($\downarrow$) & \makecell{Cover /\\Recall ($\uparrow$)} \\
\midrule
\makecell[l]{AMBER-gen, Dream-VL-7B\\($n{=}250$, raw${\rightarrow}$verified$^{\text{a}}$)} & $18.94{\rightarrow}$\bestbox{16.64\%} & $49.20{\rightarrow}$\bestbox{45.20\%} & $2.55{\rightarrow}$\bestbox{1.59\%} & $43.62{\rightarrow}$\bestbox{43.96\%} \\
\quad Paired $\Delta$ (pp) [95\% CI] & \makecell{\gain{${-}2.30$}\\{[}${-}3.34, {-}1.35${]}} & \makecell{\gain{${-}4.00$}\\{[}${-}6.80, {-}1.60${]}} & \makecell{\gain{${-}0.97$}\\{[}${-}1.89, {-}0.16${]}} & \makecell{\gain{${+}0.34$}\\{[}${-}0.31, {+}1.08${]}} \\
\makecell[l]{AMBER-gen edited, Dream-VL-7B\\($n{=}44$, per-desc.\ mean$^{\text{a}}$)} & $39.61{\rightarrow}$\bestbox{26.53\%} & $95.45{\rightarrow}$\bestbox{72.73\%} & $10.55{\rightarrow}$\bestbox{5.07\%} & $64.23{\rightarrow}$\bestbox{66.14\%} \\
\quad Paired $\Delta$ (pp) [95\% CI] & \makecell{\gain{${-}13.08$}\\{[}${-}17.60, {-}9.25${]}} & \makecell{\gain{${-}22.73$}\\{[}${-}36.36, {-}9.09${]}} & \makecell{\gain{${-}5.49$}\\{[}${-}9.90, {-}1.26${]}} & \makecell{\gain{${+}1.91$}\\{[}${-}1.74, {+}5.93${]}} \\
\midrule
\makecell[l]{COCO CHAIR, Dream-VL-7B\\($n{=}500$, $28/28$$^{\text{a}}$)} & $17.4{\rightarrow}$\bestbox{14.6\%} & $7.9{\rightarrow}$\bestbox{6.5\%} & -- & $37.2{\rightarrow}$\bestbox{37.3\%} \\
\makecell[l]{COCO CHAIR, LLaDA-V-8B\\($n{=}200$, $13/15$$^{\text{a}}$)} & $15.5{\rightarrow}$\bestbox{13.0\%} & $6.2{\rightarrow}$\bestbox{4.6\%} & -- & $54.4{\rightarrow}$\bestbox{54.4\%} \\
\bottomrule
\end{tabular*}

\vspace{2pt}

\begin{tabular*}{\textwidth}{@{\extracolsep{\fill}}llcccc@{}}
\toprule
\multicolumn{6}{@{}p{\textwidth}@{}}{{\textbf{b\quad Prefix verification and Qwen3-VL-8B text-generation interventions}}} \\
\midrule
Task ($n$) & Verification / control & \makecell{Full\\score} & \makecell{Score CI or\\paired $\Delta$ [95\% CI]$^{\text{b}}$} & \makecell{Held-out\\($\Delta$; note$^{\text{c}}$)} & \makecell{R / D\\(or aux.)} \\
\midrule
ProcessBench & Jev arbiter (prefix)$^{\text{b}}$ & 0.707 & [0.675, 0.736]$^{\text{b}}$ & 0.715 (${-}.005$) & 261/451 hit \\
(1,000) & Direct ver. (prefix)$^{\text{b}}$ & \best{0.745} & [0.718, 0.773]$^{\text{b}}$ & \best{0.744} (\gain{${+}.024$}) & 285/451 hit \\
\midrule
\multirow{4}{*}{\makecell[l]{IFEval\\(541)}} & Unchecked (strict acc.) & 0.819 & -- & 0.837 (--) & ${+}0.00$ fwd \\
 & Prefix-decidable mask & \second{0.856} & \gain{${+}0.037$} [${+}0.022, {+}0.054$] & \second{0.868} (\gain{${+}.031$}) & 20/0 (${+}0.00$) \\
 & Prefix + 1 retry & \best{0.874} & \gain{${+}0.055$} [${+}0.037, {+}0.076$] & \best{0.884} (\gain{${+}.047$}) & 30/0 (${+}0.18$) \\
 & Direct ver. (neural)$^{\text{c}}$ & 0.837 & \gain{${+}0.018$} [${+}0.002, {+}0.035$] & 0.858 (\gain{${+}.021$}) & 16/6 (${+}0.21$) \\
\midrule
\multirow{4}{*}{\makecell[l]{ProofWriter\\(200)}} & Unchecked (D5 acc.) & 0.735 (.540) & -- & 0.752 (.553) & 0 trig. \\
 & Step-verified resample & 0.755 (.540) & \gain{${+}0.020$} [${-}0.005, {+}0.050$] & 0.759 (\gain{${+}.007$}) & 6/2 (37) \\
 & Hybrid prefix repair & \second{0.775 (.580)} & \gain{${+}0.040$} [${+}0.010, {+}0.075$] & \second{0.788} (\gain{${+}.036$}) & 10/2 (37) \\
 & Terminal sel.\ (Jev) & \best{0.805 (.780)} & \gain{${+}0.070$} [${-}0.015, {+}0.150$] & \best{0.847} (\gain{${+}.095$}) & 44/30 \\
\midrule
\multirow{4}{*}{\makecell[l]{MuSiQue\\(200)}} & Unchecked (F1 / EM) & 0.606 (.515) & -- & 0.576 (.458) & H1: 0.905 \\
 & Post-hoc Hop-1 edit & 0.606 (.515) & ${+}0.000$ [${+}0.000, {+}0.000$] & 0.576 (${+}.000$) & 0/0 \\
 & Prefix + support (Jev) & \second{0.652 (.545)} & \gain{${+}0.046$} [${-}0.009, {+}0.098$] & \second{0.620} (\gain{${+}.044$}) & 21/15 (78\%) \\
 & Prefix + support (direct) & \best{0.665 (.545)} & \gain{${+}0.059$} [${+}0.008, {+}0.109$] & \best{0.647} (\gain{${+}.071$}) & 21/15 (\bestbox{81\%}) \\
\bottomrule
\end{tabular*}
\par\vspace{2pt}
\parbox{\textwidth}{\scriptsize $^{\text{a}}$AMBER true-hallucination precision was $48/51 = 94.1\%$, with unchanged mean length ($72.5$ words across $n = 250$; $106.7$ words on $n = 44$ edited); COCO CHAIR precision was $28/28 = 100.0\%$ (Dream-VL-7B) and $13/15 = 86.7\%$ (LLaDA-V-8B).\quad $^{\text{b}}$ProcessBench Col.\ 4 brackets are score CIs on $n = 1{,}000$ (held-out $n = 715$ F1 CIs: [$0.680, 0.751$] and [$0.710, 0.777$]); $0.720$ is the full-solution Jev reference ($2{,}371$ held-out of $3{,}400$ traces; published full-solution critic F1 is $0.715$ for QwQ-32B-Preview \citep{zheng2024processbench}), and Col.\ 6 reports exact first-error hits among $451$ flawed held-out solutions.\quad $^{\text{c}}$Unchecked Held-out parentheses give Depth-5 accuracy (ProofWriter) or EM (MuSiQue); intervention rows give primary-score $\Delta$. Held-out IFEval R/D under direct neural verification is $11/3$ ($n = 387$; across all $n = 541$ official prompts, the Jev arbiter also reached $0.837$ [$0.806, 0.867$] with $17/7$ R/D, prefix-decidable compliance rose from $0.897$ to $0.985$, and published frontier strict prompt accuracies on the same $541$ prompts are $0.909$ for Claude Opus 4.5, $0.935$ for Gemini 3 Pro and $0.948$ for GPT-5.2 \citep{qwen35_2026}); Col.\ 6 parentheses give extra forwards (IFEval), triggers (ProofWriter), or Hop-2 support-selection accuracy with EM R/D (MuSiQue; \cref{tab:ed_latency}c, Supplementary Section S5).}
\end{table*}

\begin{table*}[!htbp]
\centering
\caption{\textbf{End-to-end request counts, token budgets, verifier latencies and amortized generator overhead.} \textbf{a}, Per-description two-tier verification cost for nine long-form generators ($n = 200$ per generator; $n = 100$ for LLaDA-V-8B). Columns show online Jev claim-monitor requests, tokens and P50/P95 call latencies; batched visual-verifier requests, claim queries, input tokens ($6.2\times$ to $7.3\times$ below word-level visual querying at $6{,}159$ to $8{,}804$ tokens/description) and P50/P95 latencies; and Jev arbiter requests and tokens. Generator columns show initial unchecked generation and state-verified continuation with $t^*$ P50 latencies (P95 and live API P99 in Supplementary Section S2), continuation trigger rates and amortized extra generator latency per description. \textbf{b}, Visual-verifier budgets, latencies and disagreement-gated call rates for nine visual QA benchmarks. \textbf{c}, Token budgets and latencies for reasoning, formatting and open-pool dialogue verifiers.}
\label{tab:ed_latency}
\scriptsize
\setlength{\tabcolsep}{2.5pt}
\renewcommand{\arraystretch}{1.08}
\begin{tabular*}{\textwidth}{@{\extracolsep{\fill}}lccccccc@{}}
\toprule
\multicolumn{8}{@{}p{\textwidth}@{}}{{\textbf{a\quad Long-form closed-loop verification cost and latency across nine generators}}} \\
\midrule
Generator ($n$) & \makecell{Monitor\\reqs/toks} & \makecell{Mon. lat.\\P50/P95} & \makecell{Verifier\\reqs/Qs/toks} & \makecell{Ver. lat.\\P50/P95} & \makecell{Arbiter\\reqs/toks} & \makecell{Gen. P50\\init./cont. (s)} & \makecell{Cont. rate;\\extra (s)} \\
\midrule
Dream-VL-7B (200) & 41.9/35,333 & 0.41/0.53 & 0.93/5.0/990 & 0.60/0.76 & 0.53/476 & 25.3/23.4 & 19.0\%; ${+}4.40$ \\
LLaDA-V-8B (100) & 62.4/53,158 & 0.40/0.48 & 0.98/6.8/1,202 & 0.90/1.32 & 0.59/540 & 70.2/141.1 & 32.0\%; ${+}45.23$ \\
LaViDa-8B (200) & 62.4/52,672 & 0.62/0.70 & 0.99/6.3/1,165 & 0.64/1.86 & 0.51/454 & 53.4/14.4 & 35.0\%; ${+}5.05$ \\
Dimple-7B (200) & 15.5/11,637 & 0.45/0.51 & 0.98/3.5/883 & 0.63/1.09 & 0.21/184 & 29.8/3.9 & 16.5\%; ${+}0.63$ \\
DiffusionVL-7B (200) & 10.0/6,651 & 0.45/0.50 & 0.95/2.4/756 & 0.72/0.97 & 0.28/241 & 1.7/1.4 & 14.5\%; ${+}0.20$ \\
Qwen2.5-VL-7B (200) & 64.5/49,052 & 0.47/0.56 & 0.98/4.2/969 & 0.83/1.36 & 0.30/272 & 6.2/7.1 & 9.5\%; ${+}0.66$ \\
InternVL3.5-8B (200) & 56.5/41,600 & 0.66/0.72 & 0.95/4.4/966 & 0.86/1.19 & 0.29/265 & 3.3/4.5 & 14.0\%; ${+}0.65$ \\
Qwen3-VL-8B (200) & 69.7/53,608 & 0.39/0.46 & 0.99/4.9/1,089 & 0.62/0.83 & 0.35/311 & 5.3/6.0 & 11.5\%; ${+}0.68$ \\
Qwen3-VL-32B (200) & 92.1/76,878 & 0.46/0.52 & 0.97/5.7/1,150 & 0.62/0.85 & 0.41/372 & 7.2/7.5 & 5.5\%; ${+}0.40$ \\
\bottomrule
\end{tabular*}

\vspace{3pt}

\begin{tabular*}{\textwidth}{@{\extracolsep{\fill}}lcccccc@{}}
\toprule
\multicolumn{7}{@{}p{\textwidth}@{}}{{\textbf{b\quad Visual-verifier cost and disagreement-routing rates across nine visual QA benchmarks (Dream-VL-7B / LLaDA-V-8B)}}} \\
\midrule
Benchmark ($n_{\text{test}}$) & \makecell{Reqs\\(Qs/req)} & \makecell{Ver. toks ;\\P50/P95 (s)} & \makecell{Open-tool\\call rate} & \makecell{Single-src.\\call rate} & \makecell{Single-src.\\arb. toks} & \makecell{Multi-src. rate\\(arb. toks/Q)} \\
\midrule
POPE (1,087/425) & 500 (18.0) & 91.7 ; 0.83/1.92 & 27.4/41.8\% & 10.3/31.3\% & 45.2/136.9 & 29.9/45.5\% (136/207) \\
CountBenchQA (340) & 491 (1.00) & 793.6 ; 0.65/1.29 & 59.1/62.5\% & 26.3/34.2\% & 119.3/155.2 & 62.3/64.4\% (299/310) \\
TallyQA (700) & 1,999 (1.00) & 793.7 ; 0.68/1.57 & 54.9/58.0\% & 23.2/33.5\% & 104.8/151.3 & 59.3/62.4\% (282/298) \\
MME-4 (154) & 1,185 (2.00) & 361.2 ; 0.83/2.55 & 27.5/29.6\% & 7.9/13.3\% & 35.2/59.2 & 30.8/33.3\% (142/153) \\
VSR (352) & 398 (1.26) & 535.0 ; 0.64/0.91 & 18.4/26.6\% & 20.4/28.6\% & 91.1/127.7 & 29.0/37.2\% (132/170) \\
AMBER-disc (660) & 667 (1.50) & 450.1 ; 0.90/1.83 & 43.2/52.6\% & 9.8/25.3\% & 42.9/110.7 & 45.5/55.5\% (207/252) \\
GQA (722) & 399 (2.69) & 346.3 ; 0.69/1.65 & 29.6/59.5\% & 32.2/42.9\% & 149.1/202.4 & 43.6/64.2\% (206/309) \\
ChartQAPro (368) & 736 (1.00) & 1,150 ; 0.83/1.68 & 56.4/60.0\% & 45.4/46.4\% & 224.9/237.5 & 72.6/69.8\% (375/372) \\
MathVista (341) & 817 (1.00) & 1,266 ; 0.70/1.27 & 52.6/56.2\% & 35.0/40.4\% & 170.5/198.2 & 61.6/64.4\% (308/324) \\
\bottomrule
\end{tabular*}

\vspace{3pt}

\begin{tabular*}{\textwidth}{@{\extracolsep{\fill}}lcccc@{}}
\toprule
\multicolumn{5}{@{}p{\textwidth}@{}}{{\textbf{c\quad Verification budgets across pure-text reasoning, formatting and open-pool dialogue tasks}}} \\
\midrule
Task and module ($n$) & Reqs/item & Toks/item & Lat. P50/P95 (s) & Primary endpoint \\
\midrule
ProcessBench: reas./direct (1,000) & 7.17/7.17 & 6,842/5,197 & 0.41/0.46 ; 0.62/6.68 & F1 $0.715$/$0.744$ ($0.707$/$0.745$ full) \\
VisualProcessBench: reas./vis. (1,000) & 1.00/1.00 & 1,717/2,668 & 0.60--0.90 (batched) & Macro-F1 $0.632$/$0.684$ \\
ProofWriter 3-way: reas./direct (600) & 1.00/1.00 & 517/281 & 0.60--0.90 (batched) & Acc. $0.828$ (D5 $0.758$) / $0.673$ \\
MuSiQue 20-para.: reas./direct (400) & 1.00/1.00 & 2,913/2,608 & 0.60--0.90 (batched) & Acc. $0.792$/$0.855$ \\
IFEval: reas./direct/rule (524) & 1.0/1.0/0 & 751/574/0 & 0.60--0.90 / ${<}0.001$ & Acc. $0.842$/$0.893$/$1.000$ \\
Open-pool T1: vis./multi (400) & 1.00/1.69 & 694/1,240 & 0.89/1.41 ; 0.54/0.67 & Non-abst. acc. $0.750$/$0.801$ \\
\bottomrule
\end{tabular*}
\end{table*}

\begin{table*}[!htbp]
\centering
\caption{\textbf{Target-entity count repair and co-occurring non-target preservation across generators and update scopes.} Partition the scored count claims ($1$--$6$ annotated non-crowd instances) in the edited long-form COCO descriptions into verified target entities and co-occurring non-target entities. The overall score is the mean per-description count score for claims with written numerals $\ge 2$ and gold counts in $1$--$6$ ($1.0$ if no qualifying claim is extracted). Columns are generator, scope and edited/total descriptions, overall score before and after intervention with paired $\Delta$ and 95\% bootstrap CI, target-entity count accuracy, co-occurring non-target count accuracy, accurate non-target counts damaged (total altered in parentheses) and non-target object categories retained, and mean word count before and after intervention (copula-numeral disagreements in parentheses).}
\label{tab:ed_scope}
\tiny
\setlength{\tabcolsep}{2.0pt}
\renewcommand{\arraystretch}{0.71}
\begin{tabular*}{\textwidth}{@{\extracolsep{\fill}}lccccc@{}}
\toprule
\multicolumn{6}{@{}p{\textwidth}@{}}{{\textbf{a\quad Unified write-time state verification across all nine generators and state-update scopes}}} \\
\midrule
Generator, scope (edited/total) & \makecell{Overall B${\rightarrow}$A ($\Delta$)\\{[}95\% CI{]}} & \makecell{Target acc.\\B${\rightarrow}$A} & \makecell{Co-occ. acc.\\B${\rightarrow}$A} & \makecell{Dmg. (alt.);\\obj. kept} & \makecell{Words\\(flags)} \\
\midrule
Dream-VL-7B, entity (38/200) & \makecell{$0.683{\rightarrow}$\textbf{0.795} (\gain{${+}0.111$})\\{[}${+}0.065, {+}0.158${]}} & \makecell{$0.054{\rightarrow}$0.648\\(35/54)} & \makecell{$0.857{\rightarrow}$\textbf{0.889}\\(8/9)} & \best{0 (0); 18/18} & $63.4{\rightarrow}61.5$ (0) \\
Dream-VL-7B, source (38/200) & \makecell{$0.683{\rightarrow}$\textbf{0.795} (\gain{${+}0.111$})\\{[}${+}0.065, {+}0.158${]}} & \makecell{$0.054{\rightarrow}$0.648\\(35/54)} & \makecell{$0.857{\rightarrow}$\textbf{0.889}\\(8/9)} & \best{0 (0); 18/18} & $63.4{\rightarrow}61.5$ (0) \\
Dream-VL-7B, excl. (38/200) & \makecell{$0.683{\rightarrow}$0.793 (\gain{${+}0.110$})\\{[}${+}0.065, {+}0.155${]}} & \makecell{$0.054{\rightarrow}$\textbf{0.745}\\(35/47)} & \makecell{$0.857{\rightarrow}0.000$\\(0/8)} & 6 (7); 17/18 & $63.4{\rightarrow}59.4$ (0) \\
LLaDA-V-8B, seq. excl. (32/100) & \makecell{$0.539{\rightarrow}0.746$ (\gain{${+}0.207$})\\{[}${+}0.130, {+}0.290${]}} & \makecell{$0.024{\rightarrow}0.683$\\(28/41)} & \makecell{$0.667{\rightarrow}0.500$\\(3/6)} & 1 (1); 12/13 & $81.2{\rightarrow}81.1$ (1) \\
LaViDa-8B, seq. excl. (70/200) & \makecell{$0.619{\rightarrow}0.807$ (\gain{${+}0.188$})\\{[}${+}0.128, {+}0.247${]}} & \makecell{$0.144{\rightarrow}0.650$\\(65/100)} & \makecell{$1.000{\rightarrow}0.667$\\(2/3)} & 1 (1); 21/24 & $81.2{\rightarrow}81.6$ (1) \\
Dimple-7B, seq. excl. (33/200) & \makecell{$0.787{\rightarrow}0.915$ (\gain{${+}0.128$})\\{[}${+}0.080, {+}0.172${]}} & \makecell{$0.064{\rightarrow}0.846$\\(33/39)} & \makecell{$1.000{\rightarrow}1.000$\\(1/1)} & \textbf{0} (0); 14/15 & $27.1{\rightarrow}27.5$ (0) \\
DiffusionVL-7B, block (29/200) & \makecell{$0.804{\rightarrow}0.890$ (\gain{${+}0.086$})\\{[}${+}0.048, {+}0.128${]}} & \makecell{$0.194{\rightarrow}0.839$\\(26/31)} & \makecell{$0.500{\rightarrow}0.500$\\(3/6)} & \textbf{0} (0); 11/12 & $14.9{\rightarrow}13.9$ (1) \\
Qwen2.5-VL-7B, KV (19/200) & \makecell{$0.802{\rightarrow}0.873$ (\gain{${+}0.070$})\\{[}${+}0.030, {+}0.110${]}} & \makecell{$0.095{\rightarrow}0.842$\\(16/19)} & 1.000 (0/0) & \textbf{0} (0); 7/7 & $66.7{\rightarrow}62.8$ (0) \\
InternVL3.5-8B, KV (28/200) & \makecell{$0.752{\rightarrow}0.855$ (\gain{${+}0.102$})\\{[}${+}0.058, {+}0.147${]}} & \makecell{$0.062{\rightarrow}0.800$\\(20/25)} & \makecell{$0.000{\rightarrow}0.000$\\(0/1)} & \textbf{0} (1); 12/12 & $56.7{\rightarrow}55.2$ (0) \\
Qwen3-VL-8B, seq. excl. (23/200) & \makecell{$0.794{\rightarrow}$\textbf{0.849} (\gain{${+}0.055$})\\{[}${+}0.022, {+}0.092${]}} & \makecell{$0.226{\rightarrow}$\textbf{0.852}\\(23/27)} & \makecell{$0.500{\rightarrow}0.250$\\(1/4)} & 1 (1); 12/13 & $70.3{\rightarrow}72.8$ (0) \\
Qwen3-VL-8B, source (23/200) & \makecell{$0.794{\rightarrow}0.839$ (\gain{${+}0.045$})\\{[}${+}0.013, {+}0.080${]}} & \makecell{$0.226{\rightarrow}0.633$\\(19/30)} & \makecell{$0.500{\rightarrow}$\textbf{0.500}\\(2/4)} & \best{0 (0); 13/13} & $70.3{\rightarrow}71.7$ (0) \\
Qwen3-VL-32B, seq. excl. (11/200) & \makecell{$0.828{\rightarrow}$\textbf{0.848} (\gain{${+}0.020$})\\{[}${-}0.005, {+}0.045${]}} & \makecell{$0.133{\rightarrow}$\textbf{0.500}\\(4/8)} & \makecell{$0.500{\rightarrow}0.667$\\(2/3)} & \textbf{0} (1); 11/11 & $94.1{\rightarrow}96.9$ (0) \\
Qwen3-VL-32B, source (11/200) & \makecell{$0.828{\rightarrow}0.838$ (\gain{${+}0.010$})\\{[}${-}0.003, {+}0.028${]}} & \makecell{$0.133{\rightarrow}0.250$\\(3/12)} & \makecell{$0.500{\rightarrow}0.667$\\(2/3)} & \textbf{0} (1); 11/11 & $94.1{\rightarrow}96.5$ (0) \\
\bottomrule
\end{tabular*}

\vspace{2pt}

\begin{tabular*}{\textwidth}{@{\extracolsep{\fill}}lccccc@{}}
\toprule
\multicolumn{6}{@{}p{\textwidth}@{}}{{\textbf{b\quad Post-hoc string editing and unified posterior-component ablations$^{\text{a}}$}}} \\
\midrule
Generator, control (edited/total) & \makecell{Overall B${\rightarrow}$A ($\Delta$)\\{[}95\% CI{]}; R/D} & \makecell{Target acc.\\B${\rightarrow}$A} & \makecell{Co-occ. acc.\\B${\rightarrow}$A} & \makecell{Dmg. (alt.);\\obj. kept} & \makecell{Words\\(flags)} \\
\midrule
Dream-VL-7B, post single (38/200) & \makecell{$0.683{\rightarrow}0.774$ (\gain{${+}0.090$})\\{[}${+}0.052, {+}0.131${]}} & \makecell{$0.054{\rightarrow}0.500$\\(28/56)} & \makecell{$0.857{\rightarrow}0.857$\\(6/7)} & \textbf{0} (0); 18/18 & $63.4{\rightarrow}62.5$ (0) \\
Dream-VL-7B, post global (38/200) & \makecell{$0.683{\rightarrow}0.792$ (\gain{${+}0.109$})\\{[}${+}0.061, {+}0.156${]}} & \makecell{$0.054{\rightarrow}$\textbf{0.679}\\(38/56)} & \makecell{$0.857{\rightarrow}0.429$\\(3/7)} & 3 (3); 18/18 & $63.4{\rightarrow}62.5$ (0) \\
Dream-VL-7B, open-weight (65/200) & \makecell{$0.683{\rightarrow}$0.802 (\gain{${+}0.119$})\\{[}${+}0.058, {+}0.177${]}; 33/19} & \makecell{$0.286{\rightarrow}$0.644\\(47/73)} & \makecell{$1.000{\rightarrow}$\textbf{1.000}\\(8/8)} & \textbf{0} (0); 25/30 & $66.7{\rightarrow}60.4$ (0) \\
Dream-VL-7B, arbiter-free (54/200) & \makecell{$0.683{\rightarrow}0.800$ (\gain{${+}0.116$})\\{[}${+}0.060, {+}0.175${]}; 32/12} & \makecell{$0.213{\rightarrow}0.636$\\(42/66)} & \makecell{$0.857{\rightarrow}$\textbf{1.000}\\(9/9)} & \textbf{0} (1); 23/24 & $66.6{\rightarrow}65.4$ (0) \\
Dream-VL-7B, no gen.\ prior (56/200) & \makecell{$0.683{\rightarrow}$\textbf{0.810} (\gain{${+}0.126$})\\{[}${+}0.071, {+}0.182${]}; 33/11} & \makecell{$0.200{\rightarrow}0.612$\\(41/67)} & \makecell{$0.857{\rightarrow}$0.889\\(8/9)} & \textbf{0} (0); 23/27 & $67.2{\rightarrow}56.4$ (0) \\
LLaDA-V-8B, open-weight (39/100) & \makecell{$0.539{\rightarrow}0.728$ (\gain{${+}0.189$})\\{[}${+}0.098, {+}0.279${]}; 23/5} & \makecell{$0.127{\rightarrow}0.611$\\(33/54)} & 1.000 (0/0) & \textbf{0} (0); 14/15 & $81.4{\rightarrow}81.2$ (0) \\
LLaDA-V-8B, arbiter-free (35/100) & \makecell{$0.539{\rightarrow}$\textbf{0.744} (\gain{${+}0.205$})\\{[}${+}0.115, {+}0.295${]}; 23/3} & \makecell{$0.085{\rightarrow}$\textbf{0.660}\\(31/47)} & \makecell{$0.333{\rightarrow}0.333$\\(1/3)} & \textbf{0} (0); 12/13 & $81.1{\rightarrow}81.0$ (0) \\
Qwen3-VL-8B, open-weight (26/200) & \makecell{$0.794{\rightarrow}0.824$ (\gain{${+}0.030$})\\{[}${-}0.005, {+}0.068${]}; 12/7} & \makecell{$0.294{\rightarrow}0.633$\\(19/30)} & \makecell{$0.500{\rightarrow}0.250$\\(1/4)} & 1 (1); 11/12 & $68.4{\rightarrow}69.3$ (0) \\
Qwen3-VL-8B, arbiter-free (21/200) & \makecell{$0.794{\rightarrow}$\textbf{0.839} (\gain{${+}0.045$})\\{[}${+}0.013, {+}0.080${]}; 15/3} & \makecell{$0.222{\rightarrow}$\textbf{0.792}\\(19/24)} & \makecell{$0.500{\rightarrow}0.250$\\(1/4)} & 1 (1); 9/10 & $68.6{\rightarrow}72.2$ (0) \\
Qwen3-VL-32B, arbiter-free (9/200) & \makecell{$0.828{\rightarrow}0.828$ (${+}0.000$)\\{[}${-}0.022, {+}0.022${]}; 5/3} & \makecell{$0.200{\rightarrow}0.167$\\(1/6)} & \makecell{$0.667{\rightarrow}0.500$\\(2/4)} & \best{0 (0); 8/9} & $95.8{\rightarrow}98.6$ (0) \\
Qwen3-VL-32B, no gen.\ prior (20/200) & \makecell{$0.828{\rightarrow}$\textbf{0.830} (\gain{${+}0.003$})\\{[}${-}0.030, {+}0.035${]}; 10/7} & \makecell{$0.261{\rightarrow}$\textbf{0.294}\\(5/17)} & \makecell{$0.750{\rightarrow}$\textbf{0.667}\\(2/3)} & 1 (1); 13/13 & $93.9{\rightarrow}94.4$ (0) \\
\bottomrule
\end{tabular*}
\par\vspace{1pt}
\parbox{\textwidth}{\tiny $^{\text{a}}$Open-weight rows fuse $\tilde{p}_{\mathrm{gen}}$ with Grounding DINO and OWLv2 (without Gemini Decision, Jev or auxiliary VLMs); arbiter-free rows pool $\tilde{p}_{\mathrm{gen}}$, Gemini Decision and Grounding DINO without Jev arbitration; no-gen.-prior rows set $w_{\mathrm{gen}} = 0$. Across the remaining generators, open-weight / arbiter-free / no-gen.-prior scores reached $0.782$ ($47/11$) / $0.802$ ($48/8$) / $0.817$ ($48/5$) on LaViDa-8B, $0.910$ ($27/4$) / $0.900$ ($27/2$) / $0.910$ ($29/1$) on Dimple-7B, $0.879$ ($19/6$) / $0.897$ ($25/5$) / $0.895$ ($24/5$) on DiffusionVL-7B, $0.840$ ($14/8$) / $0.833$ ($15/9$) / $0.865$ ($22/9$) on Qwen2.5-VL-7B, and $0.845$ ($22/5$) / $0.855$ ($23/3$) / $0.865$ ($25/3$) on InternVL3.5-8B ($0.726$ [$21/2$] no-gen.-prior on LLaDA-V-8B, $0.869$ [$27/7$] no-gen.-prior on Qwen3-VL-8B, and $0.815$ [$3/7$] open-weight on Qwen3-VL-32B; complete nine-generator ablation matrix in Supplementary Table S3a).}
\end{table*}

\FloatBarrier

\clearpage
\phantomsection
\addcontentsline{toc}{section}{Supplementary Information}

\clearpage
\phantomsection
\addcontentsline{toc}{section}{Supplementary Information}
\section*{Supplementary Information}\label{sec:supplementary_information}

\makeatletter
\RegisterDynamicCrefType{sifigure}{Supplementary Fig.}{Supplementary Figs.}
\RegisterDynamicCrefType{sitable}{Supplementary Table}{Supplementary Tables}
\makeatother
\setcounter{figure}{0}
\setcounter{table}{0}
\renewcommand{\thefigure}{S\arabic{figure}}
\renewcommand{\thetable}{S\arabic{table}}
\renewcommand{\theHfigure}{SI\arabic{figure}}
\renewcommand{\theHtable}{SI\arabic{table}}
\crefalias{figure}{sifigure}
\crefalias{table}{sitable}
\captionsetup[figure]{name={Supplementary Fig.}}
\captionsetup[table]{name={Supplementary Table}}

\phantomsection
\addcontentsline{toc}{section}{Supplementary Section S1: Commitment dynamics and counterfactual grounding diagnostics}
\subsection*{Supplementary Section S1: Commitment dynamics and counterfactual grounding diagnostics}

In the $2 \times 2$ visual timing intervention ($106$ semantic clusters and $320$ scene variants across four seeds at $\text{temperature} = 1.0$; \cref{tab:si_dynamics}), each prompt elicited a structured five-field sparse-infill entry. Four repeated target-answer slots and an independent shape slot were unmasked for $64$ updates. The first answer slot was clamped at update $0$ or update $40$. The negative impact of early wrong clamping was much larger compared to the negative impact of late wrong clamping for Dream-VL-7B ($\Delta_{\mathrm{DID}} = +0.2003$ [$+0.1484, +0.2540$]; foil accuracy $0.7913 \to 0.9802$) \citep{dreamvl2025}. LLaDA-V-8B showed the same pattern ($\Delta_{\mathrm{DID}} = +0.1248$ [$+0.1045, +0.1458$]; $0.6746 \to 0.7462$) \citep{llada2025,lladav2025}.

In our four-seed runs, we show that Dream-VL-7B produces identical outputs across all $4$ seeds ($1{,}280$ conditions) and that LLaDA-V-8B varied across seeds in $88.75\%$ of conditions. We also ran the $2 \times 2$ test on three non-visual text tasks without images (\cref{fig:ed_text_grounding}a, \cref{tab:si_dynamics}) to confirm that the timing effect generalizes beyond the visual modality: Dream-VL-7B long text infilling ($\Delta_{\mathrm{DID}} = +0.2948$), Dream-VL-7B patterned copying ($+0.2429$), and LLaDA-V-8B controlled infilling ($+0.1707$) all showed the same timing effect ($P = 2 \times 10^{-5}$), while LLaDA-V-8B patterned copying was omitted because it had $0.245$ baseline accuracy.

On Microsoft COCO validation photographs \citep{coco2014} ($L = S = 64$; $2{,}400$ Dream-VL-7B and $1{,}200$ LLaDA-V-8B images; \cref{tab:si_dynamics}), the number of reference-word mismatches rises from the earliest commitment quartile (Q1) to the latest (Q4) on both Dream-VL-7B ($0.0892 \to 0.4394$) and LLaDA-V-8B ($0.6514 \to 0.7528$), even after controlling for cubic token position and first-commit confidence in within-image regressions ($+0.6902$ on Dream-VL-7B and $+0.4089$ on LLaDA-V-8B), with flat contextual embedding similarity on LLaDA-V-8B ($+0.0026$).

For Visual Spatial Reasoning (VSR; $L = S = 32$) \citep{vsr2023}, sampled continuations ($K = 8$ at $\text{temperature} = 1.0$) stabilized to a single persistent modal label ($\ge 7/8$ support across all later denoising steps) before hard unmasking. This occurred for $94.6\%$ of the eligible Dream-VL-7B items ($158/167$) and $94.5\%$ of the LLaDA-V-8B items ($189/200$), with similar stabilization times for correct and incorrect answers. The initial distribution of answers was different for donor-photograph swaps ($u \le 0.5$ alignment integral $+0.2081$ on Dream-VL-7B and $+0.0779$ on LLaDA-V-8B) and the final accuracy was also lower for VSR and MME \citep{mme2023} (\cref{fig:ed_text_grounding}b, \cref{tab:si_dynamics}).

\begin{table*}[!htbp]
\centering
\caption{\textbf{Commitment dynamics and counterfactual state-repair diagnostics.} Exact four-decimal point estimates, sample/trajectory denominators and two-sided 95\% cluster- or item-bootstrap confidence intervals supporting Section 2.1 (\cref{fig:dynamics}, \cref{fig:ed_text_grounding}).}
\label{tab:si_dynamics}
\scriptsize
\setlength{\tabcolsep}{1.5pt}
\renewcommand{\arraystretch}{1.08}
\begin{tabular*}{\textwidth}{@{\extracolsep{\fill}}llccc@{}}
\toprule
Experiment and endpoint & Sample / size & Dream-VL-7B [95\% CI] & LLaDA-V-8B [95\% CI] & Notes / companion controls \\
\midrule
$2{\times}2$ visual clamping $\Delta_{\mathrm{DID}}$ & \makecell[l]{$106$ clusters\\($5{,}120$ traj.)} & \makecell{${+}0.2003$\\{[}${+}0.1484, {+}0.2540${]}} & \makecell{${+}0.1248$\\{[}${+}0.1045, {+}0.1458${]}} & \makecell{Foil early vs late:\\$.7913{\rightarrow}.9802$; $.6746{\rightarrow}.7462$} \\
Branching: count-field gain & \makecell[l]{$42$ count clust.\\($R{=}8$ br.)} & \makecell{${+}0.5580$\\{[}${+}0.4845, {+}0.6301${]}} & \makecell{${+}0.3098$\\{[}${+}0.2681, {+}0.3507${]}} & \makecell{Object ($64$ clust.):\\${+}0.1423$; ${+}0.0870$} \\
Branching: indep.\ shape & \makecell[l]{$106$ clusters\\($5{,}120$ br.)} & \makecell{${-}0.0034$\\{[}${-}0.0068, {-}0.0008${]}} & \makecell{${-}0.0006$\\{[}${-}0.0015, {+}0.0000${]}} & Right-margin circle/triangle \\
Hamming diversity ($\Delta D$) & \makecell[l]{$106$ clusters\\($5{,}120$ br.)} & \makecell{${+}0.1629$\\{[}${+}0.1446, {+}0.1804${]}} & \makecell{${+}0.1096$\\{[}${+}0.0908, {+}0.1286${]}} & Foil minus true continuations \\
Non-visual infill $\Delta_{\mathrm{DID}}$ & \makecell[l]{$n = 120$\\prompts/model} & \makecell{${+}0.2948$\\{[}${+}0.2204, {+}0.3696${]}} & \makecell{${+}0.1707$\\{[}${+}0.1445, {+}0.1964${]}} & \makecell{Dream seq.\ copy:\\${+}0.2429$ {[}${+}0.2074, {+}0.2779${]}} \\
COCO Q1 vs Q4 mismatch & \makecell[l]{$2{,}400$ / $1{,}200$\\COCO images} & \makecell{${-}0.3502$\\{[}${-}0.3665, {-}0.3331${]}} & \makecell{${-}0.1015$\\{[}${-}0.1199, {-}0.0827${]}} & \makecell{$.0892{\rightarrow}.4394$ ($21{,}509$ tok.);\\$.6514{\rightarrow}.7528$ ($38{,}418$ tok.)} \\
COCO demeaned OLS slope & \makecell[l]{Within-image\\cubic controls} & \makecell{${+}0.6902$\\{[}${+}0.4582, {+}1.0383${]}} & \makecell{${+}0.4089$\\{[}${+}0.3698, {+}0.4505${]}} & \makecell{LLaDA embed.\ drift:\\${+}0.0026$ {[}${-}0.0001, {+}0.0059${]}} \\
VSR soft-before-hard ($u_{\mathrm{soft}}{<}\tau$) & \makecell[l]{$n = 199$ /\\$n = 200$ items} & \makecell{$0.9461$\\($158/167$ elig.)} & \makecell{$0.9450$\\($189/200$ items)} & \makecell{Wrong vs right timing\\95\% CIs include $0$} \\
Donor-image swap ($u \le 0.5$) & \makecell[l]{$n = 240$ /\\$n = 234$ VSR} & \makecell{${+}0.2081$\\{[}${+}0.1317, {+}0.2865${]}} & \makecell{${+}0.0779$\\{[}${+}0.0476, {+}0.1082${]}} & \makecell{Final VSR/MME drops:\\$.2733/.4167$; $.1467/.3458$} \\
Post-hoc source remask ($\Delta$) & \makecell[l]{$120$ infill /\\$48$ vis.\ clust.} & \makecell{${+}0.0015$\\{[}${-}0.0012, {+}0.0042${]}} & \makecell{${+}0.0000$\\(no cascade gain)} & \makecell{Dream local source\\recovery: ${+}0.7833$} \\
Regional reconstruction ($\Delta$) & \makecell[l]{$48$ known-err.\\clusters} & \makecell{${+}0.2639$\\{[}${+}0.1944, {+}0.3333${]}} & \makecell{${+}0.0764$\\{[}${+}0.0278, {+}0.1285${]}} & \makecell{Pre-commit rollback:\\${+}0.2743$ and ${+}0.0868$} \\
VQAv2 top-$4$ rollout ($\Delta$) & \makecell[l]{$n = 397$\\LaViDa-8B} & \multicolumn{2}{c}{\makecell{$R{=}2$: ${-}0.0423$ {[}${-}0.0730, {-}0.0113${]}\\$R{=}4$: ${-}0.0161$ {[}${-}0.0423, {+}0.0098${]}}} & \makecell{Major-err.\ AUROC:\\$.6813$ vs $.6942$ margin} \\
\bottomrule
\end{tabular*}
\end{table*}

Using pre-commit trajectory branching ($R = 8$ continuations, $106$ clusters; \cref{tab:si_dynamics}), we investigate whether source conditioning isolates the coupled answer fields from the independent right-margin shape slot. We find that true-vs-foil source conditioning raises downstream count accuracy ($+0.5580$ on Dream-VL-7B and $+0.3098$ on LLaDA-V-8B) and object accuracy ($+0.1423$ and $+0.0870$), while the right-margin shape slot barely moved ($-0.0034$ and $-0.0006$); foil conditioning raised pairwise diversity ($+0.1629$ and $+0.1096$), and picking the least diverse candidate lowered cascade accuracy ($0.9844 \to 0.9375$ on Dream-VL-7B; $0.9281 \to 0.8469$ on LLaDA-V-8B).

In unchecked four-turn visual dialogues, the initial Turn 1 count errors were carried forward to Turn 4 for $100\%$ of errors for Dream-VL-7B ($156/156$) and LLaDA-V-8B ($84/84$) as well as Qwen2.5-VL-7B ($110/110$) \citep{bai2025qwen25vl}. The same held for Qwen3-VL-8B ($107/107$) and Qwen3-VL-32B ($91/91$) \citep{qwen3vl2025}, and $95.9\%$ ($117/122$) for InternVL3.5-8B \citep{internvl35_2025}. Internal candidate rollouts and post-hoc source remasking did not correct the committed cascades (\cref{fig:ed_text_grounding}c,d, \cref{tab:si_dynamics}). For held-out VQAv2 ($n = 397$, LaViDa-LLaDA-8B \citep{lavida2025}) \citep{vqav22017}, the top-four candidate branching slightly decreased the modal accuracy ($-0.0423$ at $R = 2$; $-0.0161$ at $R = 4$). It was also behind the single-pass probability margin for detecting major errors (AUROC $0.6813$ versus $0.6942$).

On $48$ visual clusters with injected source errors, post-hoc source remasking gave $+0.0000$ downstream gain for both models, while proposal-shift regional reconstruction ($+0.2639$ and $+0.0764$) and low-confidence regional remasking ($+0.2535$ and $+0.0764$) were comparable to known-error region remasking ($+0.2639$ and $+0.0799$). On Dream-VL-7B long text infilling ($n = 120$), post-hoc source remasking corrected the target slot ($+0.7833$) with no global gain ($+0.0015$, $P = 0.397$); consistency refinement on an uncorrupted source ($n = 132$) gained $+0.3727$, and blind post-decode remasking without external verification gained $+0.0009$ on Dream-VL-7B ($n = 40$) and $+0.0000$ on LLaDA-V-8B ($n = 50$).

\phantomsection
\addcontentsline{toc}{section}{Supplementary Section S2: Cross-paradigm long-form verification and spatial attribution}
\subsection*{Supplementary Section S2: Cross-paradigm long-form verification and spatial attribution}

\begin{figure*}[!p]
\centering
\includegraphics[width=\textwidth,height=0.49\textheight,keepaspectratio]{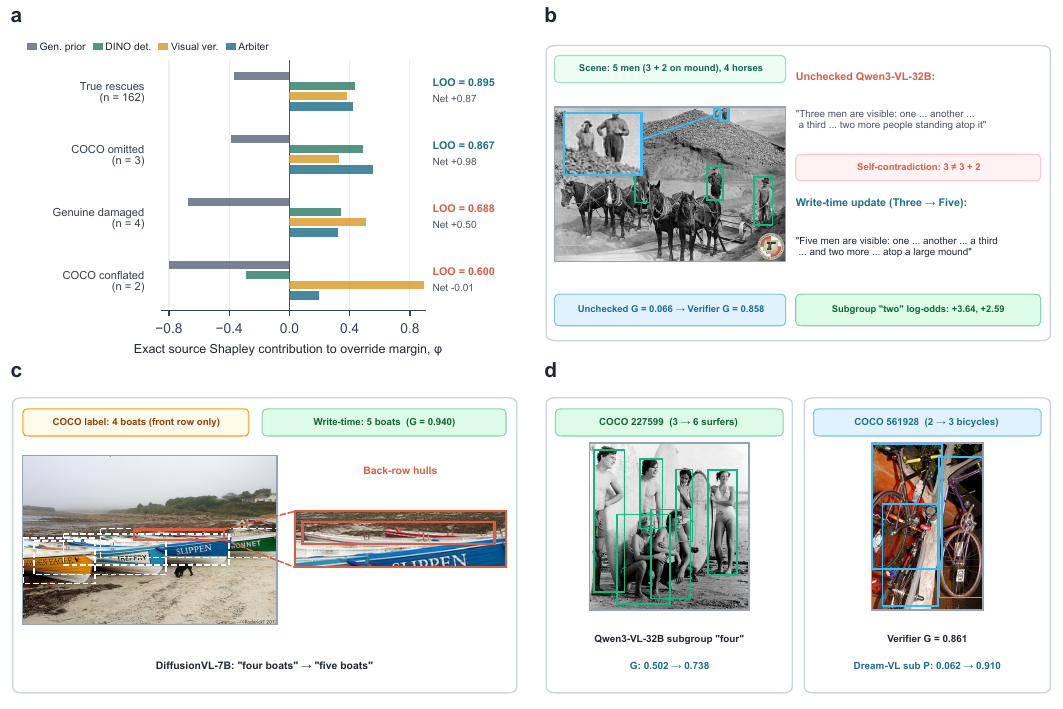}\\[2pt]
\includegraphics[width=\textwidth,height=0.22\textheight,keepaspectratio]{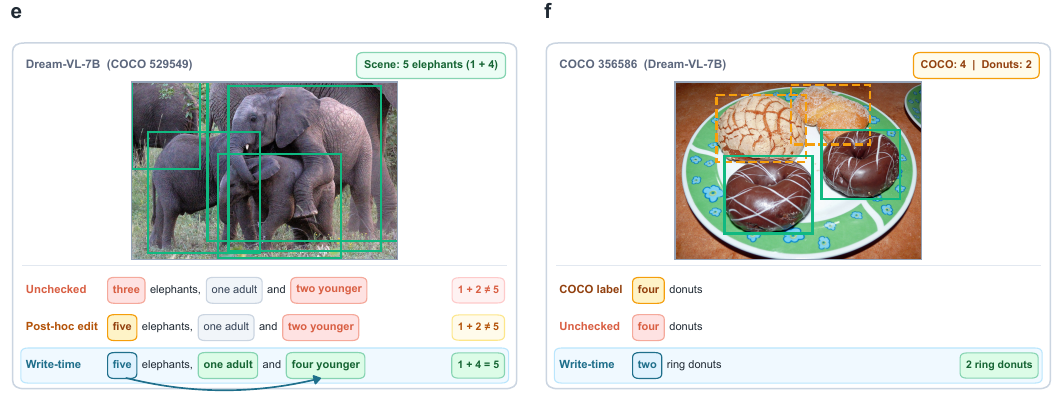}
\caption{\textbf{Multi-source coalition Shapley decompositions and additional visual rescue cases.} \textbf{a}, Exact $2^5 = 32$ source-coalition Shapley contributions and leave-one-source-out stability ($\sigma_{\mathrm{LOO}}$) by override outcome for the seven-model prior-fusion suite. \textbf{b}, Rescued 32B count error on COCO 501031 ($3 \to 5$ men $= 3 + 2$, preserving ``four horses'') with unchecked versus verifier grounding ($G_{\mathrm{inst}}: 0.066 \to 0.858$) and downstream ``two'' log-odds localization of the two background men on top of the mound. \textbf{c}, Unannotated back row boat hulls in COCO 274470 ($4 \to 5$ boats on DiffusionVL-7B, $G_{\mathrm{inst}} = 0.940$; four COCO-boxed front row boats in dashed white and unboxed back row hulls behind \emph{SLIPPEN} and \emph{BONNET} in solid coral). \textbf{d}, Visually grounded downstream rescues on COCO 227599 ($3 \to 6$ surfers, ``four'' subgroup $G_{\mathrm{inst}}: 0.502 \to 0.738$) and COCO 561928 ($2 \to 3$ bicycles, verifier $G_{\mathrm{inst}} = 0.861$ and Dream-VL-7B downstream $P: 0.062 \to 0.910$; \cref{tab:si_shap}). \textbf{e}, Real-photograph subgroup adaptation corresponding to the schematic in Fig.~1 (Dream-VL-7B on COCO 529549, step 32/96; spatial Shapley $G_{\mathrm{inst}} = 0.926$ across all five elephant boxes), comparing unchecked decoding, post-hoc editing and write-time state repair ($1 + 4 = 5$). \textbf{f}, Category grouping in COCO 356586 where COCO groups a Mexican \emph{concha} and a bread roll (dashed amber, $\phi = -0.01$ on the \emph{concha}) together with two chocolate ring donuts (solid green, $\phi = +0.36$ and $+0.17$).}
\label{fig:si_shap}
\end{figure*}

We did a manual inspection on all $17$ damaged replacement plans over $1{,}700$ descriptions. There were $208$ rescues and $17$ damages, with no damage when visual sources agreed. Qualitatively we found there were $7$ out of $17$ ($41.2\%$) damages due to omission or incorrect grouping of instances in COCO label annotations (\cref{fig:longform_cases}c--e, \cref{fig:si_shap}c). One example is the unannotated fifth zebra in COCO 1228. Other cases include back-row boats in COCO 274470, the sixth dog in COCO 483074, and two chocolate ring donuts grouped with two breads in COCO 356586. The remaining $10$ damages are true verification errors due to heavy occlusion, frame-edge cropping, or contiguous-bench segmentation, as primary tables evaluate all predictions against COCO instance annotations.

In addition, qualitative cases showed that the visual verifier could repair subgroups (\cref{fig:longform_cases}a,b, \cref{fig:si_shap}). For example, on Dream-VL-7B, there is COCO 182849 with four zebras split into $2 + 2$, and COCO 529549 with $3$ elephants repaired to $5$ elephants as $1 + 4$. Subgroup repair cases also occurred on Qwen3-VL-32B, e.g., COCO 501031 with $3$ men repaired to $5$ men as $3 + 2$ keeping ``four horses'', and COCO 561928 with $2$ bicycles repaired to $3$ bicycles. Other multi-entity locality cases include GQA n318684, COCO 309843, COCO 354165, and COCO 200541.

For the fixed Dream-VL-7B traces ($200$ descriptions, $11{,}203$ words), a single pass of content-word gating sent $21.8\%$ of the words for visual inspection with $100\%$ recall of wrong counts ($121/121$) and wrong objects ($9/9$). For all nine generators, live API P99 call latencies were $0.54\text{--}0.87\text{ s}$ for the Jev monitor \citep{typesafe2026jev} and $1.22\text{--}2.73\text{ s}$ for batched visual verification (\cref{tab:ed_latency}a). Full model-wise gain and update-scope results can be found in \cref{tab:longform}a and \cref{tab:ed_scope}. Prior-fusion ablation studies are reported in \cref{tab:si_prior_fusion}a \citep{dimple2025,diffusionvl2025}.

Exact spatial Shapley attributions \citep{shapley1953value,lundberg2017unified,lundberg2020local} on $22$ edited and disputed images ($1{,}848$ verifier coalitions; \cref{fig:longform}c, \cref{fig:si_shap}b--d, \cref{tab:si_shap}b,c) verified the support of verified counts by the disputed objects. Foreground grounding $G_{\mathrm{inst}}$ increased from $0.227$ for unchecked generator logits to $0.783$ for the visual verifier ($\Delta = +0.556$ [$+0.420, +0.690$]) on rescued Qwen3-VL-32B descriptions ($n = 9$). Maximal values for verifier $G_{\mathrm{inst}}$ were achieved on omitted-instance scenes: $0.959$ ($+0.646$ expected zebras on the unboxed fifth zebra in COCO 1228). Source-numeral repair enhanced downstream probability of the target numeral from $0.623$ to $0.905$ for Qwen3-VL-32B. It also distinguished between canvas-driven restatement and visual subgroup rescue such as COCO 227599 and COCO 561928 (also COCO 347557 and COCO 501031) (\cref{tab:si_shap}c). For the open-domain object remasking task (\cref{tab:hallucination_nlp}a, \cref{fig:ed_hallucination}b), $44$ edited AMBER descriptions \citep{wang2023amber} decreased CHAIR, Hal, and Cog without reducing length ($106.7$ words) or coverage. For COCO CHAIR \citep{rohrbach2018chair} at $P(\text{absent}) \ge 0.80$, sentence-level hallucinations decreased from $17.4\%$ to $14.6\%$ on Dream-VL-7B and from $15.5\%$ to $13.0\%$ on LLaDA-V-8B while maintaining recall at $37.3\%$ and $54.4\%$.

\phantomsection
\addcontentsline{toc}{section}{Supplementary Section S3: Multi-turn visual dialogue verification and stochastic sampling}
\subsection*{Supplementary Section S3: Multi-turn visual dialogue verification and stochastic sampling}

Besides our main analysis, we also analyzed full four-turn dialogue breakdowns on held-out ($n = 277$; $n = 160$ on LLaDA-V-8B) and full ($n = 400$) splits along with open-weight and arbiter-free ablations. Results are shown in \cref{tab:ed_chains_full} and \cref{tab:si_prior_fusion}b \citep{google2026geminidecision}. Further, we evaluated closed three-candidate controls and found a similar timing pattern for all four backbones (\cref{tab:ed_chains_full}b). Lastly, we performed a six-turn experiment on human-authored VisDial v1.0 conversations \citep{das2017visdial} ($n = 300$, $382$ COCO-verifiable turns on Dream-VL-7B), where turn-end verification improved grounded turn accuracy from $0.699$ to $0.720$ while history replay matched surface replacement ($0.720$ vs.\ $0.720$). This is due to rare dependency of human follow-up questions on previous model answers.

In particular, with stochastic Dream-VL-7B sampling ($\text{temperature} = 1.0$, held-out $n = 277$), accuracy increased from $0.519$ to $0.732$ for Seed 1 and from $0.388$ to $0.654$ for Seed 2 due to Turn 1 write-time verification, and gating drift at Turns 2 and 4 on Seed 2 reached $0.735$.

\phantomsection
\addcontentsline{toc}{section}{Supplementary Section S4: Visual reasoning benchmarks and five-field records}
\subsection*{Supplementary Section S4: Visual reasoning benchmarks and five-field records}

The sub-category analysis of the nine visual reasoning benchmarks (\cref{tab:multiturn_qa}b, \cref{tab:ed_qa_full}) shows complementary improvements for different evidence sources. Open-tool arbitration (Qwen2.5-VL-3B-Instruct plus Grounding DINO base \citep{liu2024groundingdino}) won on GQA \citep{hudson2019gqa} ($+0.291$ on LLaDA-V-8B) and AMBER attributes ($0.892$ on Dream-VL-7B and $0.887$ on LLaDA-V-8B, above direct Gemini Decision at $0.869$). ChartQAPro \citep{masry2025chartqapro} and MathVista \citep{lu2024mathvista} have the most improvements from the visual and multi-source arbitration ($+0.111$ and $+0.103$ on Dream-VL-7B; $+0.269$ and $+0.199$ on LLaDA-V-8B). For POPE \citep{pope2023}, the two-pass visual contrastive decoding \citep{leng2024vcd} decreased the accuracy by $0.010$ to $0.054$. In contrast, the calibrated visual gating improved POPE and MME-4 as well as VSR, CountBenchQA \citep{paiss2023countbench,beyer2024paligemma} and TallyQA \citep{acharya2019tallyqa} on both backbones (\cref{tab:ed_qa_full}, \cref{fig:longform_cases}f).

On more controlled attribute records (\cref{tab:ed_records}b), we can also see large improvements from visual arbitration while separating external evidence accuracy from intervention gain. For example, in terms of bounding-box centers, LLaDA-V-8B's spatial-position accuracy rises from $0.500$ to $0.956$, and detector-plus-Jev arbitration lifts programmatic count restatement from $0.761$ to $0.894$. However, crop color ($0.850 \to 0.863$) and binary presence ($0.960 \to 0.956$) barely moved because unchecked accuracy was already near external accuracy. We also see on five-field COCO scene entries ($n = 277$ held-out; \cref{tab:ed_records}a) that write-time verification improves Dream-VL-7B ($0.556 \to 0.742$) and LLaDA-V-8B ($0.502 \to 0.685$) to match fixed-schema post-hoc replacement.

\phantomsection
\addcontentsline{toc}{section}{Supplementary Section S5: Prefix verification in text reasoning and instruction following}
\subsection*{Supplementary Section S5: Prefix verification in text reasoning and instruction following}

In rule-free IFEval checks ($524$ prompts, $803$ constraints), we observed Jev leading on structural formatting ($0.898$ vs.\ $0.841$) but Gemini Decision leading on character casing ($0.899$ vs.\ $0.742$), length ($0.874$ vs.\ $0.818$) and comma bans (violation F1 of $0.357$ vs.\ $0.000$). See full details in \cref{tab:hallucination_nlp}b and \cref{fig:ed_nlp_breakdown} \citep{zheng2024processbench,wang2025visualprocessbench,zhou2023ifeval,tafjord2021proofwriter,trivedi2022musique}. On two-hop MuSiQue ($n = 200$; $131$ held-out), we observed that fallback localization recovered the gold Hop-1 paragraph with $82.9\%$ accuracy for Jev and $87.5\%$ for Gemini Decision. For direct ProofWriter evaluation at Depth 5 ($n = 600$), we observed Jev leading with $0.758$ vs.\ $0.375$ for Gemini Decision.

\phantomsection
\addcontentsline{toc}{section}{Supplementary Section S6: Verifier calibration and module specifications}
\subsection*{Supplementary Section S6: Verifier calibration and module specifications}

Development splits chose all scalar thresholds $\tau_{\mathrm{dev}}$ prior to held-out evaluation ($123/277$ on dialogues and five-field scene entries; $30\%/70\%$ image-disjoint splits on the nine visual QA benchmarks; $285/715$ on ProcessBench; $154/387$ on IFEval; $63/137$ on ProofWriter; $69/131$ on MuSiQue). For a range of thresholds $p_{\mathrm{wrong}} \ge \tau$ between $0.05$ and $0.95$, we see a monotonic increase in long-form edit precision ranging from $0.646$ to $0.983$. Edit volume decreases from $81.5\%$ to $24.2\%$.

We additionally showed the effectiveness of our choice of $\tau$ by evaluating on the nine visual QA benchmarks in-domain. We also explored transfer across different benchmarks using leave-one-benchmark-out. Results show that thresholds chosen on the other eight benchmarks achieved similar results to in-domain ones on Dream-VL-7B ($0.7824$ vs.\ $0.7856$) and LLaDA-V-8B ($0.7344$ vs.\ $0.7568$). With fixed $\tau = 0.25$ and $0.50$ we achieve $0.7824$ and $0.7253$, so fixed $\tau$ appears to generalize well. There is no need to set a per-benchmark threshold for multi-source Jev arbitration ($0.7707$ and $0.7491$). All candidate probabilities are tested without scaling \citep{guo2017calibration,brier1950verification,geifman2017selective}. Detailed results of all $17$ modules are presented in \cref{tab:si_calibration}.

\begin{table*}[!htbp]
\centering
\caption{\textbf{Empirical calibration and selective risk-coverage metrics across all 17 verification modules.} Probabilities of candidates are evaluated (un-scaled) for various tasks in visual claim verification, open-pool dialogue arbitration, single-answer visual QA, mathematical and multimodal process supervision, multi-step logical deduction, multi-hop passage selection and instruction-following verification. Results include the number of samples ($N$), accuracy at threshold $0.50$, ten-bin expected calibration error (ECE), maximum calibration error (MCE), Brier score, area under the selective risk-coverage curve (AURC), selective risk for a fixed $80\%$ coverage, and the operating or development-calibrated threshold ($\tau / \tau_{\mathrm{dev}}$).}
\label{tab:si_calibration}
\footnotesize
\setlength{\tabcolsep}{2.0pt}
\renewcommand{\arraystretch}{1.08}
\begin{tabular*}{\textwidth}{@{\extracolsep{\fill}}lcccccccc@{}}
\toprule
Verification task and module & $N$ & \makecell{Acc.\\($0.50$)} & \makecell{10-bin\\ECE} & MCE & Brier & AURC & \makecell{Risk @\\80\% cov.} & \makecell{Operating\\$\tau / \tau_{\mathrm{dev}}$} \\
\midrule
Long-form count $p_{\mathrm{wrong}}$ (visual ver.) & 1,432 & 0.799 & 0.0635 & 0.1315 & 0.1381 & 0.0801 & 0.1335 & 0.70 \\
Long-form object $p_{\mathrm{absent}}$ (visual ver.) & 5,174 & 0.970 & 0.1159 & 0.2955 & 0.0363 & 0.0044 & 0.0060 & 0.80 \\
Long-form disputed count $p_{\mathrm{wrong}}$ (Jev) & 639 & 0.754 & 0.0779 & 0.8150 & 0.1552 & 0.0927 & 0.1761 & 0.70 \\
Open-pool T1 count (10-way visual ver.) & 400 & 0.698 & 0.0700 & 0.4134 & 0.4301 & 0.1456 & 0.2281 & 0.40 \\
Open-pool T1 count (9-way multi-src.$^{\text{a}}$) & 400 & 0.745 & 0.1405 & 0.2306 & 0.4088 & 0.1308 & 0.1813 & 0.60$^{\text{a}}$ \\
Single-answer binary QA (visual ver.) & 3,803 & 0.859 & 0.0780 & 0.1859 & 0.1037 & 0.0498 & 0.0700 & 0.20--0.50$^{\text{b}}$ \\
ProcessBench prefix $p_{\mathrm{wrong}}$ (Jev arb.) & 4,696 & 0.923 & 0.0516 & 0.1667 & 0.0575 & 0.0141 & 0.0237 & 0.55 \\
ProcessBench prefix $p_{\mathrm{wrong}}$ (direct) & 4,696 & 0.926 & 0.0671 & 0.1878 & 0.0583 & 0.0124 & 0.0234 & 0.45 \\
VisualProcessBench $p_{\mathrm{wrong}}$ (text Jev) & 8,507 & 0.695 & 0.0789 & 0.3278 & 0.2023 & 0.1909 & 0.2689 & 0.50 \\
VisualProcessBench $p_{\mathrm{wrong}}$ (visual) & 8,507 & 0.724 & 0.0473 & 0.3588 & 0.1798 & 0.1465 & 0.2307 & 0.50 \\
VisualProcessBench $p_{\mathrm{wrong}}$ (Jev + vis.) & 8,507 & 0.709 & 0.0932 & 0.2751 & 0.1897 & 0.1810 & 0.2470 & 0.50 \\
ProofWriter 3-way entailment (Jev arb.) & 562$^{\text{c}}$ & 0.858 & 0.0344 & 0.1594 & 0.1953 & 0.0309 & 0.0578 & argmax \\
ProofWriter 3-way entailment (direct) & 562$^{\text{c}}$ & 0.689 & 0.0942 & 0.2000 & 0.4333 & 0.1456 & 0.2711 & argmax \\
MuSiQue 20-para. support (Jev arb.) & 400 & 0.793 & 0.1166 & 0.3068 & 0.1577 & 0.1268 & 0.1688 & 1-of-20 \\
MuSiQue 20-para. support (direct) & 400 & 0.855 & 0.0695 & 0.1912 & 0.1176 & 0.0652 & 0.0938 & 1-of-20 \\
IFEval constraint check (Jev arb.) & 803 & 0.842 & 0.1141 & 0.3992 & 0.1144 & 0.0582 & 0.0981 & 0.50 \\
IFEval constraint check (direct) & 803 & 0.893 & 0.1277 & 0.2970 & 0.0913 & 0.0453 & 0.0639 & 0.50 \\
\bottomrule
\end{tabular*}
\par\vspace{2pt}
\parbox{\textwidth}{\footnotesize $^{\text{a}}$Fixed nine-choice arbitration over $\{1, \dots, 8, \text{abstain}\}$ combining Gemini Decision, Grounding DINO tiny and base, and OWLv2 from visual inputs ($\tau_{\mathrm{dev}} = 0.60$ for direct abstention; generator interventions use the unified posterior margin $\gamma_{\mathrm{dev}}$ in \cref{eq:prior_fusion}).\quad $^{\text{b}}$Per-benchmark binary QA $\tau_{\mathrm{dev}}$ spans $0.20$ (MME-4), $0.35$ (VSR), $0.35 / 0.50$ (AMBER-disc) and $0.50$ (POPE).\quad $^{\text{c}}$Items with complete three-way probability vectors among the $n = 600$ ProofWriter evaluations ($0.828$ and $0.673$ overall across all $n = 600$ items in \cref{tab:ed_latency}c).}
\end{table*}

The log-opinion reliability fusion was carried out in closed form \citep{dawid1979maximum} in \cref{eq:prior_fusion}. It has been applied to scale the override rates of all nine scene-description generators and all six dialogue generators (\cref{tab:si_prior_fusion}). Development-estimated accuracy $\hat{a}_s$ gives larger weight $w_{\mathrm{gen}}$ to stronger backbones according to unscaled commit-step logits ($T = 1$), ranging between $1.20$ (LLaDA-V-8B) and $2.33$ (DiffusionVL-7B, Qwen3-VL-32B) for descriptions and between $2.50$ and $3.17$ for dialogues.

For all results, exact Shapley attributions \citep{shapley1953value,lundberg2017unified,lundberg2020local} captured the override agreement of the $2^5 = 32$ source coalitions along with the spatial grounding of $2^M \le 128$ disjoint viewport regions (\cref{fig:si_shap}, \cref{tab:si_shap}). Note that rescued long-form overrides ($n = 162$) and unannotated COCO instance recoveries ($n = 3$) were very stable under leave-one-source-out validation ($\sigma_{\mathrm{LOO}} = 0.895$ and $0.867$), compared to genuine damaged overrides ($0.688$) and category disagreements ($0.600$) which exhibited strong source conflict (\cref{tab:si_shap}a).

\begin{table*}[!htbp]
\centering
\caption{\textbf{Single-component ablations of the unified log-odds posterior across all nine scene-description generators and all six open-pool dialogue generators.} Development-calibrated log-odds weights $w_s = \max(0, \log\frac{(K-1)\hat{a}_s}{1-\hat{a}_s})$ (development accuracy $\hat{a}_{\mathrm{gen}}$ shown with $w_{\mathrm{gen}}$), edited or triggered counts, rescued/damaged (R/D) or exact-truth counts, and primary accuracy with paired 95\% bootstrap confidence intervals. Open-weight rows are a mix of $\tilde{p}_{\mathrm{gen}}$ and Grounding DINO tiny/base and OWLv2 (without Gemini Decision, Jev or auxiliary VLMs); arbiter-free rows are a mix of $\tilde{p}_{\mathrm{gen}}$, Gemini Decision and Grounding DINO without Jev arbitration; no-gen.-prior rows have $w_{\mathrm{gen}} = 0$ set to conflict-arbitrated external distributions (see \cref{tab:longform}a and \cref{tab:multiturn_qa}a for complete unified write-time scores).}
\label{tab:si_prior_fusion}
\tiny
\setlength{\tabcolsep}{1.2pt}
\renewcommand{\arraystretch}{0.76}
\begin{tabular*}{\textwidth}{@{\extracolsep{\fill}}llcccc@{}}
\toprule
\multicolumn{6}{@{}l@{}}{{\textbf{a\quad Long-form COCO descriptions ($K = 6$; $n = 200$ overall / $116$ held-out; $n = 100$ / $52$ on LLaDA-V-8B)}}} \\
\midrule
Generator ($w_{\mathrm{gen}} / \hat{a}_{\mathrm{gen}}$)$^{\text{a}}$ & Ablation ($\gamma_{\mathrm{dev}}$) & Ed.; R/D & All B${\rightarrow}$A [95\% CI] & Held-out B${\rightarrow}$A [95\% CI] & Dmg.; kept \\
\midrule
Dream-VL-7B ($1.48 / .467$) & Open-weight ($.45$) & 65/200; 33/19 & \second{$.683{\rightarrow}.802$ [${+}.058, {+}.177$]} & \second{$.718{\rightarrow}.798$ [${-}.002, {+}.160$]} & 0; 25/30 \\
Dream-VL-7B ($1.48 / .467$) & Arbiter-free ($.55$) & 54/200; 32/12 & $.683{\rightarrow}.800$ [${+}.060, {+}.175$] & \second{$.718{\rightarrow}.798$ [${+}.002, {+}.157$]} & 0; 23/24 \\
Dream-VL-7B ($1.48 / .467$) & No gen.\ prior ($.45$) & 56/200; 33/11 & \best{$.683{\rightarrow}.810$ [${+}.071, {+}.182$]} & \best{$.718{\rightarrow}.815$ [${+}.026, {+}.168$]} & 0; 23/27 \\
LLaDA-V-8B ($1.20 / .400$) & Open-weight ($.00$) & 39/100; 23/5 & \second{$.539{\rightarrow}.728$ [${+}.098, {+}.279$]} & $.519{\rightarrow}.702$ [${+}.058, {+}.317$] & 0; 14/15 \\
LLaDA-V-8B ($1.20 / .400$) & Arbiter-free ($.00$) & 35/100; 23/3 & \best{$.539{\rightarrow}.744$ [${+}.115, {+}.295$]} & \best{$.519{\rightarrow}.721$ [${+}.067, {+}.337$]} & 0; 12/13 \\
LLaDA-V-8B ($1.20 / .400$) & No gen.\ prior ($.45$) & 34/100; 21/2 & $.539{\rightarrow}.726$ [${+}.098, {+}.275$] & \second{$.519{\rightarrow}.712$ [${+}.077, {+}.317$]} & 1; 12/13 \\
LaViDa-8B ($1.43 / .455$) & Open-weight ($.45$) & 68/200; 47/11 & $.619{\rightarrow}.782$ [${+}.101, {+}.234$] & $.593{\rightarrow}.761$ [${+}.083, {+}.259$] & 0; 16/20 \\
LaViDa-8B ($1.43 / .455$) & Arbiter-free ($.50$) & 66/200; 48/8 & \second{$.619{\rightarrow}.802$ [${+}.124, {+}.249$]} & \second{$.593{\rightarrow}.769$ [${+}.093, {+}.267$]} & 0; 15/19 \\
LaViDa-8B ($1.43 / .455$) & No gen.\ prior ($.45$) & 72/200; 48/5 & \best{$.619{\rightarrow}.817$ [${+}.137, {+}.258$]} & \best{$.593{\rightarrow}.795$ [${+}.126, {+}.282$]} & 1; 21/24 \\
Dimple-7B ($1.26 / .414$) & Open-weight ($.00$) & 40/200; 27/4 & \best{$.787{\rightarrow}.910$ [${+}.075, {+}.170$]} & \best{$.772{\rightarrow}.905$ [${+}.073, {+}.198$]} & 0; 18/19 \\
Dimple-7B ($1.26 / .414$) & Arbiter-free ($.60$) & 35/200; 27/2 & \second{$.787{\rightarrow}.900$ [${+}.068, {+}.160$]} & \second{$.772{\rightarrow}.897$ [${+}.065, {+}.194$]} & 0; 16/17 \\
Dimple-7B ($1.26 / .414$) & No gen.\ prior ($.45$) & 35/200; 29/1 & \best{$.787{\rightarrow}.910$ [${+}.072, {+}.170$]} & $.772{\rightarrow}.888$ [${+}.056, {+}.185$] & 0; 14/15 \\
DiffusionVL-7B ($2.33 / .673$) & Open-weight ($.55$) & 29/200; 19/6 & $.804{\rightarrow}.879$ [${+}.037, {+}.115$] & $.800{\rightarrow}.882$ [${+}.035, {+}.125$] & 1; 5/6 \\
DiffusionVL-7B ($2.33 / .673$) & Arbiter-free ($.00$) & 30/200; 25/5 & \best{$.804{\rightarrow}.897$ [${+}.052, {+}.138$]} & \best{$.800{\rightarrow}.897$ [${+}.040, {+}.155$]} & 0; 8/9 \\
DiffusionVL-7B ($2.33 / .673$) & No gen.\ prior ($.45$) & 35/200; 24/5 & \second{$.804{\rightarrow}.895$ [${+}.050, {+}.135$]} & \second{$.800{\rightarrow}.884$ [${+}.029, {+}.139$]} & 0; 11/12 \\
Qwen2.5-VL-7B ($2.00 / .596$) & Open-weight ($.55$) & 26/200; 14/8 & \second{$.802{\rightarrow}.840$ [${-}.007, {+}.083$]} & $.832{\rightarrow}.823$ [${-}.069, {+}.052$] & 0; 9/9 \\
Qwen2.5-VL-7B ($2.00 / .596$) & Arbiter-free ($.00$) & 26/200; 15/9 & $.802{\rightarrow}.833$ [${-}.015, {+}.085$] & \second{$.832{\rightarrow}.832$ [${-}.060, {+}.060$]} & 0; 9/9 \\
Qwen2.5-VL-7B ($2.00 / .596$) & No gen.\ prior ($.45$) & 33/200; 22/9 & \best{$.802{\rightarrow}.865$ [${+}.010, {+}.115$]} & \best{$.832{\rightarrow}.858$ [${-}.035, {+}.095$]} & 0; 13/13 \\
InternVL3.5-8B ($1.56 / .488$) & Open-weight ($.20$) & 32/200; 22/5 & $.752{\rightarrow}.845$ [${+}.045, {+}.138$] & $.759{\rightarrow}.819$ [${+}.000, {+}.121$] & 0; 10/12 \\
InternVL3.5-8B ($1.56 / .488$) & Arbiter-free ($.00$) & 30/200; 23/3 & \second{$.752{\rightarrow}.855$ [${+}.058, {+}.150$]} & \second{$.759{\rightarrow}.866$ [${+}.043, {+}.177$]} & 0; 12/12 \\
InternVL3.5-8B ($1.56 / .488$) & No gen.\ prior ($.45$) & 33/200; 25/3 & \best{$.752{\rightarrow}.865$ [${+}.065, {+}.163$]} & \best{$.759{\rightarrow}.875$ [${+}.052, {+}.185$]} & 0; 13/13 \\
Qwen3-VL-8B ($2.08 / .615$) & Open-weight ($.00$) & 26/200; 12/7 & $.794{\rightarrow}.824$ [${-}.005, {+}.068$] & $.797{\rightarrow}.828$ [${-}.009, {+}.073$] & 1; 11/12 \\
Qwen3-VL-8B ($2.08 / .615$) & Arbiter-free ($.45$) & 21/200; 15/3 & \second{$.794{\rightarrow}.839$ [${+}.013, {+}.080$]} & \second{$.797{\rightarrow}.845$ [${+}.009, {+}.095$]} & 1; 9/10 \\
Qwen3-VL-8B ($2.08 / .615$) & No gen.\ prior ($.45$) & 37/200; 27/7 & \best{$.794{\rightarrow}.869$ [${+}.025, {+}.120$]} & \best{$.797{\rightarrow}.888$ [${+}.043, {+}.147$]} & 1; 16/18 \\
Qwen3-VL-32B ($2.33 / .672$) & Open-weight ($.00$) & 11/200; 3/7 & $.828{\rightarrow}.815$ [${-}.043, {+}.015$] & $.845{\rightarrow}.815$ [${-}.073, {+}.013$] & 0; 7/8 \\
Qwen3-VL-32B ($2.33 / .672$) & Arbiter-free ($.50$) & 9/200; 5/3 & \second{$.828{\rightarrow}.828$ [${-}.022, {+}.022$]} & \best{$.845{\rightarrow}.836$ [${-}.039, {+}.022$]} & 0; 8/9 \\
Qwen3-VL-32B ($2.33 / .672$) & No gen.\ prior ($.45$) & 20/200; 10/7 & \best{$.828{\rightarrow}.830$ [${-}.030, {+}.035$]} & \second{$.845{\rightarrow}.828$ [${-}.060, {+}.026$]} & 1; 13/13 \\
\bottomrule
\end{tabular*}

\vspace{2pt}

\begin{tabular*}{\textwidth}{@{\extracolsep{\fill}}llcccc@{}}
\toprule
\multicolumn{6}{@{}l@{}}{{\textbf{b\quad Four-turn open-pool dialogues ($K = 8$; held-out $n = 277$ / all $n = 400$; $n = 160$ / $167$ on LLaDA-V-8B)}}} \\
\midrule
Generator ($w_{\mathrm{gen}} / \hat{a}_{\mathrm{gen}}$)$^{\text{a}}$ & Ablation ($\gamma_{\mathrm{dev}}$) & HO trig.\ (truth) & HO T1/T2/T4 & Held-out cluster [95\% CI] & All cluster [95\% CI] \\
\midrule
Dream-VL-7B ($2.50 / .634$) & Open-weight ($.00$) & 61 (38) & $.700/.697/.697$ & $.559{\rightarrow}.669$ [${+}.052, {+}.171$] & $.582{\rightarrow}.687$ [${+}.055, {+}.156$] \\
Dream-VL-7B ($2.50 / .634$) & Arbiter-free ($.00$) & 55 (42) & $.740/.736/.736$ & \second{$.559{\rightarrow}.712$ [${+}.091, {+}.215$]} & \second{$.582{\rightarrow}.730$ [${+}.099, {+}.197$]} \\
Dream-VL-7B ($2.50 / .634$) & No gen.\ prior ($.00$) & 75 (52) & $.751/.747/.747$ & \best{$.559{\rightarrow}.724$ [${+}.097, {+}.232$]} & \best{$.582{\rightarrow}.760$ [${+}.124, {+}.237$]} \\
LLaDA-V-8B ($2.53 / .642$) & Open-weight ($.00$) & 61 (39) & $.656/.650/.650$ & $.439{\rightarrow}.635$ [${+}.095, {+}.302$] & $.448{\rightarrow}.644$ [${+}.095, {+}.302$] \\
LLaDA-V-8B ($2.53 / .642$) & Arbiter-free ($.00$) & 60 (44) & $.713/.706/.706$ & \second{$.439{\rightarrow}.698$ [${+}.158, {+}.363$]} & \second{$.448{\rightarrow}.698$ [${+}.147, {+}.358$]} \\
LLaDA-V-8B ($2.53 / .642$) & No gen.\ prior ($.30$) & 61 (43) & $.700/.694/.694$ & \best{$.439{\rightarrow}.700$ [${+}.162, {+}.364$]} & \best{$.448{\rightarrow}.699$ [${+}.153, {+}.356$]} \\
Qwen2.5-VL-7B ($2.91 / .724$) & Open-weight ($.00$) & 35 (21) & $.765/.765/.765$ & $.707{\rightarrow}.742$ [${-}.013, {+}.085$] & \second{$.709{\rightarrow}.749$ [${-}.004, {+}.084$]} \\
Qwen2.5-VL-7B ($2.91 / .724$) & Arbiter-free ($.00$) & 30 (20) & $.773/.773/.773$ & \best{$.707{\rightarrow}.747$ [${-}.007, {+}.089$]} & $.709{\rightarrow}.746$ [${-}.003, {+}.079$] \\
Qwen2.5-VL-7B ($2.91 / .724$) & No gen.\ prior ($.30$) & 50 (28) & $.765/.765/.765$ & \second{$.707{\rightarrow}.746$ [${-}.018, {+}.095$]} & \best{$.709{\rightarrow}.776$ [${+}.018, {+}.118$]} \\
InternVL3.5-8B ($2.91 / .724$) & Open-weight ($.25$) & 39 (23) & $.747/.747/.726$ & \second{$.644{\rightarrow}.714$ [${+}.021, {+}.124$]} & \second{$.673{\rightarrow}.715$ [${-}.001, {+}.086$]} \\
InternVL3.5-8B ($2.91 / .724$) & Arbiter-free ($.45$) & 27 (19) & $.740/.740/.722$ & $.644{\rightarrow}.691$ [${+}.008, {+}.089$] & $.673{\rightarrow}.712$ [${+}.004, {+}.074$] \\
InternVL3.5-8B ($2.91 / .724$) & No gen.\ prior ($.40$) & 57 (34) & $.758/.758/.722$ & \best{$.644{\rightarrow}.717$ [${+}.018, {+}.129$]} & \best{$.673{\rightarrow}.751$ [${+}.035, {+}.124$]} \\
Qwen3-VL-8B ($3.03 / .748$) & Open-weight ($.45$) & 20 (14) & $.776/.776/.776$ & \second{$.686{\rightarrow}.756$ [${+}.033, {+}.115$]} & \second{$.700{\rightarrow}.759$ [${+}.023, {+}.098$]} \\
Qwen3-VL-8B ($3.03 / .748$) & Arbiter-free ($.00$) & 15 (12) & $.769/.769/.769$ & \best{$.686{\rightarrow}.758$ [${+}.032, {+}.119$]} & $.700{\rightarrow}.755$ [${+}.020, {+}.093$] \\
Qwen3-VL-8B ($3.03 / .748$) & No gen.\ prior ($.30$) & 43 (21) & $.751/.751/.751$ & $.686{\rightarrow}.734$ [${-}.005, {+}.104$] & \best{$.700{\rightarrow}.766$ [${+}.014, {+}.117$]} \\
Qwen3-VL-32B ($3.17 / .772$) & Open-weight ($.00$) & 10 (6) & $.780/.780/.780$ & \best{$.762{\rightarrow}.776$ [${-}.011, {+}.045$]} & \best{$.768{\rightarrow}.790$ [${+}.001, {+}.047$]} \\
Qwen3-VL-32B ($3.17 / .772$) & Arbiter-free ($.00$) & 6 (5) & $.783/.783/.783$ & \best{$.762{\rightarrow}.776$ [${-}.003, {+}.037$]} & \second{$.768{\rightarrow}.785$ [${+}.001, {+}.039$]} \\
Qwen3-VL-32B ($3.17 / .772$) & No gen.\ prior ($.60$) & 32 (14) & $.769/.769/.769$ & $.762{\rightarrow}.750$ [${-}.051, {+}.025$] & \second{$.768{\rightarrow}.785$ [${-}.018, {+}.056$]} \\
\bottomrule
\end{tabular*}
\par\vspace{1pt}
\parbox{\textwidth}{\scriptsize $^{\text{a}}$Bracketed intervals report paired 95\% bootstrap CIs on $\Delta$ vs unchecked decoding. Long-form external dev weights $(w_{\mathrm{vis}}, w_{\mathrm{det}}, w_{\mathrm{db}}, w_{\mathrm{owl}})$ are $(2.38, 2.38, 1.87, 0.00)$ on Dream-VL-7B, $(2.14, 2.14, 1.99, 0.14)$ on LLaDA-V-8B, $(2.17, 2.33, 1.90, 0.00)$ on LaViDa-8B, $(2.57, 2.41, 1.92, 0.41)$ on Dimple-7B, $(2.74, 2.24, 1.91, 0.06)$ on DiffusionVL-7B, $(2.71, 2.42, 2.00, 0.00)$ on Qwen2.5-VL-7B, $(2.16, 2.27, 1.83, 0.00)$ on InternVL3.5-8B, $(2.33, 2.25, 1.74, 0.00)$ on Qwen3-VL-8B and $(2.47, 2.33, 1.79, 0.00)$ on Qwen3-VL-32B; four-turn dialogue external dev weights ($n = 123$) are $(w_{\mathrm{vis}}, w_{\mathrm{det}}, w_{\mathrm{db}}, w_{\mathrm{owl}}, w_{\mathrm{arb}}) = (2.87, 2.68, 2.50, 1.06, 3.03)$, with pooled external weights $w_{\mathrm{ext}} = 2.68$ (open-weight), $3.03$ (arbiter-free) and $3.08$ (unified conflict-arbitrated).}
\end{table*}

Each verification module interacts with the active decoding state through bounded candidate scoring without free-form text generation:
\begin{enumerate}
  \item \textbf{Online partial-state claim monitor (Jev, jev-1.13.0 \citep{typesafe2026jev})}: It is a text-only judgment API provided with the prompt and the partial decoded sequence up to step $t$. Uncommitted diffusion slots are masked. It judges structured questions belonging to six different categories (count and object, attribute and relation, and negation and non-visual). In case of a partial diffusion canvas, a pending state defers checking split numerals up to three times within a $\pm 3$-token window until the governed head noun is revealed.
  \item \textbf{Visual verifier (Gemini Decision, gemini-decision-1 \citep{google2026geminidecision})}: It is a multimodal decision API which takes as input an image along with batched claim queries ($0.93\text{--}0.99$ requests and $756\text{--}1{,}202$ input tokens per long-form description; $1\text{--}18$ questions per request for single-answer QA). The output is a normalized probability over a discrete set of candidates, i.e., present/absent for object remasking ($P(\text{absent}) \ge 0.80$) and yes/no for binary QA. For count queries, we score over $\{0, \dots, 6, 7+\}$ on long-form descriptions (where non-unit claims are substituted in $\{1, \dots, 6\}$) and $\{0, \dots, 8, 9+\}$ on open-pool dialogues. For single-turn reasoning queries, we score against a set of benchmark-defined options for multiple-choice QA and chart and math tasks.
  \item \textbf{Multi-source conflict arbiter (Jev, jev-1.13.0)}: The text-only arbiter is only applied when there are conflicts among visual evidence sources. If there is strong visual consensus ($\ge 0.75$ agreeing with detector counts), we skip arbitration (\cref{tab:ed_latency}a). Laplace smoothing is applied on descriptions ($\varepsilon_{\mathrm{gen}} = 0.40$), categorical verifiers ($\varepsilon_s = 0.02\text{--}0.04$), and multi-threshold detector counts ($\varepsilon_s = 0.08$) for the channel distributions in \cref{eq:prior_fusion}. For descriptions and dialogues, Jev uses Gemini Decision probabilities and Grounding DINO counts to score the candidate set (scaling dialogue probabilities by the non-abstention mass $1 - p_{\mathrm{abstain}}$). Across the nine visual QA benchmarks, Jev selects the argmax candidate for contested items ($43\%$ pooled).
  \item \textbf{Pure-text verifiers (Jev, jev-1.13.0, and Gemini Decision, gemini-decision-1)}: ProcessBench evaluates each prefix step $k$ given the problem and steps $0 \dots k$. On ProofWriter we use sentence boundaries to evaluate entailment of the greedy step and two sampled candidates before KV-cache extension (falling back to the conclusion for hybrid repair), and also score a three-way entailment of true/false/unknown conclusions. For MuSiQue, Hop-1 checks whether the referenced paragraph entails the bridge entity (falling back to $1$-of-$20$ localization if this fails), before $1$-of-$20$ Hop-2 supporting-paragraph selection.
\end{enumerate}

\phantomsection
\addcontentsline{toc}{section}{Supplementary Section S7: Experimental protocols and dataset partitions}
\subsection*{Supplementary Section S7: Experimental protocols and dataset partitions}

\paragraph{Generator decoding budgets and tool configurations.} In \cref{tab:si_configs}, we summarize the various decoding paradigms and floating-point precisions, along with canvas or new-token budgets, denoising schedules, and implementation details for all nine open-weight vision-language generators \citep{austin2021d3pm,mdlm2024,chang2022maskgit,arriola2025bd3lm}. For open-weight auxiliary vision tools, we employed box score thresholds $0.25\text{--}0.45$ and text score thresholds $0.20\text{--}0.25$ for Grounding DINO \citep{liu2024groundingdino} tiny and base models. For OWLv2 \citep{minderer2023owlv2} ViT-B/16, we set the score threshold to $0.20$ (with halved cutoffs for $0.15\text{--}0.25$ and class-agnostic non-maximum suppression at intersection-over-union $0.50$). For short-answer visual probes with Qwen2.5-VL-3B-Instruct \citep{bai2025qwen25vl}, we performed greedy generation up to $12$ tokens.

\begin{table*}[!htbp]
\centering
\caption{\textbf{Generator architectures, numerical precisions, decoding budgets and schedule configurations.} Summary of all nine open-weight vision-language generators evaluated across commitment-dynamics, counterfactual, long-form description, multi-turn dialogue, visual QA and pure-text benchmarks.}
\label{tab:si_configs}
\scriptsize
\setlength{\tabcolsep}{2.5pt}
\renewcommand{\arraystretch}{1.12}
\begin{tabularx}{\textwidth}{@{}ll>{\raggedright\arraybackslash}p{1.65cm}>{\raggedright\arraybackslash}p{4.25cm}Y@{}}
\toprule
Generator & Paradigm & Precision & Task canvas / token budgets & Schedule and implementation notes \\
\midrule
Dream-VL-7B \citep{dreamvl2025} & Masked diffusion & bfloat16 & $L{=}96, S{=}96$ (COCO counts); $L{=}128, S{=}128$ (AMBER-gen, CHAIR); $L{=}64, S{=}64$ (COCO timing, 5-field); $L{=}32, S{=}32$ (VSR) & Greedy 1-token/step confidence unmasking; standard attention-mask fix in forward pass \\
LLaDA-V-8B \citep{llada2025,lladav2025} & Masked diffusion & float16 / bfloat16$^{\text{a}}$ & $L{=}96, S{=}96$ (COCO counts); $L{=}128, S{=}128$ (CHAIR); $L{=}64, S{=}64$ (COCO timing, 5-field); $L{=}32, S{=}32$ (VSR) & Greedy confidence unmasking across scheduled steps \\
LaViDa-LLaDA-8B \citep{lavida2025} & Masked diffusion & bfloat16 & $L{=}96, S{=}96$ (COCO counts); $L{=}16, S{=}8$ (VQAv2 rollouts) & Decoded without prefix-LM masking; logit-normal schedule shift $3.0$ on VQAv2 \\
Dimple-7B \citep{dimple2025} & Masked diffusion & bfloat16 & $L{=}64, S{=}64$ (COCO counts) & Greedy MaskGIT-plus confidence-threshold ($0.95$) schedule \\
DiffusionVL-7B \citep{diffusionvl2025} & Block diffusion & bfloat16 & $L{=}96$, block size $B{=}8$ (COCO counts) & $8$ bidirectional confidence-ordered steps/block ($39$ total steps before EOS) into persistent KV cache; initialized from Qwen2.5-VL-7B \\
Qwen2.5-VL-7B \citep{bai2025qwen25vl} & Autoregressive & bfloat16 & $128$ new tokens (descriptions); task-matched on dialogues & Greedy ($\text{temperature}{=}0$), unquantized KV cache \\
InternVL3.5-8B \citep{internvl35_2025} & Autoregressive & bfloat16 & $128$ new tokens (descriptions); task-matched on dialogues & Greedy ($\text{temperature}{=}0$), unquantized KV cache \\
Qwen3-VL-8B \citep{qwen3vl2025} & Autoregressive & bfloat16 & $128$ new tokens (descriptions); task-matched on dialogues and pure-text tasks & Greedy ($\text{temperature}{=}0$; $\text{temperature}{=}0.7$ step candidates on ProofWriter), unquantized KV cache \\
Qwen3-VL-32B \citep{qwen3vl2025} & Autoregressive & bfloat16 & $128$ new tokens (descriptions); task-matched on dialogues & Greedy ($\text{temperature}{=}0$), unquantized KV cache \\
\bottomrule
\end{tabularx}
\par\vspace{2pt}
\parbox{\textwidth}{\footnotesize $^{\text{a}}$LLaDA-V-8B ran in float16 for commitment-dynamics, counterfactual and state-repair experiments and in bfloat16 for long-form, multi-turn and nine-benchmark QA evaluations.}
\end{table*}

\paragraph{Counterfactual scene geometry and five-field records.} For the $2 \times 2$ timing intervention, there are $C = 106$ semantic clusters and $320$ scene variants. Photos are positioned on the left $78\%$ of the canvas, and a black circle or triangle is centered in the white right margin ($22\%$). The five-field structured records ($L = 64$) contain four repeated target-answer slots and one independent slot for the margin shape, with slot 1 clamped at update $0$ or $40$. Natural COCO scene entries ($n = 400$; $123$ development, $277$ held-out) and programmatic geometric entries ($360$ count items, $160$ position items, $160$ color items, and $270$ presence items; \cref{tab:ed_records}) employ the same five-slot template across unchecked decoding, write-time decoding, post-hoc editing, prompt-evidence, and hybrid conditions.

\paragraph{External visual QA and pure-text partitions.} Visual QA benchmarks were partitioned using a fixed image-ID hash into $30\%$ development for selecting $\tau_{\mathrm{dev}}$ and $70\%$ held-out test: we had $4{,}724$ test questions for Dream-VL-7B and $4{,}062$ for LLaDA-V-8B (\cref{tab:ed_qa_full}). Sizes of the held-out tests are $1{,}087$ and $425$ for POPE \citep{pope2023}, $340$ for CountBenchQA \citep{paiss2023countbench,beyer2024paligemma}, $700$ for TallyQA \citep{acharya2019tallyqa}, and $154$ for MME-4 \citep{mme2023}. There are $352$ items for VSR \citep{vsr2023}, $660$ for AMBER discriminative \citep{wang2023amber}, $722$ for GQA \citep{hudson2019gqa}, $368$ for ChartQAPro \citep{masry2025chartqapro}, and $341$ for MathVista testmini \citep{lu2024mathvista} in the other visual QA suites. For the pure-text benchmarks, we have $154$ development and $387$ held-out prompts for IFEval \citep{zhou2023ifeval} ($261$ prefix-decidable constraints and $524$ prompts with $803$ constraints for neural verification), $63$ development and $137$ held-out prompts for ProofWriter \citep{tafjord2021proofwriter} (depths $1, 2, 3, 5$), and $69$ development and $131$ held-out prompts for MuSiQue \citep{trivedi2022musique} ($20$ candidate Wikipedia paragraphs per question).

\paragraph{State replay and latency accounting.} Long-form description benchmarks were conducted using a single 96 GB NVIDIA RTX PRO 6000 GPU, while dialogues, visual QA, and pure-text benchmarks used single NVIDIA A100/H100 GPUs. During batch ablations we saved the initial commitment trajectory, step timestamps, verification queries, and cached probability outputs. We deterministically replayed triggered items starting from the first accepted override step $t^*$, and untouched items retained their original output. We report generator continuation overhead (\cref{tab:ed_latency}a) by multiplying the trigger rate of each model with its measured continuation time. Live API P50/P95 latency and token budget values are presented in separate columns (\cref{tab:ed_latency}a,b).

\begin{table*}[!htbp]
\centering
\caption{\textbf{Exact source-coalition and spatial image-region Shapley attribution before and after write-time state updates.} \textbf{a}, Exact $2^5 = 32$ source-coalition Shapley decomposition of override margin $f(C) = p_{\mathrm{post}}(v^* \mid C) - p_{\mathrm{post}}(v_{\mathrm{written}} \mid C)$ across edited long-form count claims ($7$ models) and held-out Turn 1 dialogue overrides, reporting per-source $\phi_s$, external sign consensus $\rho_{\mathrm{ext}}$ and leave-one-source-out stability $\sigma_{\mathrm{LOO}}$. \textbf{b}, Exact $2^M \le 128$ spatial image-region Shapley attribution ($1{,}848$ silhouette-free mean-RGB coalitions across $22$ edited and disputed photographs) for the visual verifier, reporting expected-count gain $\mathbb{E}[N \mid I_{\mathrm{full}}] - \mathbb{E}[N \mid I_{\varnothing}]$, foreground instance grounding share $G_{\mathrm{inst}}$, and per-region attributions on case-study photographs. \textbf{c}, Generator spatial Shapley attribution on Qwen3-VL-32B ($13$ edited captions; $11$ with downstream numerals) and Dream-VL-7B ($38$ edited captions; $15$ with downstream numerals) comparing unchecked source grounding and before-versus-after write-time state repair ($\Delta\phi_r = \phi_r^{\mathrm{after}} - \phi_r^{\mathrm{before}}$).}
\label{tab:si_shap}
\tiny
\setlength{\tabcolsep}{1.3pt}
\renewcommand{\arraystretch}{0.92}
\begin{tabularx}{\textwidth}{@{}llccccY@{}}
\toprule
\multicolumn{7}{@{}p{\textwidth}@{}}{{\textbf{a\quad Multi-source coalition exact Shapley attribution ($2^5 = 32$ coalitions over $\mathcal{S}_{\mathrm{coal}} = \{\mathrm{gen}, \mathrm{det}, \mathrm{owlv2}, \mathrm{vis}, \mathrm{arb}\}$)}}}\\
\midrule
Group and outcome & $n$ & $\phi_{\mathrm{gen}}$ & $\phi_{\mathrm{det}}/\phi_{\mathrm{owl}}$ & $\phi_{\mathrm{vis}}/\phi_{\mathrm{arb}}$ & Net $f(\mathcal{S}_{\mathrm{coal}})$ & Consensus $\rho_{\mathrm{ext}}$ / stability $\sigma_{\mathrm{LOO}}$ \\
\midrule
LF rescued ($v_{\mathrm{old}} \neq y, v^*{=}y$) & 162 & $-0.368$ & ${+}.436/{+}.005$ & ${+}.379/{+}.419$ & ${+}0.871$ ($p_{v^*}{=}.926$) & $\rho_{\mathrm{ext}} = 0.966$; $\sigma_{\mathrm{LOO}} = \mathbf{0.895}$ \\
LF COCO omitted ($1228, 274470$) & 3 & $-0.387$ & ${+}.491/{-}.002$ & ${+}.326/{+}.555$ & ${+}0.984$ ($p_{v^*}{=}.992$) & $\rho_{\mathrm{ext}} = 0.990$; $\sigma_{\mathrm{LOO}} = \mathbf{0.867}$ \\
LF genuine damaged ($v_{\mathrm{old}}{=}y$) & 4 & $-0.673$ & ${+}.339/{+}.000$ & ${+}.509/{+}.324$ & ${+}0.499$ ($p_{v^*}{=}.749$) & $\rho_{\mathrm{ext}} = 0.919$; $\sigma_{\mathrm{LOO}} = 0.688$ \\
LF COCO conflated ($356586, 410735$) & 2 & $-0.802$ & $-.287/{-}.012$ & ${+}.892/{+}.197$ & $-0.011$ ($p_{v^*}{=}.493$) & $\rho_{\mathrm{ext}} = 0.768$; $\sigma_{\mathrm{LOO}} = 0.600$ \\
LF wrong-to-wrong ($v^* \neq y$) & 56 & $-0.389$ & ${+}.063/{+}.011$ & ${+}.391/{+}.466$ & ${+}0.541$ ($p_{v^*}{=}.730$) & $\rho_{\mathrm{ext}} = 0.868$; $\sigma_{\mathrm{LOO}} = 0.705$ \\
Dialogue HO: Dream hit/miss & 52/16 & -- & -- & -- & ${+}0.788$ vs ${+}0.357$ & $\sigma_{\mathrm{LOO}}: \mathbf{0.835}$ vs $0.638$ \\
Dialogue HO: Qwen3-32B hit/miss & 19/19 & -- & -- & -- & ${+}0.113$ vs $-0.301$ & $\sigma_{\mathrm{LOO}}: \mathbf{0.516}$ vs $0.358$ \\
\bottomrule
\end{tabularx}

\vspace{2pt}

\begin{tabularx}{\textwidth}{@{}llccccY@{}}
\toprule
\multicolumn{7}{@{}p{\textwidth}@{}}{{\textbf{b\quad Verifier spatial image-region exact Shapley attribution ($2^M \le 128$ coalitions; $1{,}848$ masked evaluations)}}}\\
\midrule
Group or photograph & Masks & $\mathbb{E}[N]_{\varnothing{\rightarrow}\mathrm{full}}$ & $p_{\mathrm{vis}}(v^*)$ & $G_{\mathrm{inst}}$ & $\sum_{\mathrm{box}} \phi_{\mathbb{E}[N]}$ & Per-region $\phi$ breakdown ($\mathbb{E}[N]$ or $P(v^*)$) \\
\midrule
Qwen3-32B rescued ($n{=}9$) & $8\text{--}128$ & -- & $0.555$ & $\mathbf{0.783}$ & $+2.644$ & Unchecked $G_{\mathrm{inst}}{=}0.227$ ($\Delta{=}{+}0.556$ [${+}.420, {+}.690$]; ${+}.514$ all $13$) \\
COCO omitted ($1228, 274470$) & $64$ & -- & $0.350$ & $\mathbf{0.959}$ & $+2.986$ & vs rescued $0.811$ ($n{=}11$); genuine dmg.\ $0.683$ ($n{=}5$); conflated $0.519$ \\
COCO 1228 ($4{\rightarrow}5$ zebras) & $64$ & $1.58{\rightarrow}4.83$ & $0.378$ & $\mathbf{0.979}$ & $+2.672$ & 4 boxes ${+}.81,{+}.30,{+}.81,{+}.75$; 5th unboxed zebra $\mathbf{{+}0.646}$ (bg $-.07$) \\
COCO 356586 ($4{\rightarrow}2$ donuts) & $64$ & $1.80{\rightarrow}1.99$ & $0.909$ & $0.521$ & $+0.221$ & $\phi_{P(2)}$: 2 choc.\ donuts $\mathbf{{+}.360,{+}.167}$ vs \emph{concha} $\mathbf{-.010}$, roll ${+}.098$ \\
COCO 529549 ($3{\rightarrow}5$ eleph.) & $128$ & $1.58{\rightarrow}4.29$ & $0.297$ & $\mathbf{0.926}$ & $+2.505$ & All 5 boxes positive: ${+}.62,{+}.23,{+}.82,{+}.09,{+}.74$ (top bg ${+}.05$) \\
COCO 501031 ($3{\rightarrow}5$ men) & $128$ & $1.34{\rightarrow}4.95$ & $0.881$ & $\mathbf{0.858}$ & $+3.135$ & All 5 men positive: ${+}.71,{+}.50,{+}.67,{+}.68,{+}.58$ (vs raw $G_{\mathrm{inst}}{=}0.066$) \\
\bottomrule
\end{tabularx}

\vspace{2pt}

\begin{tabularx}{\textwidth}{@{}llccccY@{}}
\toprule
\multicolumn{7}{@{}p{\textwidth}@{}}{{\textbf{c\quad Generator downstream spatial Shapley before versus after write-time state updates ($\Delta\phi_r = \phi_r^{\mathrm{after}} - \phi_r^{\mathrm{before}}$)}}}\\
\midrule
Generator and condition & $n$ (masks) & $P(v_{\mathrm{sub}})_{\mathrm{bef{\rightarrow}aft}}$ & $P_{\mathrm{aft}}(I_{\varnothing})$ & $G_{\mathrm{inst,bef{\rightarrow}aft}}$ & $\sum_{\mathrm{inst}} \phi_{P,\mathrm{bef{\rightarrow}aft}}$ & State-vision interaction / mechanistic signature \\
\midrule
Qwen3-32B downstream & $11$ ($32\text{--}128$) & $.623{\rightarrow}\mathbf{.905}$ & $0.788$ & $.420{\rightarrow}\mathbf{.500}$ & ${+}.177{\rightarrow}{+}.067$ & Paired $\Delta P(v_{\mathrm{sub}}) = {+}0.282$ [${+}0.028, {+}0.550$] \\
\quad COCO 501031 (``two'' men) & $1$ ($128$) & $1.00{\rightarrow}\mathbf{1.00}$ & $1.000$ & $.766{\rightarrow}.503$ & ${+}.634{\rightarrow}{+}.000$ & Log-odds localize onto mound men: box 3 $\mathbf{{+}3.64}$, box 4 $\mathbf{{+}2.59}$ \\
\quad COCO 227599 (``four'' surf.) & $1$ ($128$) & $.920{\rightarrow}.798$ & $0.079$ & $.502{\rightarrow}\mathbf{.738}$ & ${+}.446{\rightarrow}\mathbf{{+}.530}$ & Visual subgroup strengthened ($I_{\varnothing}$ only $0.079$ vs $0.798$ full) \\
Dream-7B restatements & $6$ ($32\text{--}64$) & $.019{\rightarrow}\mathbf{.861}$ & $0.946$ & $.375{\rightarrow}.116$ & ${+}.001{\rightarrow}-.085$ & Canvas state dominates ($\Delta P = {+}0.843$ [${+}0.746, {+}0.921$]) \\
Dream-7B subgroups & $9$ ($64\text{--}128$) & $.557{\rightarrow}\mathbf{.692}$ & $0.648$ & $.474{\rightarrow}.353$ & ${+}.046{\rightarrow}{+}.019$ & Complement ($529549$: $.000{\rightarrow}.806$) vs open splits below \\
\quad COCO 561928 (``three'' bikes) & $1$ ($32$) & $.062{\rightarrow}\mathbf{.910}$ & $0.879$ & $.204{\rightarrow}\mathbf{.543}$ & $-.007{\rightarrow}\mathbf{{+}.028}$ & Rescued $2{\rightarrow}3$ bikes (verifier $G_{\mathrm{inst}} = 0.861$, all 3 boxes $> 0$) \\
\quad COCO 347557 (sub $2$) & $1$ ($128$) & $.000{\rightarrow}\mathbf{.576}$ & $0.343$ & $.078{\rightarrow}\mathbf{.866}$ & $-.001{\rightarrow}\mathbf{{+}.231}$ & Lifting ``three'' lock activates $2{+}3$ visual split ($\Delta \mathcal{I}_{\mathrm{LO}}{=}{+}2.16$) \\
\bottomrule
\end{tabularx}
\end{table*}

\begin{table*}[!htbp]
\centering
\caption{\textbf{Four-turn visual dialogue verification across calibration splits, posterior ablations, model families and sampling temperatures.} Turn-by-turn plain accuracy (Turns 1, 2 and 4; Turn 3 is an unscored distractor summary), category-count cluster-weighted mean accuracy with 95\% bootstrap CIs, paired accuracy differences compared to unchecked decoding and post-hoc Turn 1 text editing, generator decodes per dialogue (write-time verification / post-hoc Turn 1 text edit with Turns 2--4 regenerated), and Turn 1 trigger counts (exact ground-truth hits in parentheses). For open-pool dialogues, we use the unified log-odds posterior on the development split.}
\label{tab:ed_chains_full}
\tiny
\setlength{\tabcolsep}{0.6pt}
\renewcommand{\arraystretch}{0.86}
\begin{tabular*}{\textwidth}{@{\extracolsep{\fill}}lccccc@{}}
\toprule
\multicolumn{6}{@{}p{\textwidth}@{}}{{\textbf{a\quad Held-out open-pool dialogues ($n = 277$; $n = 160$ on LLaDA-V-8B; calibrated on $n = 123$ development dialogues)$^{\text{a}}$}}} \\
\midrule
Generator and condition & Turns 1/2/4 & Cluster mean [95\% CI] & $\Delta$ vs raw [95\% CI] & $\Delta$ vs post [95\% CI] & Dec.; trig.\ (truth) \\
\midrule
Dream-VL-7B, unchecked & .599/.599/.599 & .559 [.477, .635] & -- & -- & 4.00 ; -- \\
Dream-VL-7B, open-weight & .700/.697/.697 & .669 [.595, .739] & \gain{${+}.110$} [${+}.052,{+}.171$] & \gain{${+}.068$} [${+}.029,{+}.109$] & 4.00/4.66; 61 (38) \\
Dream-VL-7B, arbiter-free & .740/.736/.736 & .712 [.639, .777] & \gain{${+}.152$} [${+}.091,{+}.215$] & \gain{${+}.099$} [${+}.059,{+}.141$] & 4.00/4.60; 55 (42) \\
Dream-VL-7B, no gen.\ prior & \best{.751/.747/.747} & \best{.724 [.656, .789]} & \gain{${+}.165$} [${+}.097,{+}.232$] & \gain{${+}.107$} [${+}.062,{+}.153$] & 4.00/4.81; 75 (52) \\
Dream-VL-7B, unified write & \second{.747/.744/.744} & \second{.721 [.649, .785]} & \gain{${+}.162$} [${+}.106,{+}.222$] & \gain{${+}.106$} [${+}.069,{+}.145$] & 4.00/4.62; 57 (44) \\
Dream-VL-7B, unified post & .747/.599/.599 & .615 [.541, .683] & \gain{${+}.056$} [${+}.036,{+}.076$] & -- & 4.00; 57 (44) \\
LLaDA-V-8B (160), unchecked & .475/.475/.469 & .439 [.348, .534] & -- & -- & 4.00 ; -- \\
LLaDA-V-8B (160), no gen.\ prior & \second{.700/.694/.694} & \second{.700 [.611, .781]} & \gain{${+}.261$} [${+}.162,{+}.364$] & \gain{${+}.173$} [${+}.107,{+}.241$] & 4.00/5.14; 61 (43) \\
LLaDA-V-8B (160), unified write & \best{.713/.706/.706} & \best{.706 [.621, .786]} & \gain{${+}.267$} [${+}.166,{+}.371$] & \gain{${+}.178$} [${+}.111,{+}.246$] & 4.00/5.09; 58 (43) \\
LLaDA-V-8B (160), unified post & .713/.475/.469 & .528 [.454, .607] & \gain{${+}.089$} [${+}.056,{+}.124$] & -- & 4.00; 58 (43) \\
Qwen2.5-VL-7B, unchecked & .726/.726/.726 & .707 [.638, .772] & -- & -- & 4.00 ; -- \\
Qwen2.5-VL-7B, no gen.\ prior & \second{.765/.765/.765} & \second{.746 [.681, .807]} & \gain{${+}.039$} [${-}.018,{+}.095$] & \gain{${+}.026$} [${-}.012,{+}.063$] & 4.00/4.54; 50 (28) \\
Qwen2.5-VL-7B, unified write & \best{.783/.783/.783} & \best{.764 [.695, .824]} & \gain{${+}.056$} [${+}.015,{+}.101$] & \gain{${+}.037$} [${+}.010,{+}.068$] & 4.00/4.37; 34 (24) \\
Qwen2.5-VL-7B, unified post & .783/.726/.726 & .726 [.659, .785] & \gain{${+}.019$} [${+}.005,{+}.034$] & -- & 4.00; 34 (24) \\
InternVL3.5-8B, unchecked & .682/.682/.686 & .644 [.566, .716] & -- & -- & 4.00 ; -- \\
InternVL3.5-8B, no gen.\ prior & \second{.758/.758/.722} & \second{.717 [.651, .781]} & \gain{${+}.073$} [${+}.018,{+}.129$] & \gain{${+}.044$} [${+}.010,{+}.080$] & 4.00/4.62; 57 (34) \\
InternVL3.5-8B, unified write & \best{.762/.762/.736} & \best{.719 [.647, .785]} & \gain{${+}.075$} [${+}.029,{+}.123$] & \gain{${+}.047$} [${+}.017,{+}.078$] & 4.00/4.39; 36 (26) \\
InternVL3.5-8B, unified post & .762/.682/.686 & .672 [.598, .739] & \gain{${+}.028$} [${+}.012,{+}.045$] & -- & 4.00; 36 (26) \\
Qwen3-VL-8B, unchecked & .726/.726/.726 & .686 [.609, .754] & -- & -- & 4.00 ; -- \\
Qwen3-VL-8B, open-weight & \best{.776/.776/.776} & \second{.756 [.688, .817]} & \gain{${+}.070$} [${+}.033,{+}.115$] & \gain{${+}.048$} [${+}.023,{+}.078$] & 4.00/4.22; 20 (14) \\
Qwen3-VL-8B, arbiter-free & \second{.769/.769/.769} & \best{.758 [.692, .820]} & \gain{${+}.072$} [${+}.032,{+}.119$] & \gain{${+}.049$} [${+}.022,{+}.081$] & 4.00/4.16; 15 (12) \\
Qwen3-VL-8B, no gen.\ prior & .751/.751/.751 & .734 [.668, .798] & \gain{${+}.048$} [${-}.005,{+}.104$] & \gain{${+}.033$} [${-}.003,{+}.071$] & 4.00/4.47; 43 (21) \\
Qwen3-VL-8B, unified write & \second{.769/.769/.769} & .749 [.680, .814] & \gain{${+}.063$} [${+}.022,{+}.109$] & \gain{${+}.043$} [${+}.015,{+}.075$] & 4.00/4.23; 21 (14) \\
Qwen3-VL-8B, unified post & .765/.726/.726 & .706 [.633, .769] & \gain{${+}.020$} [${+}.006,{+}.035$] & -- & 4.00; 21 (14) \\
Qwen3-VL-32B, unchecked & .773/.773/.773 & .762 [.690, .825] & -- & -- & 4.00 ; -- \\
Qwen3-VL-32B, open-weight & \second{.780/.780/.780} & \best{.776 [.709, .835]} & \gain{${+}.014$} [${-}.011,{+}.045$] & \gain{${+}.009$} [${-}.008,{+}.029$] & 4.00/4.11; 10 (6) \\
Qwen3-VL-32B, arbiter-free & \best{.783/.783/.783} & \best{.776 [.706, .837]} & \gain{${+}.014$} [${-}.003,{+}.037$] & \gain{${+}.009$} [${-}.004,{+}.024$] & 4.00/4.06; 6 (5) \\
Qwen3-VL-32B, no gen.\ prior & .769/.769/.769 & .750 [.682, .813] & ${-}.012$ [${-}.051,{+}.025$] & ${-}.008$ [${-}.034,{+}.017$] & 4.00/4.35; 32 (14) \\
Qwen3-VL-32B, unified write & \best{.783/.783/.783} & \second{.769 [.697, .830]} & \gain{${+}.007$} [${-}.008,{+}.024$] & \gain{${+}.005$} [${-}.005,{+}.016$] & 4.00/4.09; 8 (5) \\
Qwen3-VL-32B, unified post & .783/.773/.773 & .764 [.694, .827] & \gain{${+}.002$} [${-}.003,{+}.008$] & -- & 4.00; 8 (5) \\
\bottomrule
\end{tabular*}

\vspace{2pt}

\begin{tabular*}{\textwidth}{@{\extracolsep{\fill}}lccccc@{}}
\toprule
\multicolumn{6}{@{}p{\textwidth}@{}}{{\textbf{b\quad All dialogues ($n = 400$; $n = 167$ on LLaDA-V-8B), closed-candidate controls and stochastic sampling ($T = 1.0$, held-out $n = 277$)}}} \\
\midrule
Generator and condition ($n$) & T1 / T4 B${\rightarrow}$A & Cluster B${\rightarrow}$A & $\Delta$ vs raw [95\% CI] & $\Delta$ vs post [95\% CI] & Dec.; trig.\ (truth) \\
\midrule
Dream-VL-7B (400), unified$^{\text{b}}$ & $.610{\rightarrow}$\bestbox{.745/.743} & $.582{\rightarrow}$\bestbox{.737} & \gain{${+}.156$} [${+}.109,{+}.205$] & \gain{${+}.103$} [${+}.072,{+}.135$] & 4.00/4.62; 83 (61) \\
LLaDA-V-8B (167), unified$^{\text{b}}$ & $.479{\rightarrow}$\bestbox{.713/.707} & $.448{\rightarrow}$\bestbox{.705} & \gain{${+}.257$} [${+}.160,{+}.361$] & \gain{${+}.171$} [${+}.106,{+}.240$] & 4.00/5.08; 60 (44) \\
Qwen2.5-VL-7B (400), unified$^{\text{b}}$ & $.725{\rightarrow}$\bestbox{.770/.770} & $.709{\rightarrow}$\bestbox{.758} & \gain{${+}.049$} [${+}.016,{+}.086$] & \gain{${+}.033$} [${+}.011,{+}.057$] & 4.00/4.37; 49 (30) \\
InternVL3.5-8B (400), unified$^{\text{b}}$ & $.695{\rightarrow}$\bestbox{.760/.738} & $.673{\rightarrow}$\bestbox{.734} & \gain{${+}.061$} [${+}.025,{+}.099$] & \gain{${+}.038$} [${+}.015,{+}.062$] & 4.00/4.37; 49 (33) \\
Qwen3-VL-8B (400), unified$^{\text{b}}$ & $.733{\rightarrow}$\bestbox{.760/.760} & $.700{\rightarrow}$\bestbox{.747} & \gain{${+}.047$} [${+}.013,{+}.084$] & \gain{${+}.032$} [${+}.009,{+}.057$] & 4.00/4.22; 30 (17) \\
Qwen3-VL-32B (400), unified$^{\text{b}}$ & $.772{\rightarrow}$\bestbox{.790/.792} & $.768{\rightarrow}$\bestbox{.794} & \gain{${+}.026$} [${+}.003,{+}.050$] & \gain{${+}.018$} [${+}.002,{+}.034$] & 4.00/4.13; 18 (12) \\
Dream-VL-7B (277), closed & $.599{\rightarrow}.744$/$.744$ & $.559{\rightarrow}.728$ & \gain{${+}.166$} & \gain{${+}.111$} & 4.00/4.68; 63 (45) \\
LLaDA-V-8B (160), closed & $.475{\rightarrow}.694$/$.688$ & $.439{\rightarrow}.684$ & \gain{${+}.245$} [${+}.144,{+}.343$] & \gain{${+}.163$} [${+}.095,{+}.228$] & 4.00/5.03; 55 (42) \\
Qwen2.5-VL-7B (400), closed & $.725{\rightarrow}.743$/$.743$ & $.709{\rightarrow}.729$ & \gain{${+}.020$} [${+}.002,{+}.042$] & \gain{${+}.013$} [${+}.002,{+}.028$] & 4.00/4.11; 14 (10) \\
InternVL3.5-8B (400), closed & $.695{\rightarrow}.725$/$.713$ & $.673{\rightarrow}.696$ & \gain{${+}.023$} [${+}.002,{+}.047$] & \gain{${+}.013$} & 4.00/4.18; 24 (17) \\
Dream-VL-7B ($T{=}1$, S1), closed & -- & $.519{\rightarrow}$\bestbox{.732} & \gain{${+}.213$} & \gain{${+}.141$} (vs $.591$) & 4.00/5.04 ; -- \\
Dream-VL-7B ($T{=}1$, S2), T1/T1,2,4 & -- & $.388{\rightarrow}.654$/\bestbox{.735} & \gain{${+}.266$}/\gain{${+}.347$} & \gain{${+}.231$} (vs $.504$) & 4.00/5.47 ; -- \\
\bottomrule
\end{tabular*}
\par\vspace{1pt}
\parbox{\textwidth}{\scriptsize $^{\text{a}}$On held-out LLaDA-V-8B ($n = 160$), Qwen2.5-VL-7B ($n = 277$) and InternVL3.5-8B ($n = 277$), open-weight / arbiter-free write-time verification reached $0.635$ [${+}.095, {+}.302$] ($61$ triggers) / $0.698$ [${+}.158, {+}.363$] ($60$ triggers), $0.742$ [${-}.013, {+}.085$] ($35$ triggers) / $0.747$ [${-}.007, {+}.089$] ($30$ triggers), and $0.714$ [${+}.021, {+}.124$] ($39$ triggers) / $0.691$ [${+}.008, {+}.089$] ($27$ triggers), respectively (complete six-model ablation matrix across held-out and full splits in Supplementary Table S3b).\quad $^{\text{b}}$Across full open-pool splits ($n = 400$; $n = 167$ on LLaDA-V-8B), Turn 2 plain accuracy under unified write-time verification is $0.610{\rightarrow}0.743$ (Dream-VL-7B), $0.479{\rightarrow}0.707$ (LLaDA-V-8B; Turn 4 raw $0.473$), $0.725{\rightarrow}0.770$ (Qwen2.5-VL-7B), $0.695{\rightarrow}0.760$ (InternVL3.5-8B; Turn 4 raw $0.700$), $0.733{\rightarrow}0.760$ (Qwen3-VL-8B) and $0.770{\rightarrow}0.790$ (Qwen3-VL-32B); corresponding post-hoc Turn 1 text-edit cluster means are $0.634$, $0.534$, $0.725$, $0.696$, $0.715$ and $0.776$.}
\end{table*}

\begin{table*}[!htbp]
\centering
\caption{\textbf{Complete nine-benchmark visual reasoning accuracy matrix with paired 95\% bootstrap confidence intervals and rescued/damaged counts.} Held-out test accuracy (70\% image-disjoint split per benchmark; thresholds selected on 30\% development splits) for Dream-VL-7B (\textbf{a}) and LLaDA-V-8B (\textbf{b}) with unchecked decoding and four verification conditions compared to a direct visual-verifier reference (direct POPE accuracy is $0.866$ on both $941/1{,}087$ and $368/425$ model-specific test splits). For each verification condition, we report the held-out accuracy, the paired accuracy change ($\Delta$) and the number of rescued and damaged items (R/D) in line 1, and the paired 95\% bootstrap CI in line 2.}
\label{tab:ed_qa_full}
\scriptsize
\setlength{\tabcolsep}{2.2pt}
\renewcommand{\arraystretch}{1.02}
\begin{tabular*}{\textwidth}{@{\extracolsep{\fill}}lccccc@{}}
\toprule
\multicolumn{6}{@{}p{\textwidth}@{}}{{\textbf{a\quad Dream-VL-7B across nine held-out visual reasoning benchmarks ($N_{\text{test}} = 4{,}724$)}}} \\
\midrule
\makecell[l]{Benchmark ($n$)\\dir.\ verifier} & Raw & \makecell{Open-tool arb.\\acc. ($\Delta$; R/D)} & \makecell{Calibrated vis.\\acc. ($\Delta$; R/D)} & \makecell{Visual (single-ver.)\\acc. ($\Delta$; R/D)} & \makecell{Multi-source\\acc. ($\Delta$; R/D)} \\
\midrule
\makecell[l]{POPE (1,087)\\dir.\ 0.866} & 0.833 & \makecell{0.776 (${-}0.056$;101/162)\\{[}${-}0.084, {-}0.026${]}} & \makecell{0.866 (\gain{${+}0.033$};73/37)\\{[}${+}0.016, {+}0.052${]}} & \makecell{0.865 (\gain{${+}0.032$};72/37)\\{[}${+}0.015, {+}0.052${]}} & \makecell{\textbf{0.867} (\gain{${+}0.034$};74/37)\\{[}${+}0.017, {+}0.054${]}} \\
\makecell[l]{CountBench (340)\\dir.\ 0.853} & 0.756 & \makecell{0.715 (${-}0.041$;37/51)\\{[}${-}0.097, {+}0.015${]}} & \makecell{\textbf{0.882} (\gain{${+}0.126$};48/5)\\{[}${+}0.088, {+}0.168${]}} & \makecell{0.853 (\gain{${+}0.097$};55/22)\\{[}${+}0.047, {+}0.147${]}} & \makecell{0.856 (\gain{${+}0.100$};55/21)\\{[}${+}0.047, {+}0.150${]}} \\
\makecell[l]{TallyQA (700)\\dir.\ 0.781} & 0.764 & \makecell{0.596 (${-}0.169$;28/146)\\{[}${-}0.204, {-}0.136${]}} & \makecell{\textbf{0.800} (\gain{${+}0.036$};58/33)\\{[}${+}0.009, {+}0.063${]}} & \makecell{0.781 (\gain{${+}0.017$};65/53)\\{[}${+}0.013, {+}0.049${]}} & \makecell{0.779 (\gain{${+}0.014$};63/53)\\{[}${-}0.014, {+}0.044${]}} \\
\makecell[l]{MME-4 (154)\\dir.\ 0.948} & 0.935 & \makecell{0.779 (${-}0.156$;6/30)\\{[}${-}0.227, {-}0.084${]}} & \makecell{0.942 (\gain{${+}0.006$};1/0)\\{[}${+}0.000, {+}0.019${]}} & \makecell{\textbf{0.948} (\gain{${+}0.013$};6/4)\\{[}${-}0.026, {+}0.052${]}} & \makecell{\textbf{0.948} (\gain{${+}0.013$};6/4)\\{[}${-}0.026, {+}0.052${]}} \\
\makecell[l]{VSR (352)\\dir.\ 0.812} & 0.761 & \makecell{0.795 (\gain{${+}0.034$};33/21)\\{[}${-}0.006, {+}0.074${]}} & \makecell{\textbf{0.830} (\gain{${+}0.068$};39/15)\\{[}${+}0.028, {+}0.108${]}} & \makecell{0.812 (\gain{${+}0.051$};44/26)\\{[}${+}0.003, {+}0.099${]}} & \makecell{0.812 (\gain{${+}0.051$};44/26)\\{[}${+}0.003, {+}0.099${]}} \\
\makecell[l]{AMBER-disc (660)\\dir.\ 0.906} & 0.892 & \makecell{0.665 (${-}0.227$;46/196)\\{[}${-}0.271, {-}0.185${]}} & \makecell{\textbf{0.920} (\gain{${+}0.027$};28/10)\\{[}${+}0.009, {+}0.045${]}} & \makecell{0.906 (\gain{${+}0.014$};39/30)\\{[}${-}0.011, {+}0.038${]}} & \makecell{0.905 (\gain{${+}0.012$};39/31)\\{[}${-}0.012, {+}0.036${]}} \\
\makecell[l]{GQA (722)\\dir.\ 0.604} & 0.672 & \makecell{\textbf{0.680} (\gain{${+}0.008$};70/64)\\{[}${-}0.022, {+}0.040${]}} & \makecell{0.673 (\gain{${+}0.001$};1/0)\\{[}${+}0.000, {+}0.004${]}} & \makecell{0.652 (${-}0.019$;59/73)\\{[}${-}0.048, {+}0.011${]}} & \makecell{0.657 (${-}0.015$;63/74)\\{[}${-}0.047, {+}0.018${]}} \\
\makecell[l]{ChartQAPro (368)\\dir.\ 0.389} & 0.283 & \makecell{0.250 (${-}0.033$;12/24)\\{[}${-}0.065, {+}0.000${]}} & \makecell{0.380 (\gain{${+}0.098$};43/7)\\{[}${+}0.065, {+}0.136${]}} & \makecell{\textbf{0.394} (\gain{${+}0.111$};65/24)\\{[}${+}0.062, {+}0.160${]}} & \makecell{0.391 (\gain{${+}0.109$};65/25)\\{[}${+}0.060, {+}0.158${]}} \\
\makecell[l]{MathVista (341)\\dir.\ 0.716} & 0.619 & \makecell{0.674 (\gain{${+}0.056$};41/22)\\{[}${+}0.012, {+}0.100${]}} & \makecell{0.704 (\gain{${+}0.085$};44/15)\\{[}${+}0.044, {+}0.132${]}} & \makecell{\textbf{0.721} (\gain{${+}0.103$};58/23)\\{[}${+}0.053, {+}0.152${]}} & \makecell{\textbf{0.721} (\gain{${+}0.103$};57/22)\\{[}${+}0.053, {+}0.155${]}} \\
\bottomrule
\end{tabular*}

\vspace{3pt}

\begin{tabular*}{\textwidth}{@{\extracolsep{\fill}}lccccc@{}}
\toprule
\multicolumn{6}{@{}p{\textwidth}@{}}{{\textbf{b\quad LLaDA-V-8B across nine held-out visual reasoning benchmarks ($N_{\text{test}} = 4{,}062$)}}} \\
\midrule
\makecell[l]{Benchmark ($n$)\\dir.\ verifier} & Raw & \makecell{Open-tool arb.\\acc. ($\Delta$; R/D)} & \makecell{Calibrated vis.\\acc. ($\Delta$; R/D)} & \makecell{Visual (single-ver.)\\acc. ($\Delta$; R/D)} & \makecell{Multi-source\\acc. ($\Delta$; R/D)} \\
\midrule
\makecell[l]{POPE (425)\\dir.\ 0.866} & 0.734 & \makecell{0.800 (\gain{${+}0.066$};80/52)\\{[}${+}0.012, {+}0.120${]}} & \makecell{\textbf{0.889} (\gain{${+}0.155$};83/17)\\{[}${+}0.108, {+}0.198${]}} & \makecell{0.866 (\gain{${+}0.132$};93/37)\\{[}${+}0.078, {+}0.181${]}} & \makecell{0.864 (\gain{${+}0.129$};93/38)\\{[}${+}0.075, {+}0.179${]}} \\
\makecell[l]{CountBench (340)\\dir.\ 0.853} & 0.671 & \makecell{0.706 (\gain{${+}0.035$};65/53)\\{[}${-}0.026, {+}0.097${]}} & \makecell{\textbf{0.879} (\gain{${+}0.209$};76/5)\\{[}${+}0.162, {+}0.256${]}} & \makecell{0.853 (\gain{${+}0.182$};81/19)\\{[}${+}0.126, {+}0.235${]}} & \makecell{0.856 (\gain{${+}0.185$};81/18)\\{[}${+}0.129, {+}0.238${]}} \\
\makecell[l]{TallyQA (700)\\dir.\ 0.781} & 0.661 & \makecell{0.561 (${-}0.100$;54/124)\\{[}${-}0.134, {-}0.063${]}} & \makecell{0.779 (\gain{${+}0.117$};125/43)\\{[}${+}0.081, {+}0.153${]}} & \makecell{0.773 (\gain{${+}0.111$};126/48)\\{[}${+}0.076, {+}0.147${]}} & \makecell{\textbf{0.780} (\gain{${+}0.119$};131/48)\\{[}${+}0.083, {+}0.154${]}} \\
\makecell[l]{MME-4 (154)\\dir.\ 0.948} & 0.851 & \makecell{0.786 (${-}0.065$;12/22)\\{[}${-}0.136, {+}0.006${]}} & \makecell{0.909 (\gain{${+}0.058$};9/0)\\{[}${+}0.026, {+}0.097${]}} & \makecell{\textbf{0.948} (\gain{${+}0.097$};17/2)\\{[}${+}0.045, {+}0.149${]}} & \makecell{\textbf{0.948} (\gain{${+}0.097$};17/2)\\{[}${+}0.045, {+}0.149${]}} \\
\makecell[l]{VSR (352)\\dir.\ 0.812} & 0.727 & \makecell{0.798 (\gain{${+}0.071$};56/31)\\{[}${+}0.017, {+}0.122${]}} & \makecell{\textbf{0.832} (\gain{${+}0.105$};59/22)\\{[}${+}0.054, {+}0.156${]}} & \makecell{0.812 (\gain{${+}0.085$};65/35)\\{[}${+}0.026, {+}0.139${]}} & \makecell{0.812 (\gain{${+}0.085$};65/35)\\{[}${+}0.026, {+}0.139${]}} \\
\makecell[l]{AMBER-disc (660)\\dir.\ 0.906} & 0.717 & \makecell{0.662 (${-}0.055$;118/154)\\{[}${-}0.103, {-}0.008${]}} & \makecell{\textbf{0.906} (\gain{${+}0.189$};148/23)\\{[}${+}0.155, {+}0.224${]}} & \makecell{\textbf{0.906} (\gain{${+}0.189$};148/23)\\{[}${+}0.155, {+}0.224${]}} & \makecell{\textbf{0.906} (\gain{${+}0.189$};148/23)\\{[}${+}0.155, {+}0.224${]}} \\
\makecell[l]{GQA (722)\\dir.\ 0.604} & 0.359 & \makecell{\textbf{0.650} (\gain{${+}0.291$};242/32)\\{[}${+}0.252, {+}0.331${]}} & \makecell{0.604 (\gain{${+}0.245$};207/30)\\{[}${+}0.208, {+}0.280${]}} & \makecell{0.566 (\gain{${+}0.208$};180/30)\\{[}${+}0.173, {+}0.244${]}} & \makecell{0.618 (\gain{${+}0.259$};217/30)\\{[}${+}0.223, {+}0.295${]}} \\
\makecell[l]{ChartQAPro (368)\\dir.\ 0.389} & 0.111 & \makecell{0.139 (\gain{${+}0.027$};21/11)\\{[}${-}0.003, {+}0.057${]}} & \makecell{0.378 (\gain{${+}0.266$};105/7)\\{[}${+}0.217, {+}0.312${]}} & \makecell{0.378 (\gain{${+}0.266$};105/7)\\{[}${+}0.217, {+}0.315${]}} & \makecell{\textbf{0.380} (\gain{${+}0.269$};106/7)\\{[}${+}0.220, {+}0.318${]}} \\
\makecell[l]{MathVista (341)\\dir.\ 0.716} & 0.522 & \makecell{0.660 (\gain{${+}0.138$};63/16)\\{[}${+}0.091, {+}0.188${]}} & \makecell{\textbf{0.721} (\gain{${+}0.199$};85/17)\\{[}${+}0.147, {+}0.255${]}} & \makecell{0.713 (\gain{${+}0.191$};83/18)\\{[}${+}0.138, {+}0.246${]}} & \makecell{0.713 (\gain{${+}0.191$};83/18)\\{[}${+}0.141, {+}0.243${]}} \\
\bottomrule
\end{tabular*}
\end{table*}

\begin{table*}[!htbp]
\centering
\caption{\textbf{Controlled five-field visual records, external-versus-generator attribute boundaries and known-error state-repair ablations.} \textbf{a}, Downstream restatement accuracy with 95\% cluster-bootstrap CIs and rescued/damaged record counts for held-out natural COCO photographs ($n = 277$; rows marked $^{\dagger}$ evaluated on all $n = 400$ photographs). \textbf{b}, External-versus-generator accuracy comparison for programmatic count ($n = 360$), spatial position ($n = 160$), colour ($n = 160$) and binary object presence ($n = 270$) evaluations, with external evidence accuracy and downstream restatement accuracy evaluated prior to and after write-time verification (source-slot accuracy for rendered position; rescued/damaged column counts source-slot overrides). \textbf{c}, Controlled state-repair ablation with known early source errors ($n = 48$ semantic clusters per backbone with equal forward pass budgets).}
\label{tab:ed_records}
\footnotesize
\setlength{\tabcolsep}{2.2pt}
\renewcommand{\arraystretch}{1.04}
\begin{tabular*}{\textwidth}{@{\extracolsep{\fill}}llcccc@{}}
\toprule
\multicolumn{6}{@{}p{\textwidth}@{}}{{\textbf{a\quad Five-field record completion on held-out natural COCO photographs ($n = 277$)}}} \\
\midrule
Condition & Evidence / budget & \makecell{Dream-VL-7B\\acc. [95\% CI]} & \makecell{Dream\\R / D} & \makecell{LLaDA-V-8B\\acc. [95\% CI]} & \makecell{LLaDA\\R / D} \\
\midrule
Unchecked decoding & None (64/5 steps) & 0.556 [0.479, 0.627] & -- & 0.502 [0.432, 0.567] & -- \\
Write-time multi-src. & Five-tool (87/6 steps) & \best{0.742 [0.675, 0.803]} & 69/19 & 0.685 [0.618, 0.749] & 71/11 \\
Post-hoc template & Fixed schema (64/5) & \best{0.742 [0.675, 0.803]} & 69/19 & 0.686 [0.620, 0.750] & 71/11 \\
Evidence in prompt & Re-decode (128/10) & 0.668 [0.594, 0.733] & 69/37 & \second{0.711 [0.644, 0.773]} & 67/18 \\
Hybrid write + prompt & Replace + prompt & \second{0.696 [0.625, 0.761]} & 76/40 & \best{0.737 [0.670, 0.801]} & 82/25 \\
Low-conf. remasking & Internal confidence & 0.555 [0.478, 0.627] & 2/0 & 0.544 [0.484, 0.602]$^{\dagger}$ & 13/11$^{\dagger}$ \\
Blank-image contrast & Logit contrast & -- & -- & 0.429 [0.367, 0.491] & 8/23 \\
Oracle write-time$^{\dagger}$ & Oracle + exclusion & 1.000 & 173/0 & 0.899 [0.858, 0.939] & 176/0 \\
\bottomrule
\end{tabular*}

\vspace{3pt}

\begin{tabular*}{\textwidth}{@{\extracolsep{\fill}}llcccc@{}}
\toprule
\multicolumn{6}{@{}p{\textwidth}@{}}{{\textbf{b\quad External-versus-generator accuracy boundaries across count, position, colour and binary presence}}} \\
\midrule
Fact type and set ($n$) & Evidence source & \makecell{External\\truth acc.} & \makecell{Unchecked\\gen. acc.} & \makecell{Write-time\\verified} & \makecell{Rescued/\\damaged} \\
\midrule
Rendered position (160, LLaDA-V)$^{\S}$ & Box centres & 1.000 (160/160) & 0.500 & \best{0.956} & 73/0 \\
Prog. count (360, LLaDA-V) & Det. + Jev arbiter & 0.906 (326/360) & \makecell{0.761\\{[}0.704, 0.817{]}} & \makecell{\textbf{0.894}\\{[}0.849, 0.934{]}} & 46/0 \\
Prog. count (360, Dream-VL) & Det. + Jev arbiter & 0.906 (326/360) & 0.950 & \best{0.959} & 6/0 \\
COCO count (277, Dream-VL) & Multi-src. arbiter & 0.755 (99\% dec.) & \makecell{0.556\\{[}0.479, 0.627{]}} & \makecell{\textbf{0.742}\\{[}0.675, 0.803{]}} & 69/19 \\
Crop colour (160, LLaDA-V) & Crop + aux. VLM & 0.962 (150/156) & 0.850 & \best{0.863} & 9/3 \\
COCO presence (270, both) & Detector recall & 0.930 (251/270) & \best{0.960} & 0.956 & 2/3 \\
\bottomrule
\end{tabular*}

\vspace{3pt}

\begin{tabular*}{\textwidth}{@{\extracolsep{\fill}}llcc@{}}
\toprule
\multicolumn{4}{@{}p{\textwidth}@{}}{{\textbf{c\quad Known-error state repair on development clusters at matched budgets ($n = 48$/backbone; $n = 120$ long-infill)}}} \\
\midrule
Repair mechanism & Latent update scope & \makecell{Dream-VL-7B $\Delta$\\{[}95\% CI{]} (+66 fwd)} & \makecell{LLaDA-V-8B $\Delta$\\{[}95\% CI{]} (+6 fwd)} \\
\midrule
Source-only post-hoc & Source token only & ${+}0.0015$ [${-}0.0012, {+}0.0042$]$^{\ddagger}$ & ${+}0.0000$ (no gain) \\
Regional reconstruction & Source + shifted slots & \second{\gain{${+}0.2639$} [${+}0.1944, {+}0.3333$]} & \second{\gain{${+}0.0764$} [${+}0.0278, {+}0.1285$]} \\
Pre-commit rollback & Saved pre-error state & \best{\gain{${+}0.2743$}} & \best{\gain{${+}0.0868$}} \\
\bottomrule
\end{tabular*}
\par\vspace{2pt}
\parbox{\textwidth}{\footnotesize $^{\S}$Reports source-slot accuracy ($0.500 \to 0.956$; downstream restatement accuracy $0.924 \to 0.935$); all other rows in \textbf{b} report downstream restatement accuracy alongside source-slot rescued/damaged override counts.\quad $^{\ddagger}$Long-infill global sequence change ($P = 0.397$; target-slot recovery ${+}0.7833$ [${+}0.7083, {+}0.8583$]); on the $48$ development clusters with known injected source errors, source-only remasking yields ${+}0.0000$ downstream cascade gain on both backbones, whereas size-matched low-confidence regional remasking achieves ${+}0.2535$ on Dream-VL-7B and ${+}0.0764$ on LLaDA-V-8B (\cref{fig:ed_text_grounding}c).}
\end{table*}

\phantomsection
\addcontentsline{toc}{section}{Supplementary Section S8: Real-time surgical video write-time verification}
\subsection*{Supplementary Section S8: Real-time surgical video write-time verification}

\paragraph{Video KV-cache preservation and M-RoPE parity.} For video-language decoders (Qwen2.5-VL-7B-Instruct, SurgVidLM stage-2 checkpoint \citep{surgvidlm2025}, and Qwen3-VL-8B-Instruct in \texttt{bfloat16}), there is no need to re-encode multi-frame visual input after each edit. We use a text-only KV-cache rollback operator which performs one-time video and prompt prefill, caches the prompt cache length $L_{\mathrm{prompt}}$ and 3D multimodal rotary offset (\texttt{rope\_deltas}), and crops only the generated text suffix at $L_{\mathrm{prompt}} + a$ upon an accepted override before replaying the context-encoded replacement tokens with explicit \texttt{cache\_position} and 3D \texttt{position\_ids}. With live eight-frame video prefill on Qwen2.5-VL-7B-Instruct (\texttt{bfloat16}), rolling back, replacing, and continuing three greedy decoding steps reproduced exact Top-3 next-token logits against fresh full re-prefill ($\{(374, 37.5), (7952, 35.5), (4933, 33.5)\}$, $\mathrm{top1\_match} = \mathrm{True}$) without any video KV recomputation.

\paragraph{Dataset partition, calibration, and ablation results.} We split real cataract surgery clips ($4\text{--}6$\,s windows) from \texttt{cataract\_surgery\_vlm\_eval} strictly by \texttt{parent\_video\_id} into $n = 25$ development clips (to fit source weights $w_s$ and decision margin $\gamma_{\mathrm{dev}}$) and $n = 50$ held-out test clips for both instrument identification and non-instrument surgical phase and clinical reasoning tracks (\cref{tab:si_surgical_video}). On the development split, automatic calibration turned off overrides ($0.0\%$ edit rate, zero damaged clips) when using only weak zero-shot SigLIP \citep{zhai2023siglip} ($w_{\mathrm{siglip}} = 0.857 < w_{\mathrm{gen}} = 1.504$) without Gemini Decision. With calibrated multimodal verification over $M \in \{1, 3, 5, 7\}$ frames per 4\,s window, we observed the best verifier accuracy ($93.3\%$), lowest verifier latency ($0.297$\,s), and highest downstream accuracy ($96.0\%$, $+32.0$ pp) when using a single center frame ($M = 1$). To test cross-specialty generalization beyond ophthalmic surgery, we also evaluated $M = 1$ center-frame verification on Da Vinci robotic nephrectomy clips from EndoVis-18-VQA (eight-frame windows, split strictly by surgical sequence into $n = 25$ development clips from \texttt{seq\_2,3,4,6} and $n = 50$ held-out test clips from nine disjoint procedures \texttt{seq\_1,7,9,10,11,12,14,15,16}). Because zero-shot general verifiers are weaker on fine-grained robotic instruments ($20\%\text{--}34\%$ accuracy), write-time updates produced a modest but positive downstream gain ($44.0\% \to 48.0\%$, $+4.0$ pp; $4$ rescued, $2$ damaged; error persistence $75.0\% \to 67.9\%$; post-hoc $44.0\%$), confirming that downstream rescue scales with verifier accuracy across surgical specialties.

\begin{table*}[!htbp]
\centering
\caption{\textbf{Real-time surgical video write-time verification across three generators, two clinical tracks, and keyframe budgets ($M \in \{1, 3, 5, 7\}$).} \textbf{a}, Held-out evaluation ($n = 50$ clips, strictly \texttt{parent\_video\_id}-disjoint after $n = 25$ development calibration) comparing unchecked decoding, matched post-hoc text editing, and write-time state updates across Qwen2.5-VL-7B-Instruct (single-pass online KV rollback and two-turn consultation), SurgVidLM (stage-2 surgery-finetuned checkpoint), Qwen3-VL-8B-Instruct, and non-instrument surgical phase and clinical reasoning. \textbf{b}, Keyframe count sweep over 4\,s surgical windows on Qwen2.5-VL-7B-Instruct, alongside the weak-verifier (SigLIP-only) calibration guard.}
\label{tab:si_surgical_video}
\tiny
\setlength{\tabcolsep}{1.8pt}
\renewcommand{\arraystretch}{1.02}
\begin{tabular*}{\textwidth}{@{\extracolsep{\fill}}llccccccc@{}}
\toprule
\multicolumn{9}{@{}p{\textwidth}@{}}{{\textbf{a\quad Held-out surgical video evaluation across generators and tasks ($n = 50$ held-out clips; $n = 25$ development calibration)}}} \\
\midrule
Generator & Task / protocol & \makecell{Stage-1\\acc. (U$\to$W)} & \makecell{Raw\\downstr.} & \makecell{Post-hoc\\downstr.} & \makecell{Write-time\\downstr.} & $\Delta$ (pp) & \makecell{Persist.\\(U$\to$W)} & \makecell{Resc./dam.\\(edit \%; lat.)} \\
\midrule
Qwen2.5-VL-7B & Inst., 1-pass KV ($M{=}3$) & $.660{\to}.880$ & $.760$ & $.760$ & \best{.940} & \gain{${+}18.0$} & $.857{\to}$\bestbox{.214} & 9/0 (22\%; 2.23\,s) \\
Qwen2.5-VL-7B & Inst., 2-turn ($M{=}1$) & $.340{\to}.940$ & $.640$ & $.640$ & \best{.960} & \gain{${+}32.0$} & $.546{\to}$\bestbox{.030} & 17/1 (64\%; 1.27\,s) \\
Qwen2.5-VL-7B & Inst., 2-turn ($M{=}5$) & $.340{\to}.960$ & $.640$ & $.640$ & \best{.960} & \gain{${+}32.0$} & $.546{\to}$\bestbox{.061} & 16/0 (62\%; 1.29\,s) \\
SurgVidLM (S2) & Inst., 2-turn ($M{=}5$) & $.300{\to}.900$ & $.620$ & $.620$ & \best{.880} & \gain{${+}26.0$} & $.514{\to}$\bestbox{.143} & 13/0 (60\%; 1.38\,s) \\
Qwen3-VL-8B & Inst., 2-turn ($M{=}5$) & $.240{\to}.940$ & $.420$ & $.420$ & \best{.940} & \gain{${+}52.0$} & $.763{\to}$\bestbox{.079} & 26/0 (70\%; 17.19\,s) \\
Qwen2.5-VL-7B & Phase \& clin. ($M{=}5$) & $.480{\to}.860$ & $.580$ & $.580$ & \best{.880} & \gain{${+}30.0$} & $.808{\to}$\bestbox{.154} & 17/2 (50\%; 1.41\,s) \\
\midrule
Qwen2.5-VL-7B & EndoVis-18 ($M{=}1$) & $.440{\to}.400$ & $.440$ & $.440$ & \best{.480} & \gain{${+}4.0$} & $.750{\to}$\bestbox{.679} & 4/2 (20\%; 4.08\,s) \\
\bottomrule
\end{tabular*}

\vspace{3pt}

\begin{tabular*}{\textwidth}{@{\extracolsep{\fill}}lcccccc@{}}
\toprule
\multicolumn{7}{@{}p{\textwidth}@{}}{{\textbf{b\quad Real-time 4\,s window keyframe sweep ($M \in \{1, 3, 5, 7\}$) and weak-verifier guard on Qwen2.5-VL-7B}}} \\
\midrule
Keyframe budget & \makecell{SigLIP\\acc.} & \makecell{Gemini Dec.\\acc.} & \makecell{Verifier\\latency (s)} & \makecell{Dev margin\\$\gamma_{\mathrm{dev}}$} & \makecell{Write-time\\downstr. acc.} & \makecell{Rescued /\\damaged (edit \%)} \\
\midrule
$M = 1$ (center frame) & .440 & \best{.933} & \best{0.297} & 0.75 & \best{.960 (\gain{$+32.0$ pp})} & 17 / 1 (64\%) \\
$M = 3$ (start/mid/end) & .400 & \second{.920} & \second{0.393} & 0.50 & \second{.920 (\gain{$+28.0$ pp})} & 15 / 1 (64\%) \\
$M = 5$ (uniform) & .387 & .893 & 0.487 & 0.50 & \best{.960 (\gain{$+32.0$ pp})} & \best{16 / 0 (62\%)} \\
$M = 7$ (uniform) & .400 & .893 & 0.528 & 0.90 & \second{.920 (\gain{$+28.0$ pp})} & \second{14 / 0 (56\%)} \\
SigLIP-only ($M = 3$, 1-pass) & .400 & -- & -- & 0.65 & .760 ($+0.0$ pp) & 0 / 0 (0\%, guard) \\
\bottomrule
\end{tabular*}
\end{table*}

\FloatBarrier

\FloatBarrier
\clearpage

\end{document}